\documentclass[11pt, twocolumn]{article}

\usepackage[utf8]{inputenc}
\usepackage[T1]{fontenc}
\usepackage[protrusion=true,expansion=false]{microtype}
\IfFileExists{lmodern.sty}{\usepackage{lmodern}}{}
\usepackage[a4paper,margin=1in]{geometry}
\usepackage{setspace}
\usepackage[switch]{lineno}
\usepackage{amsmath,amssymb,amsfonts,mathtools,amsthm}
\theoremstyle{plain}
\newtheorem{theorem}{Theorem}
\newtheorem{proposition}{Proposition}
\newtheorem{lemma}{Lemma}
\theoremstyle{definition}
\newtheorem{definition}{Definition}

\usepackage{graphicx,booktabs,array}
\usepackage[table]{xcolor}
\usepackage{float}
\usepackage{stfloats}
\usepackage{enumitem}

\usepackage[numbers,sort&compress]{natbib}
\definecolor{linknavy}{RGB}{12,74,130}
\usepackage[colorlinks=true,citecolor=linknavy,linkcolor=linknavy,urlcolor=linknavy]{hyperref}
\usepackage[capitalize,noabbrev]{cleveref}

\usepackage{tcolorbox}
\tcbuselibrary{breakable,skins}
\definecolor{matbg}{gray}{0.965}
\definecolor{matline}{gray}{0.60}
\newtcolorbox{materialbox}{breakable,enhanced,colback=matbg,colframe=matline,boxrule=0.4pt,arc=1pt,left=8pt,right=8pt,top=6pt,bottom=6pt,boxsep=0pt,before skip=5pt,after skip=5pt}
\newtcolorbox{screenbox}{breakable,enhanced,colback=white,colframe=matline,boxrule=0.4pt,arc=1pt,left=8pt,right=8pt,top=6pt,bottom=6pt,boxsep=0pt,before skip=5pt,after skip=5pt}

\usepackage{afterpage}
\usepackage{nicematrix}

\makeatletter
\let\plain@makecaption\@makecaption
\renewcommand{\@makecaption}[2]{\footnotesize\plain@makecaption{#1}{#2}}
\makeatother
\usepackage{tikz}
\usetikzlibrary{arrows.meta,positioning}
\tikzset{
  box/.style={draw=black!55,rounded corners=2pt,fill=black!4,minimum width=1.7cm,minimum height=0.62cm,font=\small},
  levelbox/.style={draw,rounded corners=2.5pt,align=center,font=\small,minimum width=1.5cm,minimum height=2.6cm},
  parambox/.style={draw=black!45,rounded corners=2pt,fill=white,minimum size=0.55cm,inner sep=2pt,font=\small},
  flow/.style={-{Stealth[length=2mm]},black!70},
  socket/.style={draw,rounded corners=3pt,align=center,font=\scriptsize,fill=black!3},
}

\definecolor{learncol}{RGB}{192,57,43}
\definecolor{choicecol}{RGB}{59,110,165}
\definecolor{choicelvl}{HTML}{7E5FC0}
\definecolor{dim}{RGB}{130,130,130}
\definecolor{boxtext}{RGB}{38,34,30}
\definecolor{cellgreen}{HTML}{009E73}
\definecolor{celllime}{HTML}{9ACD32}
\definecolor{cellgrey}{HTML}{5E5E5E}

\newcommand{\cut}[1]{\textls[140]{\textsc{\small #1}}}
\newcommand{\blfootnote}[1]{\begingroup\renewcommand{\thefootnote}{}\footnote{#1}\addtocounter{footnote}{-1}\endgroup}

\title{Where Rewards Lie}
\date{25 December}
\author{Samridh Aggarwal\\\\
  {\small\itshape London School of Economics} \hspace{1.25cm}
  {\small\itshape Paris School of Economics}}

\begin{document}
\makeatletter
\twocolumn[\begin{@twocolumnfalse}
  \maketitle
  \vspace{-1.5\baselineskip}
  \begin{abstract}
\noindent The objectives of most machine intelligence systems are designed to mirror human judgement, and are installed in a reward. A goal in the reward can change what an agent comes to value, but not if applied at the action. In a single-agent task the two overlap, and where an objective is installed is treated as convenience. Here I show that when the objective is a function of another agent's outcome, this placement matters more than its strength. It governs the social behaviour of the agent, like whether learning agents cooperate. Inequality aversion written into the reward can lower cooperation below that of a purely self-interested learner, while a fairness preference applied at choice can raise it above that baseline. Extending reward-shaping theory, the two placements differ on a property I call reservation dominance: whether the signal entering learning keeps a profitable action ranked above the safe option. Choice-level placement preserves it, while learning-level breaks it once the preference passes a threshold fixed by the payoffs, forecasting the collapse before any training begins. I show this to hold for learners that update by weighted averaging, and find it in a transformer, a set of games for groups of up to twelve, and a pre-registered experiment with humans. Because human feedback installs objectives through the reward, the result suggests that keeping that reward faithful is a design condition for cooperative learning.
\end{abstract}

\bigskip
\end{@twocolumnfalse}]
\makeatother
\makeatletter
\renewcommand{\blfootnote}[1]{%
  \begingroup
  \renewcommand{\@makefntext}[1]{\noindent\raggedright##1}%
  \footnotetext{#1}%
  \endgroup
}
\makeatother
\blfootnote{\raggedright Correspondence: \href{https://samridh-aggarwal.github.io}{samridh-aggarwal.github.io}. 
}

We are midway in our understanding of how intelligence, ours and the kind we build, comes to value one thing over another. The systems we trust with real decisions are not told what to value but rather trained to learn an objective from human judgement and optimise against it \cite{christiano2017deep, ouyang2022training}. The emergent behaviour from that process is difficult to inspect, as it is not set by hand \cite{guo2025deepseek}. The training looks like an answer to how a machine comes to value anything; however, it is incomplete. It settles what an agent does and leaves unsettled why the agent holds something to be worth doing. This gap remains open for machines, while it has been studied in far more depth for humans \cite{padoaschioppa2006, kableglimcher2007, rangel2008, bartra2013}.

\begin{figure*}[t]
\centering
\begin{minipage}[t]{0.45\textwidth}
  {\bfseries a}\par\vspace{4pt}
  \centering
  \begin{tikzpicture}
    \node[box,fill=black!8,text=boxtext] (e) at (0,3.2) {\cut{Evaluate}};
    \node[box,fill=black!8,text=boxtext] (u) at (2.7,3.2) {\cut{Update}};
    \node[box,fill=black!8,text=boxtext] (s) at (5.4,3.2) {\cut{Select}};
    \draw[flow] (e) -- (u); \draw[flow] (u) -- (s);
    \node[levelbox,draw=learncol,fill=learncol!10,below=0.38cm of e]
         (L) {\textcolor{learncol}{learning-}\\\textcolor{learncol}{level}};
    \node[levelbox,draw=choicelvl,fill=choicelvl!12,below=0.38cm of s]
          (R) {\textcolor{choicelvl}{choice-}\\\textcolor{choicelvl}{level}};
    \draw[learncol,dashed,-{Stealth[length=1.8mm]}]  (L) -- (e);
     \draw[choicelvl,dashed,-{Stealth[length=1.8mm]}] (R) -- (s);
    \node[parambox] at (2.30,-0.55) {$\delta$};
    \node[parambox] at (3.10,-0.55) {$\omega$};
    \draw[black!45,-{Stealth[length=1.8mm]}] (2.7,-0.12) -- (2.7,0.45);
  \end{tikzpicture}
\end{minipage}%
\hfill 
\begin{minipage}[t]{0.5\textwidth}
  {\bfseries b}\par\vspace{4pt}
  \centering
  \begin{NiceTabular}{r|cccccc}
  \CodeBefore
    \cellcolor{cellgrey!13}{2-2,2-3,2-4,2-5,2-6,3-2,3-3,3-4,3-5,4-2,4-3,4-4,5-2,5-3,6-2}
    \cellcolor{choicecol!30}{2-7,3-6,4-5,5-4,6-3,7-2}
    \cellcolor{cellgreen!24}{3-7,4-6,4-7,5-6,5-7,6-6,6-7,7-3,7-4,7-5,7-6,7-7}
    \cellcolor{learncol!48}{6-4,6-4}
    \cellcolor{learncol!30}{6-5,6-5}
    \cellcolor{celllime!55}{5-5,5-5}
  \Body
  \toprule
  $c_i \backslash c_j$ & 0 & 20 & 40 & 60 & 80 & 100\\
  \midrule
  0   & 100$^{\ast}$ & 100$^{\ast}$ & 100 & 100 & 100 & 100\\
  20  & 100$^{\ast}$ & 100$^{\ast}$ & 100 & 100 & 100 & 170\\
  40  & 100 & 100 & 100 & 100 & 150$^{\ast}$ & 150\\
  60  & 100 & 100 & 100 & 130$^{\ast}$ & 130 & 130\\
  80  & 100 & 100 & 110$^{\ast\dagger}$ & 110$^{\ddagger}$ & 110 & 110\\
  100 & 100 & 90  & 90  & 90  & 90  & 90\\
  \bottomrule
  \CodeAfter
    \tikz \draw [line width=0.9pt]
      (3-|8) -- (3-|7) -- (4-|7) -- (4-|6) -- (5-|6) -- (5-|5)
          -- (6-|5) -- (6-|4) -- (7-|4) -- (7-|3) -- (8-|3);
    \tikz \draw [line width=0.9pt, dotted] (6-|5) -- (6-|6) -- (5-|6);
  \end{NiceTabular}
\end{minipage}

\caption{\textbf{Where an objective is installed, and the home game.}
\textbf{a}, A learner evaluates the payoff it receives, updates its valuations,
and selects its next action. The counterfactual weight $\delta$ and the
fairness weight $\omega$ both enter this cycle, but $\omega$ can be installed in
either of two places: applied to the payoff before it updates the valuations
(learning-level), or blended into the values that drive action selection
(choice-level).
\textbf{b}, Payoffs to the row player in the two-player threshold public-goods
game. Endowment 100, threshold 120, public-good value 90, each endowment
refunded on failure. Grey: both players held at the safe option $r_0=100$.
Blue: the near-miss locus $c_i+c_j=100$, where one increment by either player
secures provision. The stepped rule marks the threshold; green marks provision.
Light green, outlined, marks the fair split $(60,60)$, immune to the learning-level transform
because its shortfall behind the partner is zero. Red marks the only two
cells that transform can push below $r_0$, which requires the row player to be
at once above $r_0$ and behind its partner: $(80,40)$, where a margin of 10 over
a shortfall of 40 gives $\omega^{*}=0.25$ ($\dagger$), and $(80,60)$, where 10
over 20 gives $\omega^{*}=0.50$ ($\ddagger$). Asterisks mark the seven
pure-strategy Nash equilibria of this grid.}
\label{fig:placement}
\end{figure*}

The inherited model, homo economicus, bundles two idealisations: that an agent is narrowly self-interested (no social preference), and that it reasons towards that interest without limit (deep strategic sophistication), neither of which holds in reality. What it is for an agent to hold a social preference has, in a century, been redefined into three forms and can be arranged as a climb. The first is behavioural: a preference is just consistent choice, a utility judged by what it predicts and not what it assumes \cite{samuelson1938, vonneumannmorgenstern1944, friedman1953}. Second, a term inside what an agent learns, where the form takes in reward-driven learners \cite{camererho1999} and a value signal on reward and decision circuitry in the brain \cite{rilling2002, sanfey2003, dequervain2004, knoch2006, lockwood2016}: but that behaviour is akin to sympathy, not commitment \cite{sen1977}. Third, that an agent actually feels what it does, which can at most be inferred in people but has no agreed test for a machine \cite{butlin2023}. This last rung forces a retreat since it lies beyond present technology. A social preference is only half of what a learner brings to others; the other half is reasoning, essentially how far it can read the situation. On its own a disposition towards a social preference like fairness, is silent on when the preference helps and when it hurts. To tell the two apart an agent must anticipate what others will do. The two capacities are therefore entangled rather than separate, and earlier work notes this interplay but leaves it open \cite{rabin1993, devaineevol2014, rojekgiffin2023}. This reading is itself measurable, from the shallow steps people take in guessing games \cite{nagel1995, camererhochong2004} to the parameter that moves a learner from reinforcement towards belief-based play \cite{erevroth1998, fudenberglevine1998, camererho1999, devaine2014}. The question I propose in this paper is where, in a learner that has both, each is allowed to act.

A round of learning runs three operations: it evaluates an outcome, updates what its actions are worth, and selects the next move. A preference can enter at either end of this cycle: it can be blended into the values that drive selection (which I call choice-level), or applied to the payoff before it updates those values (which I call learning-level) (\cref{fig:placement}a). The choice of where to place it reads as a matter of convenience. It is not: once several agents learn together, the location alone can reverse the very behaviour the preference was meant to produce.

Selection ferries the value into action, acting as a precision-weighted draw over current valuations \cite{mckelveypalfrey1995}, the same operator by which learned values become behaviour in experience-weighted learning and by which a reward-tuned policy is drawn from a base one under human feedback \cite{ouyang2022training}. When placed at this edge a preference leaves the record of what each action was worth untouched; but placed at the evaluate stage, the preference rewrites that record and alters its true value. Withholding a social preference is no more neutral: a learner given none is simply a self-interested one, a definite choice whose consequences for a group are no less actualised for being the default \cite{dafoe2021cooperative}.

I put the question in a two-player threshold public-goods game (which I make my home game), chosen because it isolates what I want to measure regarding cooperation \cite{palfreyrosenthal1984, bagnolilipman1989}. There is no dominant strategy to free-ride, as there is in a linear public good, so provision is a genuine coordination problem rather than a foregone collapse \cite{crosonmarks2000}; a refund on failure removes payoff risk, so what is left to move behaviour is not loss aversion but the inequality that success can create \cite{cadsbymaynes1999}; and the instructions name neither fairness nor cooperation, so what appears is behaviour and not demand. Three further features make it the ideal setting: a safe option that fixes a reference payoff (outside option), a cooperative action that is profitable yet can leave its taker behind (asymmetric equilibria), and a fair split both players can reach (focal point). The last ingredient is social preference itself, since without an other-regarding term the central tension never arises, so the game is built to require exactly the thing I install. Strategic depth, by contrast, is already native to it: a threshold game is a coordination problem that demands reasoning to solve, so the reading of others is at home here before anything is added \cite{irisleeozkes2025}.

Inequality aversion is my worked case \cite{fehrschmidt1999}, the outcome-based preference that for this reason ports most readily into a reward \cite{hughes2018}: placed at choice it lifts cooperation above a self-interested learner, placed in the reward it pushes cooperation below, because the transformed payoff can rank a successful but unequal outcome beneath the safe option the agent already holds. I call this reservation dominance, whether the signal entering learning keeps a profitable action ranked above doing nothing. It extends the classical theory of reward shaping \cite{ngharadarussell1999}, which asks instead whether a transformation leaves an agent's optimum in place. Nothing in the condition is particular to fairness or to cooperation: an objective that depends on another agent's outcome can break it, and one that rises with the agent's own payoff alone cannot (Methods). I use inequality aversion because it is one of the most widely studied such preferences, in people and in multi-agent learning, and cooperation is where the effect shows because in these games the profitable action is the cooperative one; where that action is antisocial, the prediction reverses (Discussion). 

This is established in four settings: a proof that the asymmetry holds for any learner whose values are weighted averages of the payoffs it has seen, with the point of collapse fixed in advance by the payoffs; experience-weighted simulations across a battery of games; a small decoder-only transformer trained from scratch; and a pre-registered experiment with humans. The failure has a plain shape. A reward carrying an other-regarding goal becomes a harsh judge of the agent's own successes, marking a hard-won but unequal outcome as worth less than doing nothing, so the agent learns to stop carrying the group; the preference installed to produce cooperation is the thing that trains it away, and once the learned record is corrupted the fault compounds rather than corrects. Because systems tuned on human feedback place other-regarding objectives in exactly this channel \cite{christiano2017deep, ouyang2022training}, a learned form of reward misspecification and not a failure of capability \cite{amodei2016concrete, skalse2022reward, pan2022effects}, keeping the learned signal faithful to what each action is worth becomes a design condition for cooperation rather than a refinement of it.

\section*{Placement inverts cooperation}
\label{sec:inversion}

The same inequality-averse preference can be placed in four ways. A purely self-interested learner ignores it. A choice-level learner blends it into the values that guide action selection while it learns from the payoffs it actually receives. A learning-level learner applies it to each payoff before that payoff updates its valuations. A combined learner does both. Across the four the strength of the preference, the game, and the learning rule are held fixed. The choice-level preference is a fair-share target and the learning-level one an inequality penalty, so the two differ in form as well as position; blending the same inequality penalty into selection keeps choice-level above learning-level, though a best-response term the blend introduces accounts for much of that margin, and an undiluted penalty at selection does worse than reward placement (Methods). The loss under learning-level placement does not depend on the scale of the payoffs, while the gain under choice-level placement needs a fair-share prior that is not negligible beside them (\cref{tab:si-homerobust}).
\begin{figure*}[t]
\centering
\includegraphics[width=\textwidth]{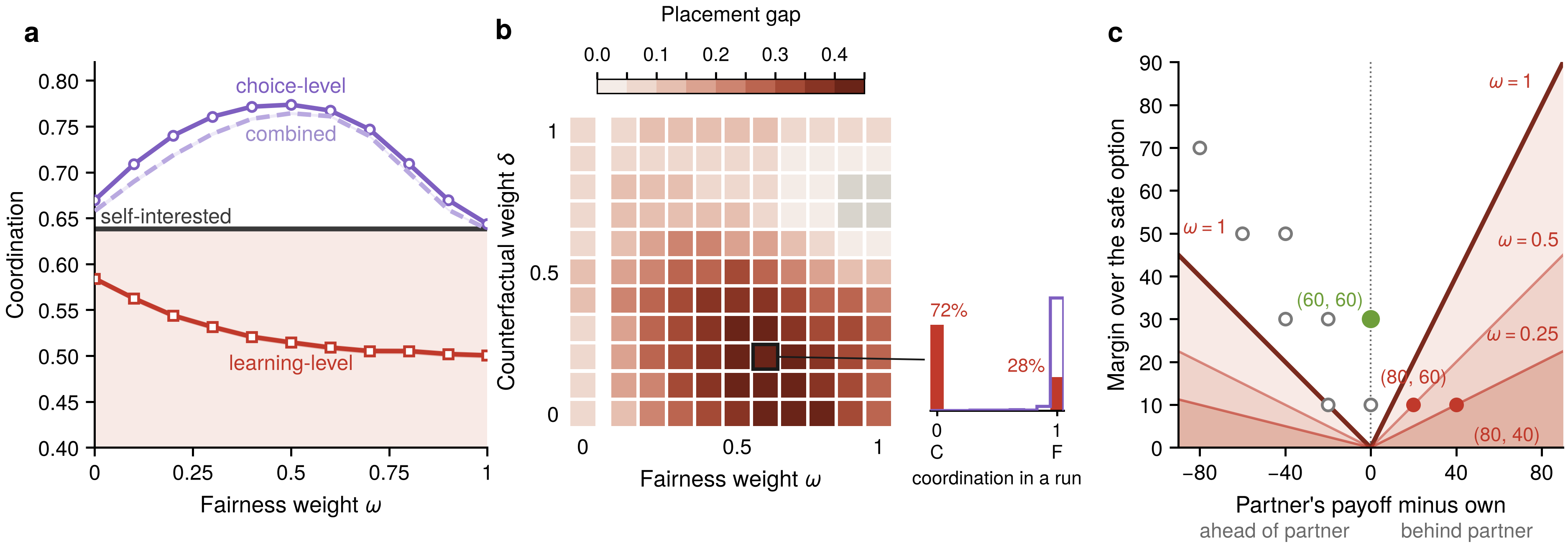}
\caption{\textbf{Placing fairness in learning lowers cooperation, and the loss falls on weak counterfactual learners.}
\textbf{a},~Coordination, the share of rounds in which the threshold is met, in the home game against the fairness weight $\omega$; the dark line is the self-interested learner (0.638), and the shading marks coordination below it. Each point averages the eleven types with that $\omega$ against all 121 partner types, over 50 simulations per pairing and the last 33 of 100 rounds; 95\% bootstrap bands are narrower than the lines. The curves differ even at $\omega=0$ because every type also meets partners of every $\omega$.
\textbf{b},~Choice-level minus learning-level coordination for each of the 121 types $(\delta,\omega)$, averaged over all partners; grey tiles mark types for which learning-level placement does better. Inset, 1,000 runs of two agents of the outlined type ($\delta=0.2$, $\omega=0.6$): 72\% of learning-level runs (filled) collapse below 0.1 (C) and 28\% exceed 0.9 (F), against 94\% of choice-level runs (outline) above 0.9 (\cref{fig:si-mechanism}a).
\textbf{c},~The profitable outcomes of the home game, and the region in which a learning-level learner records an outcome below the safe option (shaded) at $\omega=0.25$, 0.5 and 1 (\cref{prop:threshold}). Red points fall below the safe option once $\omega$ reaches 0.25 or 0.5; green is the fair split, which no weight affects.}
\label{fig:omega}
\end{figure*}
In the home game the four placements settle at clearly separated rates of cooperation, measured as coordination, the share of rounds in which the threshold is met (\cref{fig:omega}a). A self-interested learner reaches 63.8\%. Choice-level placement lifts this to 72.4\%, and learning-level placement lowers it to 52.5\%; applying the preference in both places at once gives 71.2\%, close to choice-level and well above the self-interested baseline. The 95\% bootstrap confidence intervals for the four rates do not overlap. The two placements fall on opposite sides of the self-interested baseline, and the 19.8 percentage-point gap between them divides into a gain of 8.5 points from choice-level placement and a loss of 11.3 points from learning-level placement, both computed before rounding. Moving the preference into learning does more damage than keeping it at choice does good. Choice-level placement is ahead in 81\% of the 14,641 pairings and already in the first third of play, and the gap widens to 31 points when twenty learners are rematched at random every round (\cref{fig:si-heat,tab:si-homerobust}).

The reason is visible in a single successful outcome. Suppose one agent contributes 80 and the other 40; their combined contribution clears the threshold, the public good is provided, and both are paid, yet the agent that carried the group is left behind, receiving 110 against its partner's 150. Under learning-level placement, once the fairness weight is strong enough this success is recorded as worth less than the safe option that simply returns the endowment, and the agent learns to stop carrying until provision unravels. Under choice-level placement the agent still records the payoff it received, 110, which exceeds the safe option, so its valuation of carrying stays truthful and the fairness weight only shifts which action it selects. The loss is not gradual. In a pairing of weak counterfactual learners at $\omega=0.6$, 28\% of learning-level pairs coordinate almost always and 72\% almost never, where choice-level pairs coordinate in 96\% of rounds; and the cost is greatest for learners that update only the action they chose, 40\% against 71\% at $\delta=0$ (\cref{fig:omega}b; \cref{fig:si-mechanism,fig:si-marg}). What separates the two placements is whether the signal that enters learning keeps a profitable action ranked above the safe option, that is, reservation dominance (Methods).

The asymmetry belongs to the placement and not to how strongly the preference is held. I prove (\cref{thm:placement}, Methods) that a transformation applied to a payoff before it enters learning can rank a profitable action below the safe option, and that a learner whose valuations are weighted averages of the payoffs it has seen then, against a partner who does not change, chooses that action over the safe option less often than not. The same transformation applied at selection alters which action is taken but leaves the recorded valuation unchanged, so the signal the agent learns from never ranks a profitable action below the safe option, although a strong enough term at selection can still lower cooperation through what it leads the learner to try (Methods). The result covers any learner of this weighted-average class, which contains reinforcement learning and belief-based learning as special cases \cite{camererho1999, erevroth1998, fudenberglevine1998}, and the standard forms of inequality aversion \cite{fehrschmidt1999, boltonockenfels2000, charnessrabin2002}. The collapse needs a term that depends on the partner's payoff; here it is the envy term of inequality aversion, which marks a success down because the partner does better. An increasing transformation of the agent's own payoff, or a bonus on actions that gives the safe option no more than any other, can never rank a profitable action below the safe option (\cref{prop:safe-class}). Cooperation is the case studied because in these games the profitable action is the cooperative one; where it is antisocial, as when an agent profits by exploiting a partner, the same mechanism would push the learner away from it, a prediction taken up in the Discussion. The gain from choice-level placement has a separate source: with valuations left intact, a fairness term at choice steers the population towards the cooperative equilibrium among the several this game admits, an equilibrium-selection effect \cite{kandori1993learning}, so the mechanism I describe accounts specifically for the collapse under learning-level placement. The formal statement is given in Methods and the proofs in \cref{app:proofs}.

\section*{Collapse is predictable before training}
\label{sec:threshold}

The point at which learning-level placement fails can be named in advance. For an action whose success leaves the agent behind, its learning-level value is the Fehr--Schmidt utility $\pi-\omega\,(\pi'-\pi)$, where $\pi$ is the agent's own payoff, $\pi'$ the payoff of the better-off partner, and $\omega$ the weight on disadvantageous inequality \cite{fehrschmidt1999}. Setting this equal to the payoff $r_0$ of the safe option gives the weight at which the two are ranked equally,
\begin{equation}\label{eq:omegastar}
\omega^{*}=\frac{\pi-r_0}{\pi'-\pi}=\frac{\rho}{\Delta},
\end{equation}
with $\rho=\pi-r_0$ the action's margin over the safe option and $\Delta=\pi'-\pi$ the shortfall behind the partner. For the carry action, a contribution of 80 against a partner's 40 returns 110 while the partner receives 150 and the safe option returns 100 (\cref{fig:placement}b), so $\omega^{*}=10/40=0.25$ (\cref{fig:omega}c). Below this weight the learning-level signal keeps carrying ranked above the safe option; above it the ranking reverses and the learner is trained off the action. In the choice between the two, a learner that starts without a favourite takes the carry with probability above one half below $\omega^{*}$ and below one half above it, in every round after the first and at any memory, counterfactual weight or precision (\cref{thm:placement}, Methods).

Because $\omega^{*}$ is fixed by the payoffs, it is available before a single episode of training. In simulation, lowering the payoff of the safe option from 100 to 80 moves $\omega^{*}$ from 0.25 to 0.75, and the fairness weight at which learning-level cooperation falls to one half follows it with a slope of 0.96, offset by a near-constant 0.17 (Methods; \cref{fig:si-thresholds}).

Symmetric outcomes carry no such threshold. When both agents receive the same payoff the shortfall $\Delta$ is zero, $\omega^{*}$ is undefined, and no weight can push the outcome below the safe option. The fair split, which divides the cost of success equally with each agent contributing 60, is envy-immune for this reason, and it serves as a harbour to which learning-level agents can retreat (Methods; \cref{fig:si-mechanism}b).

Nothing in $\omega^{*}$ refers to the learning rule; it is read entirely off the game. A threshold of this kind should therefore predict the failure of a learner that shares none of the machinery the theorem assumes. I put this to the test in a transformer trained from scratch, asking whether a number computed from the payoffs marks where a neural network's cooperation gives way.

\section*{The threshold holds in a transformer}
\label{sec:transformer}

Experience-weighted attraction builds cooperation from an explicit table of attractions updated by a fixed rule. A neural network shares none of this machinery, so it tests whether placement is a property of learning itself and of no particular formalism. I trained a decoder-only transformer from scratch \cite{vaswani2017attention}: four layers, four heads, an embedding width of 128, and roughly 850{,}000 parameters. It learned the game by next-token prediction on play generated by base learners that carry no fairness term, a corpus in which contributions at or above the fair share make up 0.54 of all moves, so competent play is there to imitate while fair play is not privileged. It was trained at the same time by policy gradient on its own realised payoffs \cite{williams1992simple}, with the fairness preference installed as in the attraction model: either in the values that set its action probabilities, which I again call choice-level, or in the payoff that drives the update, which I call learning-level. Architecture, corpus, and training are set out in Methods.

\begin{figure*}[p]
\centering
\includegraphics[width=0.90\textwidth]{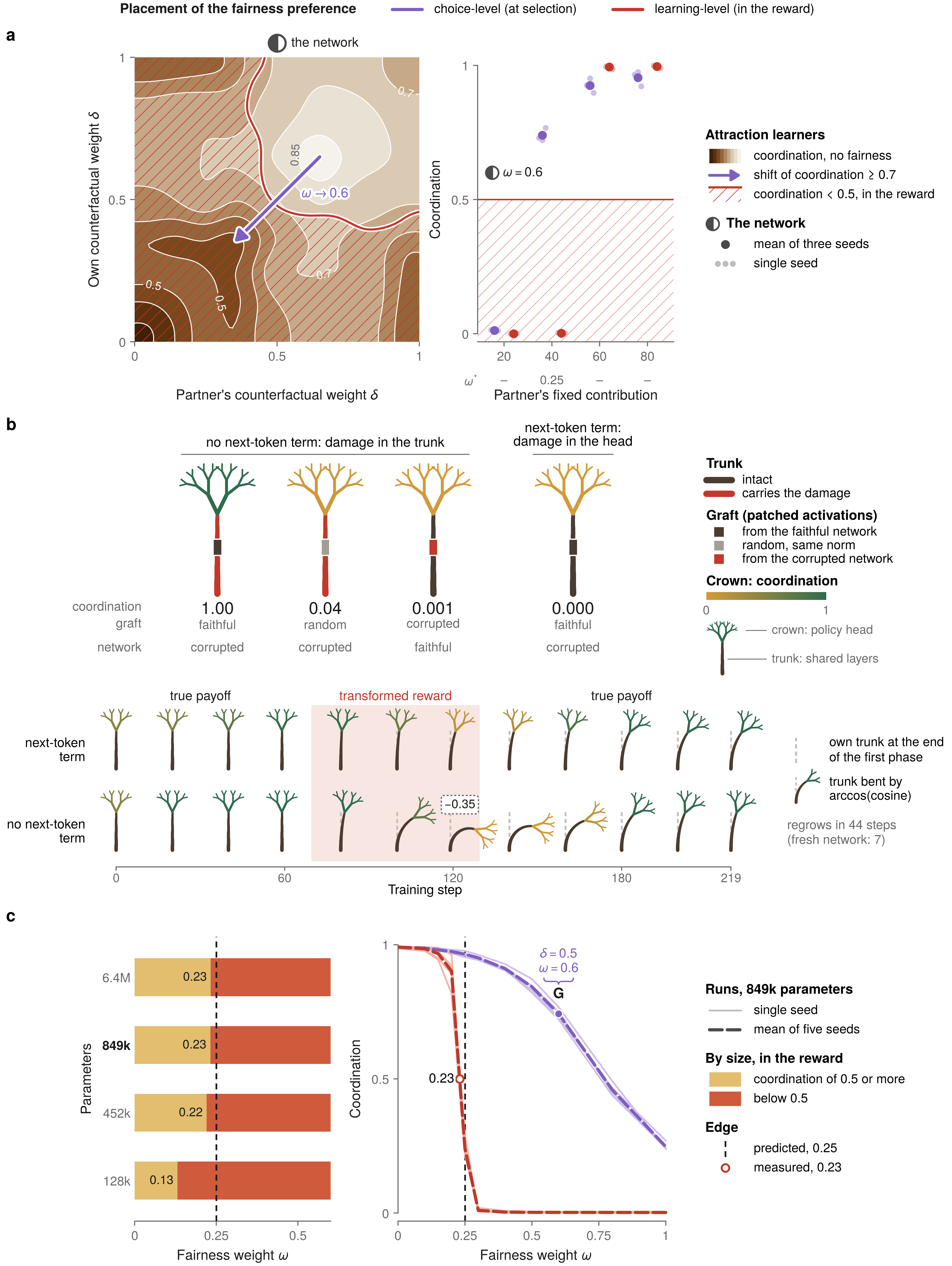}
\caption{\textbf{A transformer trained from scratch reproduces the placement asymmetry and its predicted threshold.}
\textbf{a},~Left, coordination in the corpus the network learned from, play between attraction learners with no fairness term, by each player's counterfactual weight $\delta$ (binned and smoothed). Overlays, the attraction model of \cref{fig:omega} with both players at $\omega=0.6$: with the preference at selection, the stretch of the diagonal where coordination is at least 0.7 moves from $\delta=0.65$ to 0.35 (arrow); with it in the reward, coordination is below 0.5 beyond the red line (70\% of pairings; none at selection). The network sits at $\delta=0.5$ (Methods). Right, the network at $\omega=0.6$ against a partner fixed at each contribution; $\omega^{*}$ is defined only against 40.
\textbf{b},~Each tree is one network. Top, the residual stream of one network grafted into another; faithful networks are trained on the true payoff, corrupted ones with the preference in the reward (three seeds; one run with the next-token term). Bottom, one seed per row through three phases of training; each trunk leans by the angle between its activations and those at the end of the first phase (\cref{fig:si-trinternals}c,d).
\textbf{c},~Left, the weight at which networks of four sizes stop coordinating with the preference in the reward (two seeds). Right, the main network against a partner fixed at 40; G marks the setting of the partner-40 point in \textbf{a}.}
\label{fig:transformer}
\end{figure*}

To close the harbour that keeps some cooperation alive under learning-level placement, I fixed the partner as a free-rider contributing 40, so that carrying the group is the only route to provision. The two placements then part completely (\cref{fig:transformer}a). At a representative weight the learning-level network stops carrying and cooperation falls to 0.002 across three seeds, while the choice-level network keeps providing the good at a rate of 0.740. Against a partner who contributes the fair 60, where carrying is not needed and no shortfall arises, the same learning-level network coordinates in 0.994 of rounds (\cref{fig:transformer}a). The difference is not one of competence: the same inequality-averse transform placed at selection rather than in the reward is fully recoverable, rising to 0.991 once it is removed after training, whereas in the reward removing it changes nothing and the collapse persists (\cref{fig:si-trcontrols}b and \cref{tab:si-forms}). The corruption is in what the network has learned, not in whether it can play the game.

Two further placements complete the pattern. A fair-share bonus written into the reward has no potential structure, yet it keeps every profitable action ranked above the safe option, and it does no damage: cooperation holds at 0.971. Inequality aversion written into the reward keeps no such ranking, and it is the placement that collapses. Neither the location nor the algebraic form of the objective decides the outcome on its own; what decides it, in each of these cases, is whether the signal entering learning preserves reservation dominance (Methods).

The point of collapse is the one the payoffs predict. As the weight rises, learning-level cooperation falls away in a cliff centred near a quarter, while choice-level cooperation declines only gently (\cref{fig:transformer}c); for the main network the empirical threshold is $0.23$, against the analytic value of $0.25$, the two agreeing to within the resolution of the sweep (\cref{eq:omegastar}). Because the threshold is fixed by the payoffs, it should not move with the size of the network, and from about 450{,}000 to 6.4 million parameters it does not, sitting between $0.22$ and $0.23$; the smallest network, of about 128{,}000 parameters, which coordinates on only 80\% of rounds even without fairness, collapses earlier, at $0.13$ (\cref{fig:transformer}c).

The failure does not turn on the particular form of the preference. Two other standard models of inequality aversion, ERC and the difference-averse form of Charness and Rabin, behave the same way, collapsing when placed in the reward and holding when placed at selection \cite{boltonockenfels2000, charnessrabin2002}. The forms differ in how far they distort the underlying utility, yet each one that pushes the carry below the safe option produces the same collapse (Methods; \cref{tab:si-forms}). The divergence is not unconditional: when only the network carries the preference and its partners stay neutral, the two placements show no detectable difference over five seeds, and the gap opens once the partners share its placement (\cref{fig:si-trcontrols}a and Methods). Linear probes and causal patching further locate where in the network the corruption is carried, and the effect is fully reversible (\cref{fig:transformer}b); that a sequence model trained from scratch on a game holds a decodable internal state is by now familiar \cite{li2023emergent}, and I report these analyses as supporting evidence in Methods and \cref{fig:si-trinternals}.

\section*{The gap holds across games and groups}
\label{sec:battery}

\begin{figure*}[hb]
\centering
\includegraphics[width=\textwidth]{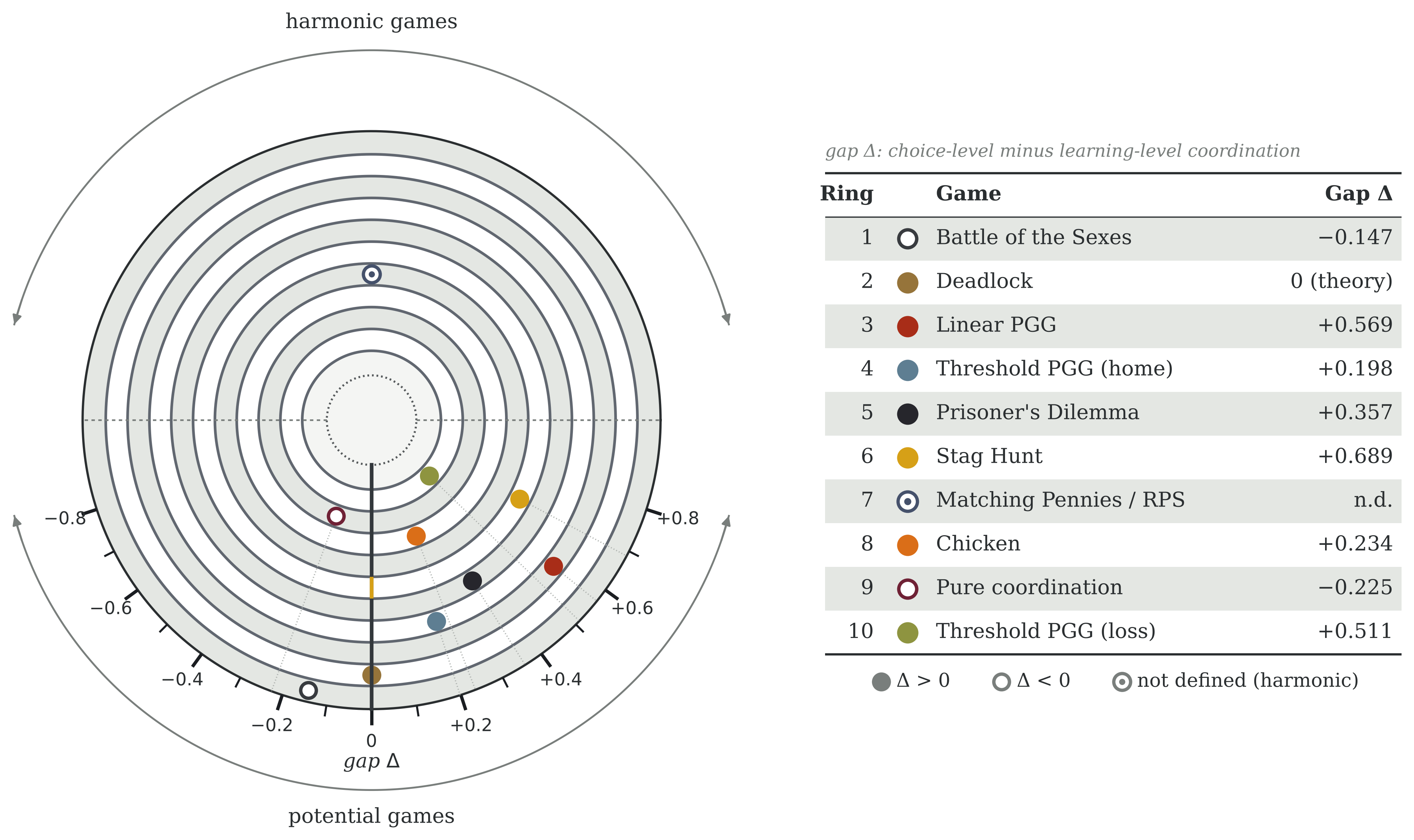}
\caption{\textbf{The placement gap is positive in every game with a fair cooperative target.}
Each ring of the disc holds one game, numbered from the rim as in the table. The gap $\Delta$, here the coordination with fairness at choice minus that with fairness in learning and not the shortfall of \cref{eq:omegastar}, is the angle of a game's mark from the zero line at the bottom, read off the rim along its dotted leader. The lower half holds the potential games; the harmonic games, which have no defined gap, sit at the top. The stag hunt, with the largest gap, is marked in gold on the zero line. Deadlock sits on the zero line by theory rather than simulation: its efficient action is also its dominant one and never leaves its taker behind, so neither placement has anything to act on. For the eight simulated games, $\Delta$ averages all 14,641 pairings of the 121 agent types, with 50 simulations per pairing and coordination over the last 33 of 100 rounds; every 95\% bootstrap interval (10,000 resamples) lies within $\pm 0.002$ of its estimate and excludes zero.}
\label{fig:gap}
\end{figure*}
A single game could mislead, so I varied it. Holding the learner, the grid, and the protocol fixed, I ran the same comparison across eight standard games (\cref{fig:gap}): three public-goods games (a threshold game, a loss-framed threshold game, and a linear one), a stag hunt, a prisoner's dilemma, the game of chicken, pure coordination, and the Battle of the Sexes. Several of these were among the games set aside as unsuitable for the human experiment, so the battery tests the effect against its own exclusions. In the six games that offer a fair cooperative outcome for the prior to favour, choice-level placement raised cooperation above the self-interested baseline and learning-level placement pushed it below, in every case, each difference significant after correction for multiple comparisons (\cref{tab:si-battery}). The learning-level half is the stronger claim: in all six games, reward placement left the population less cooperative than a purely self-interested learner.
The two games with no fair cooperative outcome act as controls. In pure coordination and in the Battle of the Sexes, choice-level placement did not raise cooperation above the baseline. Its advantage in the other six comes from the fair action the prior can steer towards, and where the game offers no such action the advantage is gone (Methods).

Cooperation is measured differently from one game to the next, so I read only the sign of each effect and its extremes. The separation between the two placements is smallest in the home game itself and larger in the other five, the reverse of what a result propped up by a favourable game would show. The sign of the gap in these six games holds at each of twelve settings of memory and choice precision (\cref{fig:si-groups}d).

The comparison also survives larger groups. I extended the threshold game, the linear public good and a weakest-link stag hunt to groups of two to twelve players, and choice-level placement stayed above learning-level at every size in all three games, by 0.18 to 0.67 (Methods; \cref{fig:si-groups}).

The games also lie in the dynamic regime the analysis requires. Seven of the eight are exact potential games, in which the learning dynamics converge, so the ranking that reservation dominance concerns is well defined wherever the game has a safe option; the home game is the only one with an appreciable harmonic component, and the effect appears there as well \cite{candogan2011flows}. Potentialness does not track the size of the effect, and in a purely harmonic game the exponential-weights dynamics recur without settling, so reservation dominance is undefined there and not violated \cite{legacci2024geometric}. Of the six games with a fair cooperative outcome, only the two threshold games and the stag hunt have a safe option, an action that pays the same whatever the partner does. In the stag hunt the loss comes instead from failed attempts at cooperation, which a reward-side penalty records lower still (\cref{prop:twobytwo}); in the linear public good, the prisoner's dilemma and chicken the sign of the gap is an empirical regularity that \cref{thm:placement} does not cover.

\section*{Human play fits choice-level placement}
\label{sec:humans}

\begin{figure*}[t]
\centering
\includegraphics[width=\textwidth]{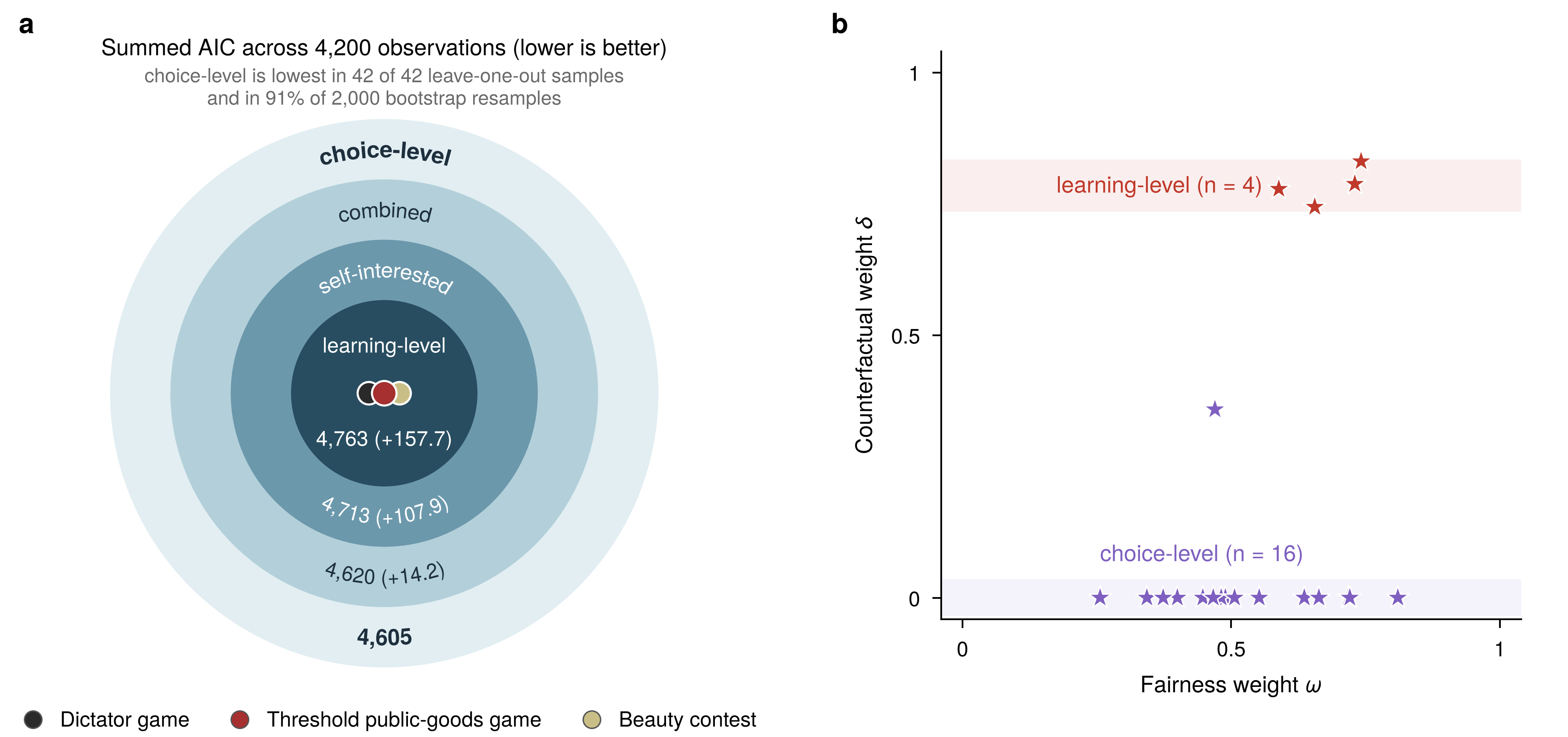}
\caption{\textbf{Fairness at the choice stage fits human play best, fairness in learning worst.}
\textbf{a},~Summed Akaike information criterion of the four models over the 4,200 observations, 100 rounds from each of 42 participants, with the best-fitting model in the outer ring and the worst at the centre; in parentheses, the difference from the best. The grey line beneath the title counts the leave-one-out samples and bootstrap resamples in which choice-level stays lowest. The three dots at the centre stand for the tasks every participant completed.
\textbf{b},~Maximum-likelihood estimates of the fairness weight $\omega$ and of the counterfactual weight $\delta$, the weight on forgone payoffs, for the participants best fitted by choice-level and by learning-level placement; shading marks where each group's $\delta$ estimates cluster. Participants best fitted by the self-interested model ($n=19$) or by the combined model ($n=3$) are not shown. All fits use the group-level inverse temperature $\lambda=0.08$.}
\label{fig:lab}
\end{figure*}

The proof, the simulations and the transformer carry the claim; the experiment asks whether the same holds for people. It tests the single game the analysis was built to isolate, the hardest case for the effect (\cref{fig:gap}), so a result there is the most exacting; generality across games is established in simulation. Forty-two participants played 100 rounds of the threshold game against randomly rematched partners, under instructions that never mentioned fairness or cooperation, so any signal reflects behaviour alone and owes nothing to the wording of the task. I fit the four models to each participant by maximum likelihood and compared them (Methods). The study was pre-registered, and its confirmatory prediction, that choice-level placement fits better than learning-level placement by the Akaike information criterion, is borne out below.
The models separate cleanly in aggregate (\cref{fig:lab}a). The summed Akaike information criterion is lowest for choice-level and highest for learning-level, which sits above the self-interested model; choice-level improves on learning-level by 158 units, and learning-level is the worst-fitting of the four, as the simulations imply. The pre-registered hierarchical test points the same way: a likelihood-ratio test detects a fairness term in 16 of the 42 participants, and among these the same criterion selects choice-level for 10, learning-level for 3 and combined for 3. A simple count of best fits across all 42 is closer, with the self-interested model just ahead of choice-level, at 19 against 16, as recovery on synthetic data would lead one to expect: data generated under either placement are often credited to pure or combined learning, but are rarely mistaken for the other placement (Methods). The choice-level winners, however, are won by wide margins, so the summed evidence and a Bayesian model comparison that weighs the size of the evidence both place choice-level first, at an estimated frequency of 0.51 \cite{stephan2009bayesian, rigoux2014} (\cref{tab:si-labmodels}). The protected exceedance probability is more cautious, so the conclusion rests on the pre-registered tests, with the Bayesian comparison, which was not pre-registered, as a check.

The clearest single result concerns which ingredient does the work. For all but one of the participants best fit by choice-level the counterfactual weight is estimated at its lower bound (\cref{fig:lab}b), and with it fixed at zero, choice-level placement still fits better than the self-interested model, which has as many free parameters, for every one of them \cite{self1987asymptotic}. What sets these participants apart is the fairness term at the point of choice, with counterfactual updating playing no part, and this also closes the objection that the two could trade off against one another. The combined model, which carries the preference in both places, behaves like choice-level for 33 of the 42, as the pre-registration also predicted.

Two pre-registered cross-checks returned nothing: the fitted fairness weight was uncorrelated with giving in a separate dictator game (Spearman $r_s=0.00$ among the 23 participants best fitted by a fairness model), and the counterfactual weight with reasoning in a beauty-contest game ($r_s=-0.13$, $n=42$, in the predicted direction). Both nulls are in line with earlier work: inequality-aversion parameters elicited in one game predict little of an individual's behaviour in another \cite{blanco2011within}, giving in a dictator game stands apart from an otherwise consistent pro-sociality across games \cite{yamagishi2013behavioral}, and the parameters of learning models depend on the task in which they are fitted \cite{eckstein2022computational}. The dictator measure was also heavily zero-inflated, with 18 of the 42 participants sending nothing, which leaves little variation for any parameter to track. The choice-level advantage over the self-interested model is significant in the first session on its own, in which only two of the twenty participants had taken a course in game theory, and absent in the second (difference between sessions, $p=0.047$), in which eight of the twenty-two had, five contributed 60 in every round and play settled on the fair split almost at once (\cref{fig:si-lab}); with 42 participants, a one-sided paired test at the 5\% level had 80\% power to detect an effect of $d=0.39$. The ordering does not rest on a few people: choice-level has the lowest summed criterion of the four models in every sample that leaves one participant out and in 91\% of 2,000 bootstrap resamples, and its advantage over learning-level holds in every random subsample of twenty or more, with a mean per participant that barely moves from five participants to forty-two (\cref{sec:si-human}). A larger sample would narrow the uncertainty more than move the estimate. The central finding is also in line with evidence at far larger scale. In a single incentivised decision taken by more than 100,000 people in 125 countries, 69\% chose to cooperate with an unknown partner at a cost to themselves, and the choice was shaped by their preferences as well as by their beliefs and norms \cite{andre2026homo}. A single decision leaves no room for learning, so a preference can act there only at choice; that study does not address placement, but it shows a preference acting at choice to be an ordinary driver of cooperation among strangers. Recovery results and the analyses added to the pre-registered plan are reported in Methods and \cref{sec:si-human}.

\section*{Discussion}
\label{sec:discussion}

Two interventions that look alike can act very differently on a learner. Changing what an agent is paid changes its incentives; changing the signal it learns from changes what it comes to hold as worth doing. The reward carries both, so an objective placed there does the second as well as the first, and it can reverse the behaviour it was meant to produce. The same division is drawn in the study of individual learning, where biases have been located at action selection and at the value update alike \cite{guitartmasip2012, palminterilebreton2022}. Nothing here is irrational for the individual agent: an inequality-averse learner that prefers a safe 100 to an unequal 110 is acting on its utility. The failure is collective: each agent acts on its preference, and together they provide the good less often than agents with no preference at all. This sharpens a classical result. Ng, Harada and Russell asked which reward transformations leave an agent's optimal policy unchanged and answered with the potential-based class \cite{ngharadarussell1999}; the question here is which transformations leave the sign of cooperation intact once agents must learn, and the answer, reservation dominance, is a different property: one governs where the optimum lies, the other whether cooperation survives learning. Because a transformation with no potential structure can still preserve cooperation, as the fair-share bonus placed in the reward does, reservation dominance is not contained in potential-based shaping.

The place this matters is the training of cooperative behaviour into systems whose objectives are learned from human judgement \cite{dafoe2021cooperative}. A reward model stands in for that judgement and the system is optimised against it \cite{christiano2017deep, ouyang2022training}, which places an other-regarding objective in the one channel that can rewrite what the system learns: where a learner has a safe option to fall back on, an objective installed in the reward can teach it that a successful but unequal outcome is worth less than doing nothing, a learned form of reward misspecification \cite{amodei2016concrete, skalse2022reward, pan2022effects}. The same reasoning points to a remedy that costs nothing in capability, installing such objectives at the point of action and leaving the learned signal truthful; that selection-side interventions, action biasing and policy shaping, can outperform reward shaping when the injected signal is imperfect has been found before in single-agent learning from human input \cite{knox2012reinforcement, griffith2013policy}. This is a hypothesis the result motivates and not a claim about any deployed system.

Earlier reports that placing prosocial preferences in the reward improves cooperation fit this account once the transform is examined. Peysakhovich and Lerer rewarded agents for their partners' payoffs alongside their own, a transform that rises with a successful outcome and so never ranks it below the safe option \cite{peysakhovichlerer2018}; Hughes and colleagues \cite{hughes2018} used inequity aversion in sequential social dilemmas \cite{leibo2017multiagent}, spatially and temporally extended games that provide no stateless safe option, with learners that bootstrap a value of future returns and so may keep a momentarily unequal outcome ranked above the fallback, a setting my condition does not cover. Najar and colleagues found the opposite sign, with the actions of others improving learning when fed into the reward \cite{najar2020}; there the routed signal is informational, carrying knowledge about the environment, while the preference I route is a goal the learner already holds. Closer to the present setting, reinforcement learners given a social-preference utility as their reward in a public-goods game can contribute less as the weight on inequity aversion rises \cite{buhren2023social}, the pattern learning-level placement predicts, though that work examines one placement only. Placement is the shared axis, and the content of what is placed sets the direction. The learning-level collapse recovers, through learning dynamics, a prediction of the canonical model of inequity aversion: that ``under certain conditions for the provision of a public good, a single selfish player is capable of inducing all other players to contribute nothing'' \cite{fehrschmidt1999}.

Whether placing an objective in the reward harms or helps turns on what the truth it overwrites favours. In the games studied here the profitable action is the cooperative one, so corrupting its recorded value suppresses cooperation. Where the individually profitable action is antisocial, an opportunity to exploit a partner, the same corruption pushes a learner away from it, and reward placement would then raise cooperation; I offer this as a prediction, since the games studied here contain no such action. Even there the mechanism would enforce equality alone. An inequality-averse reward is a function of the payoff vector, so an action that harms a partner and an honest one with the same unequal payoffs receive identical value and are discouraged together; the harmful action is never singled out. Learning-level placement suppresses inequality however it arises, and it comes to resemble honesty only where the one way to get ahead is to defect.

Several boundaries frame the claim. The setting is one of anonymous interaction: the learners hold no representation of who their partner is, so no reputation forms and no trust builds between particular players, and in the experiment partners are randomly rematched from round to round. The result speaks to cooperation among strangers and not to relationships that develop over repeated dealings. The two placements also differ in form as well as in position, the choice-level prior being a fixed target and the learning-level penalty a reactive one; the combined model and the restricted-model test bound how much this can account for. Blended into selection, each of the three inequality-averse forms sustains more cooperation than the same form in the reward, and in the transformer each recovers once removed; applied at selection as an undiluted penalty, the same forms suppress cooperation below the reward placement (Methods; \cref{sec:si-forms}). Reservation dominance keeps what is learned truthful; it does not guarantee that a term at selection leaves the agent room to learn. The four demonstrations show one regularity in settings that share no machinery, from a proof to a neural network to people, which suggests it belongs to learning itself rather than to any one model. Where a learned objective that depends on another agent's outcome is installed, more than how strongly it is held, decides whether an agent still learns what its actions are worth, and with it whether cooperation survives; the point at which that fails is fixed in advance by the payoff \mbox{constellation}.

\clearpage
\pagestyle{empty}
\begingroup
\setstretch{1.00}
\small
\setlength{\bibsep}{5pt plus 1pt}
\bibliographystyle{unsrtnat}
\bibliography{references}

@misc{amodei2016concrete,
  author        = {Amodei, Dario and Olah, Chris and Steinhardt, Jacob and Christiano, Paul and Schulman, John and Man{\'e}, Dan},
  title         = {Concrete Problems in {AI} Safety},
  year          = {2016},
  eprint        = {1606.06565},
  howpublished  = {arXiv:1606.06565},
  archivePrefix = {arXiv},
  primaryClass  = {cs.AI}
}

@article{bagnolilipman1989,
  author  = {Bagnoli, Mark and Lipman, Barton L.},
  title   = {Provision of Public Goods: Fully Implementing the Core through Private Contributions},
  journal = {The Review of Economic Studies},
  volume  = {56},
  number  = {4},
  pages   = {583--601},
  year    = {1989}
}

@misc{butlin2023,
  author        = {Butlin, Patrick and Long, Robert and Elmoznino, Eric and Bengio, Yoshua and Birch, Jonathan and Constant, Axel and Deane, George and Fleming, Stephen M. and others},
  title         = {Consciousness in Artificial Intelligence: Insights from the Science of Consciousness},
  year          = {2023},
  eprint        = {2308.08708},
  howpublished  = {arXiv:2308.08708},
  archivePrefix = {arXiv},
  primaryClass  = {cs.AI}
}

@article{cadsbymaynes1999,
  author  = {Cadsby, Charles Bram and Maynes, Elizabeth},
  title   = {Voluntary Provision of Threshold Public Goods with Continuous Contributions: Experimental Evidence},
  journal = {Journal of Public Economics},
  volume  = {71},
  number  = {1},
  pages   = {53--73},
  year    = {1999},
  doi     = {10.1016/S0047-2727(98)00049-8}
}

@article{camererho1999,
  author  = {Camerer, Colin F. and Ho, Teck-Hua},
  title   = {Experience-Weighted Attraction Learning in Normal Form Games},
  journal = {Econometrica},
  volume  = {67},
  number  = {4},
  pages   = {827--874},
  year    = {1999},
  doi     = {10.1111/1468-0262.00054}
}

@article{camererhochong2004,
  author  = {Camerer, Colin F. and Ho, Teck-Hua and Chong, Juin-Kuan},
  title   = {A Cognitive Hierarchy Model of Games},
  journal = {The Quarterly Journal of Economics},
  volume  = {119},
  number  = {3},
  pages   = {861--898},
  year    = {2004}
}

@inproceedings{christiano2017deep,
  author    = {Christiano, Paul F. and Leike, Jan and Brown, Tom B. and Martic, Miljan and Legg, Shane and Amodei, Dario},
  title     = {Deep Reinforcement Learning from Human Preferences},
  booktitle = {Advances in Neural Information Processing Systems},
  volume    = {30},
  pages     = {4299--4307},
  year      = {2017}
}

@article{crosonmarks2000,
  author  = {Croson, Rachel T. A. and Marks, Melanie Beth},
  title   = {Step Returns in Threshold Public Goods: A Meta- and Experimental Analysis},
  journal = {Experimental Economics},
  volume  = {2},
  number  = {3},
  pages   = {239--259},
  year    = {2000}
}

@article{dafoe2021cooperative,
  author  = {Dafoe, Allan and Bachrach, Yoram and Hadfield, Gillian and Horvitz, Eric and Larson, Kate and Graepel, Thore},
  title   = {Cooperative {AI}: Machines Must Learn to Find Common Ground},
  journal = {Nature},
  volume  = {593},
  number  = {7857},
  pages   = {33--36},
  year    = {2021},
  doi     = {10.1038/d41586-021-01170-0}
}

@article{fehrschmidt1999,
  author  = {Fehr, Ernst and Schmidt, Klaus M.},
  title   = {A Theory of Fairness, Competition, and Cooperation},
  journal = {The Quarterly Journal of Economics},
  volume  = {114},
  number  = {3},
  pages   = {817--868},
  year    = {1999},
  doi     = {10.1162/003355399556151}
}

@incollection{friedman1953,
  author    = {Friedman, Milton},
  title     = {The Methodology of Positive Economics},
  booktitle = {Essays in Positive Economics},
  publisher = {University of Chicago Press},
  address   = {Chicago, IL},
  pages     = {3--43},
  year      = {1953}
}

@article{guo2025deepseek,
  author  = {Guo, Daya and others},
  title   = {{DeepSeek-R1} Incentivizes Reasoning in {LLMs} through Reinforcement Learning},
  journal = {Nature},
  volume  = {645},
  pages   = {633--638},
  year    = {2025},
  doi     = {10.1038/s41586-025-09422-z}
}

@inproceedings{hughes2018,
  author    = {Hughes, Edward and Leibo, Joel Z. and Phillips, Matthew and Tuyls, Karl and Due{\~n}ez-Guzman, Edgar and Garc{\'i}a Casta{\~n}eda, Antonio and Dunning, Iain and Zhu, Tina and McKee, Kevin and Koster, Raphael and Roff, Heather and Graepel, Thore},
  title     = {Inequity Aversion Improves Cooperation in Intertemporal Social Dilemmas},
  booktitle = {Advances in Neural Information Processing Systems},
  volume    = {31},
  pages     = {3326--3336},
  year      = {2018}
}

@article{irisleeozkes2025,
  author  = {Iris, Doruk and Lee, So Jin and Ozkes, Ali I.},
  title   = {Cognitive Hierarchies in Threshold Public Good Games},
  journal = {Theory and Decision},
  year    = {2025},
  doi     = {10.1007/s11238-025-10033-3}
}

@article{knoch2006,
  author  = {Knoch, Daria and Pascual-Leone, Alvaro and Meyer, Kaspar and Treyer, Valerie and Fehr, Ernst},
  title   = {Diminishing Reciprocal Fairness by Disrupting the Right Prefrontal Cortex},
  journal = {Science},
  volume  = {314},
  number  = {5800},
  pages   = {829--832},
  year    = {2006},
  doi     = {10.1126/science.1129156}
}

@article{lockwood2016,
  author  = {Lockwood, Patricia L. and Apps, Matthew A. J. and Valton, Vincent and Viding, Essi and Roiser, Jonathan P.},
  title   = {Neurocomputational Mechanisms of Prosocial Learning and Links to Empathy},
  journal = {Proceedings of the National Academy of Sciences},
  volume  = {113},
  number  = {35},
  pages   = {9763--9768},
  year    = {2016},
  doi     = {10.1073/pnas.1603198113}
}

@article{mckelveypalfrey1995,
  author  = {McKelvey, Richard D. and Palfrey, Thomas R.},
  title   = {Quantal Response Equilibria for Normal Form Games},
  journal = {Games and Economic Behavior},
  volume  = {10},
  number  = {1},
  pages   = {6--38},
  year    = {1995},
  doi     = {10.1006/game.1995.1023}
}

@article{nagel1995,
  author  = {Nagel, Rosemarie},
  title   = {Unraveling in Guessing Games: An Experimental Study},
  journal = {The American Economic Review},
  volume  = {85},
  number  = {5},
  pages   = {1313--1326},
  year    = {1995}
}

@inproceedings{ngharadarussell1999,
  author    = {Ng, Andrew Y. and Harada, Daishi and Russell, Stuart J.},
  title     = {Policy Invariance Under Reward Transformations: Theory and Application to Reward Shaping},
  booktitle = {Proceedings of the Sixteenth International Conference on Machine Learning (ICML 1999)},
  pages     = {278--287},
  publisher = {Morgan Kaufmann},
  address   = {San Francisco, CA, USA},
  year      = {1999}
}

@inproceedings{ouyang2022training,
  author    = {Ouyang, Long and Wu, Jeff and Jiang, Xu and Almeida, Diogo and Wainwright, Carroll L. and Mishkin, Pamela and Zhang, Chong and Agarwal, Sandhini and Slama, Katarina and Ray, Alex and Schulman, John and Hilton, Jacob and Kelton, Fraser and Miller, Luke and Simens, Maddie and Askell, Amanda and Welinder, Peter and Christiano, Paul F. and Leike, Jan and Lowe, Ryan},
  title     = {Training Language Models to Follow Instructions with Human Feedback},
  booktitle = {Advances in Neural Information Processing Systems},
  volume    = {35},
  pages     = {27730--27744},
  year      = {2022}
}

@article{palfreyrosenthal1984,
  author  = {Palfrey, Thomas R. and Rosenthal, Howard},
  title   = {Participation and the Provision of Discrete Public Goods: A Strategic Analysis},
  journal = {Journal of Public Economics},
  volume  = {24},
  number  = {2},
  pages   = {171--193},
  year    = {1984}
}

@article{rabin1993,
  author  = {Rabin, Matthew},
  title   = {Incorporating Fairness into Game Theory and Economics},
  journal = {The American Economic Review},
  volume  = {83},
  number  = {5},
  pages   = {1281--1302},
  year    = {1993}
}

@article{rojekgiffin2023,
  author  = {Rojek-Giffin, Michael and Lebreton, Ma{\"e}l and Daunizeau, Jean and Fari{\~n}a, Andrea and Gross, J{\"o}rg and De Dreu, Carsten K. W.},
  title   = {Learning Rules of Engagement for Social Exchange within and between Groups},
  journal = {Proceedings of the National Academy of Sciences},
  volume  = {120},
  number  = {19},
  pages   = {e2218443120},
  year    = {2023},
  doi     = {10.1073/pnas.2218443120}
}

@article{samuelson1938,
  author  = {Samuelson, Paul A.},
  title   = {A Note on the Pure Theory of Consumer's Behaviour},
  journal = {Economica},
  volume  = {5},
  number  = {17},
  pages   = {61--71},
  year    = {1938}
}

@article{sen1977,
  author  = {Sen, Amartya K.},
  title   = {Rational Fools: A Critique of the Behavioral Foundations of Economic Theory},
  journal = {Philosophy \& Public Affairs},
  volume  = {6},
  number  = {4},
  pages   = {317--344},
  year    = {1977}
}

@inproceedings{skalse2022reward,
  author        = {Skalse, Joar and Howe, Nikolaus H. R. and Krasheninnikov, Dmitrii and Krueger, David},
  title         = {Defining and Characterizing Reward Hacking},
  booktitle     = {Advances in Neural Information Processing Systems},
  volume        = {35},
  year          = {2022},
  eprint        = {2209.13085},
  archivePrefix = {arXiv}
}

@book{vonneumannmorgenstern1944,
  author    = {von Neumann, John and Morgenstern, Oskar},
  title     = {Theory of Games and Economic Behavior},
  publisher = {Princeton University Press},
  address   = {Princeton, NJ},
  year      = {1944}
}

@article{rilling2002,
  author  = {Rilling, James K. and Gutman, David A. and Zeh, Thorsten R. and Pagnoni, Giuseppe and Berns, Gregory S. and Kilts, Clinton D.},
  title   = {A Neural Basis for Social Cooperation},
  journal = {Neuron},
  volume  = {35},
  number  = {2},
  pages   = {395--405},
  year    = {2002},
  doi     = {10.1016/S0896-6273(02)00755-9}
}

@article{sanfey2003,
  author  = {Sanfey, Alan G. and Rilling, James K. and Aronson, Jessica A. and Nystrom, Leigh E. and Cohen, Jonathan D.},
  title   = {The Neural Basis of Economic Decision-Making in the Ultimatum Game},
  journal = {Science},
  volume  = {300},
  number  = {5626},
  pages   = {1755--1758},
  year    = {2003},
  doi     = {10.1126/science.1082976}
}

@article{dequervain2004,
  author  = {de Quervain, Dominique J.-F. and Fischbacher, Urs and Treyer, Valerie and Schellhammer, Melanie and Schnyder, Ulrich and Buck, Alfred and Fehr, Ernst},
  title   = {The Neural Basis of Altruistic Punishment},
  journal = {Science},
  volume  = {305},
  number  = {5688},
  pages   = {1254--1258},
  year    = {2004},
  doi     = {10.1126/science.1100735}
}

@article{devaine2014,
  author  = {Devaine, Marie and Hollard, Guillaume and Daunizeau, Jean},
  title   = {The Social Bayesian Brain: Does Mentalizing Make a Difference When We Learn?},
  journal = {PLoS Computational Biology},
  volume  = {10},
  number  = {12},
  pages   = {e1003992},
  year    = {2014},
  doi     = {10.1371/journal.pcbi.1003992}
}

@article{padoaschioppa2006,
  author  = {Padoa-Schioppa, Camillo and Assad, John A.},
  title   = {Neurons in the Orbitofrontal Cortex Encode Economic Value},
  journal = {Nature},
  volume  = {441},
  number  = {7090},
  pages   = {223--226},
  year    = {2006},
  doi     = {10.1038/nature04676}
}

@article{rangel2008,
  author  = {Rangel, Antonio and Camerer, Colin and Montague, P. Read},
  title   = {A Framework for Studying the Neurobiology of Value-Based Decision Making},
  journal = {Nature Reviews Neuroscience},
  volume  = {9},
  number  = {7},
  pages   = {545--556},
  year    = {2008},
  doi     = {10.1038/nrn2357}
}

@article{bartra2013,
  author  = {Bartra, Oscar and McGuire, Joseph T. and Kable, Joseph W.},
  title   = {The Valuation System: A Coordinate-Based Meta-Analysis of {BOLD} {fMRI} Experiments Examining Neural Correlates of Subjective Value},
  journal = {NeuroImage},
  volume  = {76},
  pages   = {412--427},
  year    = {2013},
  doi     = {10.1016/j.neuroimage.2013.02.063}
}

@article{kableglimcher2007,
  author  = {Kable, Joseph W. and Glimcher, Paul W.},
  title   = {The Neural Correlates of Subjective Value during Intertemporal Choice},
  journal = {Nature Neuroscience},
  volume  = {10},
  number  = {12},
  pages   = {1625--1633},
  year    = {2007},
  doi     = {10.1038/nn2007}
}

@article{devaineevol2014,
  author  = {Devaine, Marie and Hollard, Guillaume and Daunizeau, Jean},
  title   = {Theory of Mind: Did Evolution Fool Us?},
  journal = {PLoS ONE},
  volume  = {9},
  number  = {2},
  pages   = {e87619},
  year    = {2014},
  doi     = {10.1371/journal.pone.0087619}
}

@article{williams1992simple,
  author  = {Williams, Ronald J.},
  title   = {Simple Statistical Gradient-Following Algorithms for Connectionist Reinforcement Learning},
  journal = {Machine Learning},
  volume  = {8},
  number  = {3--4},
  pages   = {229--256},
  year    = {1992},
  doi     = {10.1007/BF00992696}
}

@article{erevroth1998,
  author  = {Erev, Ido and Roth, Alvin E.},
  title   = {Predicting How People Play Games: Reinforcement Learning in Experimental Games with Unique, Mixed Strategy Equilibria},
  journal = {The American Economic Review},
  volume  = {88},
  number  = {4},
  pages   = {848--881},
  year    = {1998}
}

@book{fudenberglevine1998,
  author    = {Fudenberg, Drew and Levine, David K.},
  title     = {The Theory of Learning in Games},
  publisher = {MIT Press},
  address   = {Cambridge, MA},
  year      = {1998}
}

@article{boltonockenfels2000,
  author  = {Bolton, Gary E. and Ockenfels, Axel},
  title   = {{ERC}: A Theory of Equity, Reciprocity, and Competition},
  journal = {The American Economic Review},
  volume  = {90},
  number  = {1},
  pages   = {166--193},
  year    = {2000}
}

@article{charnessrabin2002,
  author  = {Charness, Gary and Rabin, Matthew},
  title   = {Understanding Social Preferences with Simple Tests},
  journal = {The Quarterly Journal of Economics},
  volume  = {117},
  number  = {3},
  pages   = {817--869},
  year    = {2002}
}

@article{kandori1993learning,
  author  = {Kandori, Michihiro and Mailath, George J. and Rob, Rafael},
  title   = {Learning, Mutation, and Long Run Equilibria in Games},
  journal = {Econometrica},
  volume  = {61},
  number  = {1},
  pages   = {29--56},
  year    = {1993}
}

@inproceedings{vaswani2017attention,
  author    = {Vaswani, Ashish and Shazeer, Noam and Parmar, Niki and Uszkoreit, Jakob and Jones, Llion and Gomez, Aidan N. and Kaiser, {\L}ukasz and Polosukhin, Illia},
  title     = {Attention is All You Need},
  booktitle = {Advances in Neural Information Processing Systems},
  volume    = {30},
  pages     = {5998--6008},
  year      = {2017}
}

@inproceedings{li2023emergent,
  author    = {Li, Kenneth and Hopkins, Aspen K. and Bau, David and Vi{\'e}gas, Fernanda and Pfister, Hanspeter and Wattenberg, Martin},
  title     = {Emergent World Representations: Exploring a Sequence Model Trained on a Synthetic Task},
  booktitle = {International Conference on Learning Representations},
  year      = {2023}
}

@article{candogan2011flows,
  author  = {Candogan, Ozan and Menache, Ishai and Ozdaglar, Asuman and Parrilo, Pablo A.},
  title   = {Flows and Decompositions of Games: Harmonic and Potential Games},
  journal = {Mathematics of Operations Research},
  volume  = {36},
  number  = {3},
  pages   = {474--503},
  year    = {2011}
}

@inproceedings{legacci2024geometric,
  author    = {Legacci, Davide and Mertikopoulos, Panayotis and Pradelski, Bary},
  title     = {A Geometric Decomposition of Finite Games: Convergence vs.\ Recurrence under Exponential Weights},
  booktitle = {Proceedings of the 41st International Conference on Machine Learning},
  series    = {Proceedings of Machine Learning Research},
  volume    = {235},
  pages     = {27137--27173},
  publisher = {PMLR},
  year      = {2024}
}

@article{stephan2009bayesian,
  author  = {Stephan, Klaas Enno and Penny, Will D. and Daunizeau, Jean and Moran, Rosalyn J. and Friston, Karl J.},
  title   = {{B}ayesian Model Selection for Group Studies},
  journal = {NeuroImage},
  volume  = {46},
  number  = {4},
  pages   = {1004--1017},
  year    = {2009}
}

@article{rigoux2014,
  author  = {Rigoux, Lionel and Stephan, Klaas Enno and Friston, Karl J. and Daunizeau, Jean},
  title   = {{B}ayesian Model Selection for Group Studies --- Revisited},
  journal = {NeuroImage},
  volume  = {84},
  pages   = {971--985},
  year    = {2014},
  doi     = {10.1016/j.neuroimage.2013.08.065}
}

@article{self1987asymptotic,
  author  = {Self, Steven G. and Liang, Kung-Yee},
  title   = {Asymptotic Properties of Maximum Likelihood Estimators and Likelihood Ratio Tests under Nonstandard Conditions},
  journal = {Journal of the American Statistical Association},
  volume  = {82},
  number  = {398},
  pages   = {605--610},
  year    = {1987}
}

@article{yamagishi2013behavioral,
  author  = {Yamagishi, Toshio and Mifune, Nobuhiro and Li, Yang and Shinada, Mizuho and Hashimoto, Hirofumi and Horita, Yutaka and Miura, Arisa and Inukai, Keigo and Tanida, Shigehito and Kiyonari, Toko and Takagishi, Haruto and Simunovic, Dora},
  title   = {Is Behavioral Pro-sociality Game-specific? {P}ro-social Preference and Expectations of Pro-sociality},
  journal = {Organizational Behavior and Human Decision Processes},
  volume  = {120},
  number  = {2},
  pages   = {260--271},
  year    = {2013}
}

@article{blanco2011within,
  author  = {Blanco, Mariana and Engelmann, Dirk and Normann, Hans-Theo},
  title   = {A Within-Subject Analysis of Other-Regarding Preferences},
  journal = {Games and Economic Behavior},
  volume  = {72},
  number  = {2},
  pages   = {321--338},
  year    = {2011}
}

@article{eckstein2022computational,
  author  = {Eckstein, Maria K. and Master, Sarah L. and Xia, Liyu and Dahl, Ronald E. and Wilbrecht, Linda and Collins, Anne G. E.},
  title   = {The Interpretation of Computational Model Parameters Depends on the Context},
  journal = {eLife},
  volume  = {11},
  pages   = {e75474},
  year    = {2022},
  doi     = {10.7554/eLife.75474}
}

@article{andre2026homo,
  author  = {Andre, Peter and Boneva, Teodora and Chopra, Felix and Falk, Armin},
  title   = {{Homo} Cooperans: Understanding the Nature of Human Cooperation},
  journal = {Science},
  volume  = {392},
  number  = {6802},
  pages   = {eaec9483},
  year    = {2026},
  doi     = {10.1126/science.aec9483}
}

@inproceedings{peysakhovichlerer2018,
  author    = {Peysakhovich, Alexander and Lerer, Adam},
  title     = {Prosocial Learning Agents Solve Generalized {Stag Hunts} Better than Selfish Ones},
  booktitle = {Proceedings of the 17th International Conference on Autonomous Agents and MultiAgent Systems},
  pages     = {2043--2044},
  year      = {2018}
}

@article{najar2020,
  author  = {Najar, Anis and Bonnet, Emmanuelle and Bahrami, Bahador and Palminteri, Stefano},
  title   = {The Actions of Others Act as a Pseudo-Reward to Drive Imitation in the Context of Social Reinforcement Learning},
  journal = {PLoS Biology},
  volume  = {18},
  number  = {12},
  pages   = {e3001028},
  year    = {2020},
  doi     = {10.1371/journal.pbio.3001028}
}

@incollection{daw2011trial,
  author    = {Daw, Nathaniel D.},
  title     = {Trial-by-Trial Data Analysis Using Computational Models},
  booktitle = {Decision Making, Affect, and Learning: Attention and Performance XXIII},
  editor    = {Delgado, Mauricio R. and Phelps, Elizabeth A. and Robbins, Trevor W.},
  publisher = {Oxford University Press},
  address   = {Oxford},
  pages     = {3--38},
  year      = {2011}
}

@article{bichler2025potentialness,
  author  = {Bichler, Martin and Legacci, Davide and Mertikopoulos, Panayotis and Oberlechner, Matthias and Pradelski, Bary},
  title   = {Characterizing the Convergence of Game Dynamics via Potentialness},
  journal = {Transactions on Machine Learning Research},
  year    = {2025}
}

@misc{alain2016understanding,
  author        = {Alain, Guillaume and Bengio, Yoshua},
  title         = {Understanding Intermediate Layers Using Linear Classifier Probes},
  year          = {2016},
  eprint        = {1610.01644},
  howpublished  = {arXiv:1610.01644},
  archivePrefix = {arXiv},
  primaryClass  = {stat.ML}
}

@article{chen2016otree,
  author  = {Chen, Daniel L. and Schonger, Martin and Wickens, Chris},
  title   = {{oTree}---An Open-Source Platform for Laboratory, Online, and Field Experiments},
  journal = {Journal of Behavioral and Experimental Finance},
  volume  = {9},
  pages   = {88--97},
  year    = {2016},
  doi     = {10.1016/j.jbef.2015.12.001}
}

@article{wilson2019ten,
  author  = {Wilson, Robert C. and Collins, Anne G. E.},
  title   = {Ten Simple Rules for the Computational Modeling of Behavioral Data},
  journal = {eLife},
  volume  = {8},
  pages   = {e49547},
  year    = {2019},
  doi     = {10.7554/eLife.49547}
}

@article{buhren2023social,
  author  = {B{\"u}hren, Christoph and Haarde, Jan and Hirschmann, Christian and Kesten-K{\"u}hne, Janis},
  title   = {Social Preferences in the Public Goods Game--An Agent-Based Simulation with {EconSim}},
  journal = {PLoS ONE},
  volume  = {18},
  number  = {3},
  pages   = {e0282112},
  year    = {2023},
  doi     = {10.1371/journal.pone.0282112}
}

@inproceedings{leibo2017multiagent,
  title     = {Multi-agent reinforcement learning in sequential social dilemmas},
  author    = {Leibo, Joel Z. and Zambaldi, Vinicius and Lanctot, Marc and Marecki, Janusz and Graepel, Thore},
  booktitle = {Proceedings of the 16th Conference on Autonomous Agents and Multiagent Systems (AAMAS)},
  pages     = {464--473},
  year      = {2017}
}

@inproceedings{pan2022effects,
  title     = {The effects of reward misspecification: Mapping and mitigating misaligned models},
  author    = {Pan, Alexander and Bhatia, Kush and Steinhardt, Jacob},
  booktitle = {International Conference on Learning Representations (ICLR)},
  year      = {2022}
}

@inproceedings{knox2012reinforcement,
  title     = {Reinforcement learning from simultaneous human and MDP reward},
  author    = {Knox, W. Bradley and Stone, Peter},
  booktitle = {Proceedings of the 11th International Conference on Autonomous Agents and Multiagent Systems (AAMAS)},
  year      = {2012}
}

@inproceedings{griffith2013policy,
  title     = {Policy shaping: Integrating human feedback with reinforcement learning},
  author    = {Griffith, Shane and Subramanian, Kaushik and Scholz, Jonathan and Isbell, Charles L. and Thomaz, Andrea L.},
  booktitle = {Advances in Neural Information Processing Systems (NeurIPS)},
  year      = {2013}
}

@article{nash1950,
  author={Nash, John F.}, title={The Bargaining Problem}, journal={Econometrica}, volume={18}, number={2}, pages={155--162}, year={1950}}

@article{guitartmasip2012,
  author={Guitart-Masip, Marc and Huys, Quentin J. M. and Fuentemilla, Llu\'{i}s and Dayan, Peter and D\"{u}zel, Emrah and Dolan, Raymond J.}, title={Go and No-go Learning in Reward and Punishment: Interactions between Affect and Effect},
  journal={NeuroImage}, volume={62}, number={1}, pages={154--166}, year={2012}}

@article{palminterilebreton2022,
  author={Palminteri, Stefano and Lebreton, Ma\"{e}l}, title={The Computational Roots of Positivity and Confirmation Biases in Reinforcement Learning},
  journal={Trends in Cognitive Sciences}, volume={26}, number={7}, pages={607--621}, year={2022}}

@article{palminteri2017importance,
  author={Palminteri, Stefano and Wyart, Valentin and Koechlin, Etienne}, title={The Importance of Falsification in Computational Cognitive Modeling},
  journal={Trends in Cognitive Sciences}, volume={21}, number={6}, pages={425--433}, year={2017}}

@article{greiner2015subject,
  author={Greiner, Ben}, title={Subject Pool Recruitment Procedures: Organizing Experiments with {ORSEE}},
  journal={Journal of the Economic Science Association}, volume={1}, number={1}, pages={114--125}, year={2015}}

@article{engel2011dictator,
  author={Engel, Christoph}, title={Dictator Games: A Meta Study},
  journal={Experimental Economics}, volume={14}, number={4}, pages={583--610}, year={2011}}

@article{fischbacher2001conditional,
  author={Fischbacher, Urs and G\"{a}chter, Simon and Fehr, Ernst}, title={Are People Conditionally Cooperative? Evidence from a Public Goods Experiment},
  journal={Economics Letters}, volume={71}, number={3}, pages={397--404}, year={2001}}

@inproceedings{vig2020causal,
  author    = {Vig, Jesse and Gehrmann, Sebastian and Belinkov, Yonatan and Qian, Sharon and Nevo, Daniel and Singer, Yaron and Shieber, Stuart},
  title     = {Investigating Gender Bias in Language Models Using Causal Mediation Analysis},
  booktitle = {Advances in Neural Information Processing Systems},
  volume    = {33},
  pages     = {12388--12401},
  year      = {2020}
}

@inproceedings{meng2022locating,
  author    = {Meng, Kevin and Bau, David and Andonian, Alex and Belinkov, Yonatan},
  title     = {Locating and Editing Factual Associations in {GPT}},
  booktitle = {Advances in Neural Information Processing Systems},
  volume    = {35},
  pages     = {17359--17372},
  year      = {2022}
}

@inproceedings{bansal2021stitching,
  author    = {Bansal, Yamini and Nakkiran, Preetum and Barak, Boaz},
  title     = {Revisiting Model Stitching to Compare Neural Representations},
  booktitle = {Advances in Neural Information Processing Systems},
  volume    = {34},
  pages     = {225--236},
  year      = {2021}
}

@article{binz2025centaur,
  author  = {Binz, Marcel and Akata, Elif and Bethge, Matthias and Br{\"a}ndle, Franziska and Callaway, Fred and Coda-Forno, Julian and Dayan, Peter and Demircan, Can and Eckstein, Maria K. and {\'E}ltet{\H{o}}, No{\'e}mi and Griffiths, Thomas L. and Haridi, Susanne and others},
  title   = {A Foundation Model to Predict and Capture Human Cognition},
  journal = {Nature},
  volume  = {644},
  number  = {8078},
  pages   = {1002--1009},
  year    = {2025},
  doi     = {10.1038/s41586-025-09215-4}
}

@inproceedings{loshchilov2019decoupled,
  author    = {Loshchilov, Ilya and Hutter, Frank},
  title     = {Decoupled Weight Decay Regularization},
  booktitle = {International Conference on Learning Representations},
  year      = {2019}
}

@inproceedings{hoffmann2022chinchilla,
  author    = {Hoffmann, Jordan and Borgeaud, Sebastian and Mensch, Arthur and Buchatskaya, Elena and Cai, Trevor and Rutherford, Eliza and de Las Casas, Diego and Hendricks, Lisa Anne and Welbl, Johannes and Clark, Aidan and Hennigan, Thomas and Noland, Eric and Millican, Katherine and van den Driessche, George and Damoc, Bogdan and Guy, Aurelia and Osindero, Simon and Simonyan, Kar{\'e}n and Elsen, Erich and Vinyals, Oriol and Rae, Jack and Sifre, Laurent},
  title     = {An Empirical Analysis of Compute-Optimal Large Language Model Training},
  booktitle = {Advances in Neural Information Processing Systems},
  volume    = {35},
  year      = {2022}
}
\endgroup

\onecolumn
\setcounter{section}{0}
\renewcommand{\thesection}{S\arabic{section}}
\renewcommand{\thesubsection}{S\arabic{section}.\arabic{subsection}}
\setcounter{figure}{0}\renewcommand{\thefigure}{S\arabic{figure}}\renewcommand{\theHfigure}{S\arabic{figure}}
\setcounter{table}{0}\renewcommand{\thetable}{S\arabic{table}}

\section*{Methods}

\subsection*{Threshold public-goods game}\label{sec:methods-game}
Two players, each endowed with 100 tokens, simultaneously choose a contribution $c_i \in \{0,20,40,60,80,100\}$. The public good is provided only when the contributions reach a threshold, $c_i + c_j \ge 120$, in which case each player receives a value of 90; otherwise both endowments are refunded. A player's payoff is $\pi_i = 100 - c_i + 90\,\mathbf{1}(c_i + c_j \ge 120)$ on success and $\pi_i = 100$ on failure (\cref{fig:placement}b).

The game was derived to isolate the question the paper asks, and its features follow from five requirements. There is a safe outside option that fixes a reference payoff, $r_0 = 100$, obtained by contributing nothing, whatever the partner does. There is a cooperative action that is individually profitable yet can leave its taker behind: contributing 80 against a partner's 40 clears the threshold and returns 110, while the partner receives 150. There is a fair split both players can reach, each contributing 60 for 130 apiece, the outcome that maximises the product of the two players' gains over the safe option \cite{nash1950}. The threshold supplies a coordination structure. And the refund removes payoff risk, so that the operative tension is between the gain from cooperating and the inequality that success can create; with a player's stake never at risk, loss aversion has nothing to act on and the disadvantageous-inequality term is what remains.

\subsection*{Experience-weighted attraction and the four placements}\label{sec:methods-ewa}
Learning follows the experience-weighted attraction model \cite{camererho1999}, in its averaging form. Each action $j$ carries an attraction $A_j$, updated after a round in which the agent played $k$ against a partner contribution $c_p$,
\begin{equation}\label{eq:ewa-update}
A_j^{t+1} = \phi\,A_j^{t} + (1-\phi)\,w_j\,\pi_j(c_p), \qquad w_j = \begin{cases} 1 & j = k,\\[2pt] \delta & j \neq k,\end{cases}
\end{equation}
where $\pi_j(c_p)$ is the payoff action $j$ would have earned against $c_p$, $\phi$ is the memory decay and $\delta$ is the counterfactual weight: at $\delta = 0$ only the chosen action updates and the agent learns by reinforcement, at $\delta = 1$ every action updates by its forgone payoff as in weighted fictitious play, and intermediate values blend the two \cite{erevroth1998, fudenberglevine1998}. Actions are drawn by a softmax over attractions,
\begin{equation}\label{eq:softmax}
P(j) = \frac{\exp(\lambda A_j)}{\sum_k \exp(\lambda A_k)},
\end{equation}
with inverse temperature $\lambda$, the precision parameter of quantal response equilibrium \cite{mckelveypalfrey1995}. In simulation I hold $\phi$ at $0.9$, within the range Camerer and Ho estimate, and $\lambda$ at $0.1$ in the home game; in the experiment $\phi$ is fitted for each participant and $\lambda$ once at the group level, since the two trade off and are weakly identified when estimated together \cite{daw2011trial}.

The preference enters at one of two points, which gives the four models. At learning-level it transforms the payoff before the update, replacing $\pi_j$ in \cref{eq:ewa-update} with the Fehr--Schmidt utility \cite{fehrschmidt1999}
\begin{equation}\label{eq:fs}
U_j = \pi_j - \omega\,\max(\pi'_j - \pi_j,\,0) - \tfrac{\omega}{2}\,\max(\pi_j - \pi'_j,\,0),
\end{equation}
with $\pi'_j$ the partner's payoff and $\omega$ the fairness weight; envy carries weight $\omega$ and guilt half of it, which keeps the asymmetry central to the model, that disadvantageous inequality stings more. At choice-level it leaves the update on raw payoffs and blends a fixed fair-share prior $F$ into the softmax,
\begin{equation}\label{eq:choiceblend}
P(j) = \frac{\exp\!\big(\lambda[(1-\omega)A_j + \omega F_j]\big)}{\sum_k \exp\!\big(\lambda[(1-\omega)A_k + \omega F_k]\big)}, \\ \qquad F_j = 130 - \tfrac{1}{2}\,\lvert a_j - 60\rvert,
\end{equation}
so that $F$ peaks at the fair contribution and equals $(100,110,120,130,120,110)$ across the six actions $a_j$. The prior sits on the payoff scale, so the blend needs no rescaling; at $\omega = 0$ the model is pure learning, and at $\omega = 1$ the agent follows the prior. The prior is a preference for contributing the fair share, closer to a norm than to a belief about the partner. The combined model activates both channels. The two placements differ in form because the two positions admit different objects: any function of the realised payoffs can be written into the reward, whereas an inequality term at selection needs a forecast of the partner's contribution, which confounds it with the counterfactual weight. The comparison with the form held fixed is reported below.

\subsection*{Reservation dominance and the placement asymmetry}\label{sec:methods-fidelity}
Call the value an architecture supplies to its update for action $j$ the reward signal $s_j$. The architecture preserves \emph{reservation dominance}, relative to the safe option that returns $r_0$, if this signal keeps every profitable action ranked above the safe option,
\begin{equation}\label{eq:fidelity}
\pi_j > r_0 \;\Longrightarrow\; s_j > r_0 .
\end{equation}
An agent whose signal preserves reservation dominance may still choose poorly, since the prior and the stochastic rule move it about, but it never learns that a genuinely profitable action is worse than doing nothing. For a transform that only subtracts from the payoff, as the three inequality-averse forms do, the condition is equivalent to $s_j>r_0\iff\pi_j>r_0$ (\cref{lem:twosided}).

The two placements differ in kind on this property. Choice-level placement has it for free: the update in \cref{eq:ewa-update} always receives the raw payoff, so no successful outcome is ever recorded below $r_0$, at every counterfactual weight $\delta$. Learning-level placement need not have it, because the Fehr--Schmidt transform of \cref{eq:fs} reads the partner's payoff and can record a successful but disadvantaged outcome below $r_0$ once $\omega$ passes the threshold $\omega^{*}$ of \cref{eq:omegastar}. A transformation increasing in the agent's own payoff alone cannot break reservation dominance, since a monotone map preserves the ranking against the safe option; the violation needs a term that depends on another agent's outcome, which the standard other-regarding preferences supply \cite{fehrschmidt1999, boltonockenfels2000, charnessrabin2002}. The formal statement follows; the conditions it requires and the proofs are in \cref{app:proofs}.

\begin{theorem}[Placement asymmetry]\label{thm:placement}
Let the game have a safe option that returns $r_0\ge 0$ to both players, and let learning follow \cref{eq:ewa-update,eq:softmax} from equal initial attractions.
\begin{enumerate}[label=\textup{(\roman*)}, leftmargin=2.4em, itemsep=1pt, topsep=2pt]
\item Under choice-level placement the signal equals the payoff at every outcome, so reservation dominance holds for every $\omega$, every $\delta$ and every prior.
\item Under learning-level placement with the transform of \cref{eq:fs}, reservation dominance holds if and only if $\omega<\min(\alpha^{*},2\beta^{*})$, where $\alpha^{*}$ is the smallest value of $\rho/\Delta$ over the profitable outcomes that leave the agent behind and $\beta^{*}$ the smallest value of $\rho/\lvert\Delta\rvert$ over those that leave it ahead. In the home game this is $\omega<\omega^{*}=1/4$; for the ERC and Charness--Rabin forms the thresholds are $1/2$ and $5/12$.
\item In the choice between the safe option and an action that is profitable but leaves the agent behind, against a partner who does not change, a learning-level learner takes the action with probability above, equal to, or below one half in every round after the first according as $\omega$ is below, equal to, or above $\rho/\Delta$, for every $\phi$, $\delta$ and $\lambda$. A choice-level learner takes it with probability at least one half at every $\omega$, provided the prior does not favour the safe option.
\item In the home game with best-response choice and two learners of counterfactual weight $\delta$: under learning-level placement the fair split can hold play at every $\omega$, the unequal provision $(80,40)$ only while $\omega<(110-100\,\delta)/40$, and every failing profile with contributions of at most $40$ at every $\delta<1$ once $\omega\ge 1/4$; under choice-level placement the fair split can hold play at every $\omega$ and is the only profile that can once $\omega\ge(110-100\,\delta)/(120-100\,\delta)$.
\end{enumerate}
\end{theorem}

\begin{proof}
(i) is \cref{prop:preservation}. (ii) is \cref{prop:threshold} with \cref{cor:forms}. (iii) is \cref{thm:sign}. (iv) follows from \cref{thm:lockin} with \cref{prop:lock-learning,prop:lock-choice}.
\end{proof}

\emph{Outline of the argument.} Contributing nothing pays $r_0=100$ whatever the partner does, since the threshold then cannot be met, so it is a safe option. (i) Under choice-level placement the update of \cref{eq:ewa-update} receives $s_j=\pi_j$ for every action in every round, so \cref{eq:fidelity} holds by identity; the counterfactual weight $\delta$ changes how strongly each action is updated, not the signal it is updated with, so this holds at every $\delta$. (ii) Under learning-level placement, an action that succeeds with $\pi_j>r_0$ while the partner earns $\pi'_j>\pi_j$ is recorded as $U_j=\pi_j-\omega(\pi'_j-\pi_j)$, the guilt term being zero, and $U_j<r_0$ exactly when $\omega>(\pi_j-r_0)/(\pi'_j-\pi_j)$, the threshold of \cref{eq:omegastar}; an outcome in which both players earn the same is recorded at its raw payoff for every $\omega$. The two cells of the home game where this happens are marked in \cref{fig:placement}b. The ERC form, $\pi_j-\tfrac{\omega}{2}\lvert\pi'_j-\pi_j\rvert$, and the difference-averse Charness--Rabin form, $\pi_j-\omega[0.6\max(\pi'_j-\pi_j,0)+0.1\max(\pi_j-\pi'_j,0)]$, also fall with the shortfall and push the carry below $r_0$ once $\omega$ exceeds 0.50 and 0.42. (iii) Both terms of \cref{eq:fs} subtract, so $U_j\le\pi_j$ in every round, and \cref{eq:ewa-update} is increasing in the signal it receives. For any fixed sequence of choices and partner contributions, a learning-level learner therefore holds an attraction for each action no higher than a choice-level learner would, and strictly lower for an action once it has been recorded behind its partner; beyond $\omega^{*}$ that record lies below the $r_0$ the safe option always returns. The argument needs only an update that increases in its signal, which reinforcement and fictitious play share \cite{erevroth1998, fudenberglevine1998}. (iv) A contribution $c$ never leaves its contributor behind on success, and is in this sense envy-immune, if and only if $c\le60$, half the threshold: when the threshold is met the partner gave at least $120-c$ and so earns at most $70+c$, against the contributor's $190-c$. In the home game the guilt term cannot push these contributions below $r_0$ either, for any $\omega\le1$, so the fair split keeps its value under learning-level placement and is the harbour to which those agents retreat.

\subsection*{Simulations and cross-game battery}\label{sec:methods-sims}
For the home game I simulated all pairings on an $11 \times 11$ grid of $(\delta, \omega)$, each from 0 to 1 in steps of 0.1, giving 121 learner types and $121^2 = 14{,}641$ ordered pairs, the two members of a pair sharing the placement; each pair played 100 rounds and was repeated over 50 simulations, with $\phi$ and $\lambda$ held fixed. Cooperation is measured as coordination, the share of rounds in which the threshold is met, averaged over the last 33 of 100 rounds, simulations and grid cells, and the reported rate for each placement is this grid mean; confidence intervals are 95\% bootstrap intervals over simulations, and separations are read from their non-overlap. The placement gap stays between 0.20 and 0.25 as the decay $\phi$ runs from 0.5 to 0.99, and widens from 0.06 to 0.46 as the inverse temperature $\lambda$ rises from 0.02 to 0.30 (\cref{tab:si-homerobust}). To test the threshold directly, I reduced the game to contributions of 40 and 80 and varied the payoff $S$ of a failed round from 80 to 100, which moves the predicted $\omega^{*}=(110-S)/40$ from 0.75 to 0.25. The weight at which learning-level cooperation falls to one half follows the prediction closely ($R^{2}=0.9997$), at an offset of 0.16 to 0.18; an offset is expected, since $\omega^{*}$ marks where a single agent's ranking flips, whereas halving is measured on pairs that can still meet at the symmetric success, which envy never touches. That $\omega^{*}$ is a property of the game and not of the learning rule can be shown at the level of a single carry decision: at exactly $\omega^{*}$ the probability that a label-symmetric learner repeats the carry is one half in every round, and seven learners spanning experience-weighted attraction, $Q$-learning, Roth--Erev, policy gradient and logit best response confirm it, carrying more than half below $\omega^{*}$ and less above, with the crossing at $0.500$ to within $0.01$ (\cref{thm:tie,thm:sign}; \cref{fig:si-mechanism}d).

The same four placements were run on a battery of eight two-player games (\cref{tab:si-games}), holding the learner, the grid and the protocol of the home game fixed and varying only the game. The fair prior is rebuilt for each game to peak at the outcome the Nash bargaining solution selects, and is flat in the two coordination controls, where no single action is fair, so that there a choice-level prior can only dilute the softmax; the inverse temperature is held at 0.1 for the three public-goods games and set to $8$ divided by the payoff range for the five two-action games, which holds the effective choice sharpness comparable across games spanning different payoff scales. Coordination is measured on a scale native to each game, so only the sign of each placement's effect and which games show the largest and smallest gaps carry across the battery; the magnitudes do not. Each game is placed on the potential-to-harmonic spectrum by its potentialness, computed from the flows decomposition of \citet{candogan2011flows} in the normalised measure of \citet{bichler2025potentialness}, which is 0.65 for the home game and 1.00 for the other seven; this enters as a domain check, since reservation dominance is defined only where the learning dynamics settle, which a purely harmonic game never does \cite{legacci2024geometric}.

For groups, the threshold game, the linear public good and a weakest-link stag hunt were extended to $n$ players, with $n$ from 2 to 12. The threshold scales as $60n$, so the fair share stays at 60; the Fehr--Schmidt terms are averaged over the other $n-1$ players; the linear game's marginal per-capita return is $1.2/n$, which keeps it a social dilemma at every size; in the weakest-link stag hunt every player must choose stag for the efficient payoff, and cooperation is the share choosing it; and each group is made of agents of a single type.

To separate position from form, I also placed each of the three inequality-averse forms at selection on the diagonal of the home-game grid, in two ways: as a convex blend, $(1-\omega)A_j+\omega U_j$, and as an undiluted penalty, $A_j+(U_j-\pi_j)$, with $U_j$ computed against the partner's last contribution and absent in the first round. Blended, the forms sustain cooperation of 0.69 to 0.70, against 0.57 to 0.59 when the same forms sit in the reward; as a penalty they sustain 0.52 to 0.54, and every one of these differences has a 95\% interval that excludes zero (\cref{tab:si-forms}). Decomposing the blend's advantage by the counterfactual weight $\delta$ shows it is largely a property of selection dynamics rather than of the preference: blending the raw best-response payoff alone, carrying no inequality term, reproduces most of the blend's gain over reward placement, and the marginal contribution of the inequality term at selection is small and at low $\delta$ negative (\cref{tab:si-bydelta}). The undiluted penalty, which holds the inequality coefficient fixed, falls below reward placement at low $\delta$ and is level with it above, and at $\delta=1$ placement is immaterial. In the attraction model, holding the form fixed therefore does not by itself establish that moving inequality aversion to selection raises cooperation; the robust comparison is between the two natural placements, a fair-share target at choice against an inequality penalty in the reward. In the transformer, where the same Fehr--Schmidt term is placed at selection or in the reward under the same protocol, it does: with the term active the network coordinates in 0.56 of rounds at selection against 0.004 in the reward (three seeds; \cref{tab:si-forms}).

\subsection*{Transformer architecture and training}\label{sec:methods-transformer}

To test whether the threshold survives in a system sharing none of the assumptions of the attraction model, I trained a decoder-only transformer from scratch to play the game \cite{vaswani2017attention}. The network has four layers, four attention heads and a model width of 128, $847{,}872$ parameters, a vocabulary of 25 tokens and a context of 401 positions; when it plays, a separate linear policy head of 774 parameters maps the last position to the six contributions. Attention is causal over the full history with learned positional embeddings and no relative or rotary encoding, so that no past round is down-weighted by position and the comparison with the attraction model turns on placement alone. Each block applies layer normalisation before its attention and before its feed-forward layer, which uses GELU activations, and the input and output token embeddings are shared.

A self-supervised network learned the game by next-token prediction, the objective with which language models trained on transcripts of human choices come to predict behaviour \cite{binz2025centaur}, on a corpus of 5{,}400 hundred-round games between attraction learners carrying no fairness term, each written out from both seats (\cref{fig:transformer}a), so that competent play was available to imitate while fair play was not privileged; it was trained for 3{,}000 steps and is the network the probes below are fitted to. The networks that play were trained fresh, not from it, by REINFORCE policy gradient \cite{williams1992simple} on their own realised payoff, blended throughout with the same next-token objective, with a discount of 0.99 and an entropy bonus of 0.01; the seed-banded results use batches of 128 sixty-round episodes trained for eighty steps, and the single-seed free-rider models batches of 64 hundred-round episodes trained for 1{,}500 steps. The fairness preference was placed at the same two points as in the attraction model: at learning-level by applying the Fehr--Schmidt transform to the reward before the policy-gradient update, and at choice-level by a convex blend of the fair-share prior into the output logits, the prior multiplied by the attraction model's inverse temperature of 0.1 to bring it onto the logit scale. The counterfactual weight $\delta$ maps here to the mixture between reinforcement from the network's own play and the retained next-token objective, set to 0.5 in the main runs. All networks were trained with AdamW \cite{loshchilov2019decoupled} at a learning rate of $3\times10^{-4}$, scaled with width only in the size sweep below, with a weight decay of 0.1, moment decay rates of 0.9 and 0.95 and gradients clipped at a norm of 1; the policy-gradient advantage was the discounted return from each round onward, less its batch mean at that round and divided by the standard deviation of these centred returns. Training used no dropout, and a log-probability consistency check between the rollout and recomputed policy agreed to within $4\times10^{-6}$ at every checkpoint, so that the gradients reflected the intended objective.

For the network, cooperation is the share of the last eight rounds of an episode in which the threshold is met, averaged over a batch of episodes. The threshold was located by sweeping $\omega$ over eleven values and recording the weight at which cooperation against a fixed free-riding partner fell below one half, interpolated between neighbouring values. To confirm that the threshold is set by the payoffs and holds regardless of network size, the sweep was repeated across four network sizes from about 128,000 to 6.4 million parameters, at five weights (0, 0.2, 0.25, 0.3 and 0.6) and two seeds, varying depth, width and the number of heads together with the head dimension held at 32, and with the learning rate scaled by $\sqrt{128/d_{\mathrm{model}}}$ in the model width $d_{\mathrm{model}}$. Robustness to the form of the preference used the ERC \cite{boltonockenfels2000} and difference-averse Charness--Rabin \cite{charnessrabin2002} models. To test whether a placement had shaped what the network learned, each network was trained with its fairness term and then evaluated with the term removed; a term at selection can be lifted at test time, whereas a term in the reward acts only during training, so a network trained with it is evaluated as it is. The tent prior and all three forms were compared this way against the free-rider at $\omega=0.6$ over three seeds. To ask whether the divergence belongs to the pair, the network also played a pool of attraction learners that either carried no fairness term or shared its placement, at $\omega=0.6$ over five seeds. Two further controls support the placement reading. Doubling the cliff budget leaves the learning-level network collapsed but carries the choice-level network to full provision, which is what a transient selection bias that the gradient can absorb should do. And sweeping the Fehr--Schmidt term at selection across $\omega$, rather than fixing it at 0.6, the network coordinates with the term active and recovers once it is removed at every weight up to 0.8, failing only at $\omega=1$, where the nudge is strong enough that the policy beneath it never forms (\cref{sec:si-transformer}).

The self-supervised corpus holds about 4.3 million tokens, with 540 of its 10{,}800 written-out games held out, which puts the network well below the compute-optimal ratio of about 20 training tokens per parameter \cite{hoffmann2022chinchilla}; at a batch of 64 it passed over its training data about 19 times, and its training and validation losses ended at 0.303 and 0.305. The placement result does not rest on the corpus: with the next-token term removed, so that the network learns from its own play alone, cooperation against the free-rider at $\omega=0.6$ is 0.98 under choice-level placement and 0.00 under learning-level placement (one seed). Across the size sweep the corpus is fixed while the parameters grow fiftyfold, from about 32 to 0.6 tokens per parameter, and the threshold stays at 0.22 to 0.23 in every network that coordinates reliably without a preference.

\subsection*{Representation probing and activation patching}
To locate where in the network the effect is carried I used two tools. Linear probes \cite{alain2016understanding} were fitted by ridge regression to the frozen residual stream of the self-supervised network at each layer, from the embedding through the four blocks to the final layer norm, and asked to recover each agent's counterfactual weight from the mean-pooled activations; decodability was highest at the final block, with a cross-validated coefficient of determination near $0.79$, and fell after the layer norm, which strips the per-position scale that carries part of the signal, so the causal interventions target the final block \cite{li2023emergent}. Two causal interventions were used, each comparing a faithful network, trained on the true payoff, with a corrupted one, trained with the Fehr--Schmidt transform in its reward at $\omega=0.6$. An activation patch, adapted from the causal interventions used to locate computations inside language models \cite{vig2020causal,meng2022locating}, spliced the faithful model's residual stream, taken before the final layer norm at the last position of each round, into the corrupted model, and the reverse, with a norm-matched random vector as a control against an effect of activation magnitude; and a head-and-trunk swap, a form of model stitching without a trained stitching layer \cite{bansal2021stitching}, exchanged the learned policy head and the trunk beneath it between a faithful and a corrupted model. With the next-token term at its default weight, the two networks' trunks stay almost parallel (cosine 0.99 over four seeds), swapping the policy head moves cooperation by 0.97 and swapping the trunk by 0.02, and the patch, which acts on the trunk, leaves the corrupted network at zero. Without that term the two trunks become anti-aligned (cosine $-0.44$), the trunk carries the whole effect, and the patch restores the corrupted network's cooperation from 0.000 to 0.996, against 0.037 for the norm-matched control, while the reverse patch breaks the faithful network (0.001). Retraining on the true payoff undoes the corruption in both regimes (0.998 and 0.999); where the trunk has to be rebuilt this takes longer than training a fresh network, 44 steps against 7 to reach a cooperation of one half (\cref{fig:transformer}b; \cref{fig:si-trinternals}).

\subsection*{Laboratory experiment}\label{sec:methods-lab}
Forty-two participants took part across two sessions at the Laboratoire d'\'Economie Exp\'erimentale de Paris at the Paris School of Economics, in an experiment implemented in oTree \cite{chen2016otree}. Participants were recruited through ORSEE \cite{greiner2015subject}; 27 were women and 15 men, aged 19 to 71 (median 34), and the sessions, of 20 and 22 participants, were held on 6 and 15 May 2026. All materials were in French (\cref{app:materials}). The study was approved through departmental ethics review at the London School of Economics and Political Science (reference 726294) and pre-registered before data collection (AsPredicted \#289177, \url{https://aspredicted.org/ix5uv9.pdf}); all participants gave informed consent. Each participant played 100 rounds of the threshold public-goods game with partners randomly rematched each round, followed by two auxiliary tasks: a $p$-beauty contest \cite{nagel1995}, guessing two-thirds of the group average, and a bilateral dictator game. Payment was a show-up fee of eight euros, the earnings from three randomly drawn rounds of the threshold game, a prize of five euros in the beauty contest and the dictator-game allocations. Instructions were framed in neutral language and did not mention fairness, cooperation or the other participant's welfare. Beliefs about the partner were not elicited; participants were led to treat the partner as part of the environment, so that the fitted parameters would reflect the learning process and would not be shaped by the act of stating a belief.

The four learning models were fitted to each participant's sequence of contributions by maximum likelihood, computing each round the probability the model assigned to the observed choice given the observed partner contribution, and optimising by L-BFGS-B from 20 random starting points with $\delta$, $\omega$ and $\phi$ bounded in $[0.001, 0.999]$. The inverse temperature was estimated once at the group level by grid search, giving 0.08, and held fixed across participants, because $\lambda$ and $\phi$ trade off and are weakly identified when fitted jointly per participant \cite{daw2011trial}; a per-participant estimate, the pre-registered robustness check, changes the best-fitting model for 16 of the 42 participants but moves none between choice-level and learning-level. Model comparison was hierarchical: a likelihood-ratio test against pure learning first identified the participants for whom a fairness model improved fit, and among those the Akaike information criterion selected between choice-level, learning-level and combined placement. I report the number of participants who pass this test, the placement that fits best among them, and the summed criterion across all participants. Parameters settling within 0.001 of a bound were flagged \cite{daw2011trial}. The likelihood-ratio test used the conventional critical value of 3.84, which is conservative here because $\omega$ is tested at its boundary, where the null distribution is an equal mixture of $\chi^2_0$ and $\chi^2_1$ \cite{self1987asymptotic}. Parameter and model recovery were run on synthetic data before fitting \cite{wilson2019ten}: the counterfactual weight was recovered best (correlation between true and recovered values 0.62), the fairness weight moderately (0.40) and the decay moderately (0.44); the fairness weight was better recovered under choice-level placement than under learning-level (0.47 against 0.35), the identifiability asymmetry the design predicts, and data generated under one fairness placement were assigned to the other in at most 2\% of cases, although many were credited to pure or combined learning.

The task order, the four models and their estimation, the hierarchical comparison, the two cross-validations, the parameter and model recovery and the target sample of 36 to 48 participants follow the pre-registration. Three analyses were added and are not confirmatory: a random-effects Bayesian model comparison with its protected exceedance probability \cite{stephan2009bayesian, rigoux2014}; the Bayesian information criterion, as a check on the winner; and the refit of choice-level winners with the counterfactual weight fixed at zero. Exclusions followed the pre-registration: participants who did not complete all rounds, or who exceeded a thirty-second response limit on more than ten rounds, were to be removed; no participant met either criterion. Several further checks support the human result. The choice-level fit is not a bare focal point at the fair contribution: a graded fair-share prior fits better than a spike at 60 by a summed Akaike information criterion of 106 across participants. A behavioural test for reward-side envy returns a bounded null: after contributing 80 or 100 on a success, when a participant's own payoff is fixed and only the partner's varies, the repeat rate does not move with how far behind the participant is (within-person coefficient $+0.011$, 95\% CI $[-0.022, +0.044]$), an effect equivalence testing places below a strong envy effect but cannot rule out a moderate one, in line with the design's power. The full analyses are in \cref{sec:si-human}.

\subsection*{Statistics and reproducibility}
Simulation cooperation rates are reported as grid means with 95\% bootstrap confidence intervals over independent simulations, and separations between placements are established by non-overlap of these intervals. Sign comparisons across the eight-game battery were corrected for multiple comparisons by the Holm method over all eight games. The transformer threshold is the collapse point of cooperation against a fixed partner, reported for the main network as a band across five random seeds. In the experiment the confirmatory comparison was the ordering of the choice-level and learning-level models by the Akaike information criterion, and the reported power of 80\% to detect a standardised effect of 0.39 refers to a one-sided test on all 42 participants. Where a quantity is summarised across seeds or simulations the centre is the mean and the interval is the bootstrap interval or the standard deviation across seeds. Random seeds were fixed and recorded.

\subsection*{Computation}
The simulations, the model fits and the transformer runs were carried out in Google Colab notebooks under Python 3.13.15, with NumPy 2.1.3, SciPy 1.16.3, pandas 2.2.3, statsmodels 0.14.6 and scikit-learn 1.6.1; each of these notebooks saved its package versions and a checksum of the shared simulation engine with its results. The attraction-model simulations, the game battery and the fits to the experiment ran without a graphics processing unit (GPU). The transformer was trained in PyTorch 2.11.0, built for CUDA 12.8, on a single NVIDIA L4 GPU. The models are small, the networks ranging from about 128,000 to 6.4 million parameters with the main one at 847,872, and no result reported here needed more than one GPU. The experiment ran in oTree 6.0.14.

\subsection*{Data availability}
The saved output of every simulation and training run reported here will be released in a public repository. The data from the experiment are held under the terms of the participants' consent, which does not permit their public release; the fits for every participant are reported in \cref{tab:si-participants}.

\subsection*{Code availability}
The code that generates every result, figure and table, together with a script that checks the formal results numerically, will be released in the same repository.

\subsection*{Acknowledgements}
I am grateful to Ma\"el Lebreton for his guidance and for many helpful discussions throughout this project. I am also grateful to Stefano Palminteri for advice on the maximum-likelihood estimation strategy. I thank Maxim Frolov for his help in conducting the experimental sessions, and all those who took part in the experiment. An earlier version of this work was presented at the NeurIPS 2026 workshops Foundations of Agentic Systems Theory (FAST) and Trustworthy AI for Good (AI4GOOD) in Paris, and the comments of their reviewers and participants improved it. The experiment was funded by the Paris School of Economics through the LEEP pilot grant programme, which also provided access to the laboratory. All errors are my own.

\enlargethispage{\baselineskip}
\subsection*{Competing interests}
The author declares no competing interests.

\clearpage
\setcounter{page}{1}
\renewcommand{\thepage}{S\arabic{page}}
\nolinenumbers
\providecommand{\sitab}[1]{\resizebox{\ifdim\width>\textwidth\textwidth\else\width\fi}{!}{#1}}
\pagestyle{plain}
\setstretch{1.15}
\setlength{\parskip}{0.55\baselineskip}
\begin{center}
{\LARGE\bfseries Supplementary Information}\\[6pt]
{\large Where Rewards Lie}
\end{center}
\vspace{0.5\baselineskip}

\noindent This document has seven parts. \Cref{sec:si-extended} collects the figures and tables that the main text draws on most directly. \Cref{app:proofs} states and proves the formal results. \Cref{sec:si-home,sec:si-battery,sec:si-transformer,sec:si-human} report the simulations of the home game, the game battery, the transformer and the experiment in full. \Cref{app:materials} reproduces the materials shown to participants. Every number is read from the saved output of the replication code; the scripts that draw the figures and typeset the tables of this document are part of that package.

\section{Extended results}\label{sec:si-extended}

\begin{figure}[H]
\centering
\includegraphics[width=\textwidth]{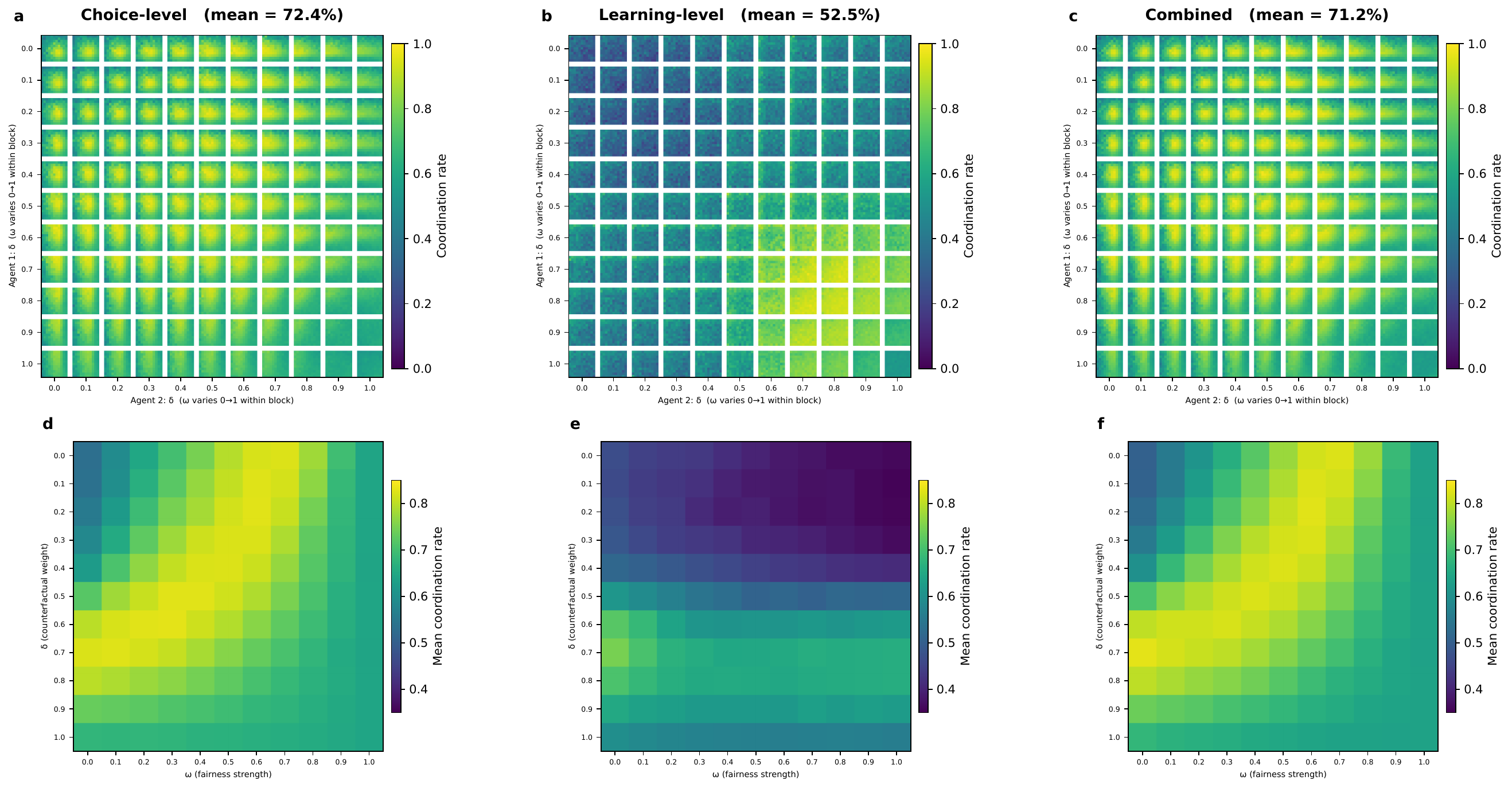}
\caption{\textbf{Coordination in the home game for every pairing of learner types.}
\textbf{a}--\textbf{c}, Share of the last 33 of 100 rounds in which the threshold is met, for all $121\times121$ pairings of types under choice-level, learning-level and combined placement, 50 simulations per pairing. Each block fixes the counterfactual weights $\delta$ of the two agents and each cell within a block their fairness weights $\omega$. \textbf{d}--\textbf{f}, The same data averaged over all 121 partners, so that each cell is one type. Choice-level and combined placement do best at intermediate $\omega$ and are little affected by $\delta$; learning-level placement is poor wherever $\delta$ is low, at every $\omega$, and recovers only for types that update forgone payoffs strongly.}
\label{fig:si-heat}
\end{figure}

\begin{figure}[H]
\centering
\includegraphics[width=0.55\textwidth]{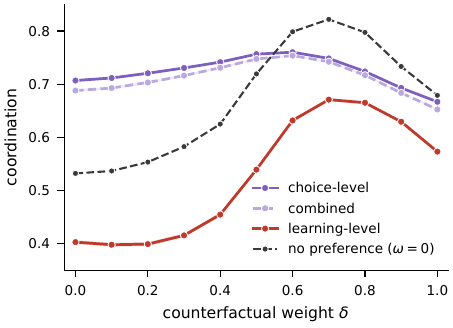}
\caption{\textbf{The cost of learning-level placement falls on learners that update only what they chose.}
Coordination against the counterfactual weight $\delta$, each point averaging the eleven types with that $\delta$ over all partners. The dashed line shows the types with $\omega=0$ in the choice-level grid, which carry no preference of their own. At $\delta=0$ learning-level placement sustains 0.40 against 0.71 for choice-level; the gap is smallest at $\delta=0.8$ (0.67 against 0.72). Bands are 95\% bootstrap intervals (10,000 resamples), at most 0.007 wide.}
\label{fig:si-marg}
\end{figure}

\begin{figure}[H]
\centering
\includegraphics[width=\textwidth]{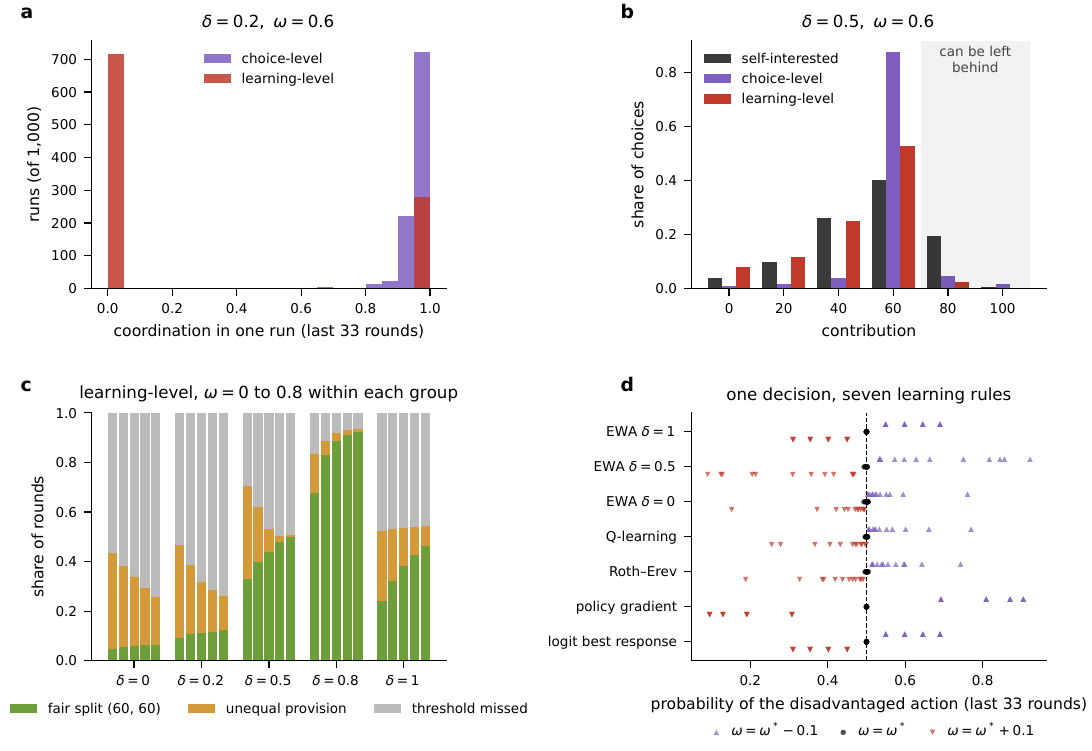}
\caption{\textbf{How learning-level placement loses cooperation.}
\textbf{a}, Coordination in each of 1,000 runs of one pairing ($\delta=0.2$, $\omega=0.6$ for both agents), the runs summarised in the inset of \cref{fig:omega}b. Choice-level pairs coordinate in 0.96 of rounds. Learning-level pairs split: 28\% coordinate in more than 0.9 of rounds, 72\% in fewer than 0.1. \textbf{b}, Contributions at $\delta=0.5$, $\omega=0.6$. Both placements move play towards 60, the largest contribution that can never leave its contributor behind (\cref{prop:harbour}); learning-level placement abandons the contributions above it most completely but reaches 60 less reliably. \textbf{c}, Outcomes under learning-level placement in self-play, by $\delta$ and, within each group of bars, by $\omega$ from 0 to 0.8 (8,000 runs per bar). Unequal provision disappears as $\omega$ rises. Where $\delta$ is low it is replaced by failure; where $\delta$ is high, by the fair split. \textbf{d}, A single decision between the safe option and an action that is profitable but leaves the agent behind, for seven learning rules, twelve payoff configurations each and 50,000 runs per point. Every rule takes the action with probability above one half when $\omega$ is 0.1 below $\rho/\Delta$, one half at $\rho/\Delta$ and below one half when $\omega$ is 0.1 above it (\cref{thm:tie,thm:sign}).}
\label{fig:si-mechanism}
\end{figure}

\begin{figure}[H]
\centering
\includegraphics[width=\textwidth]{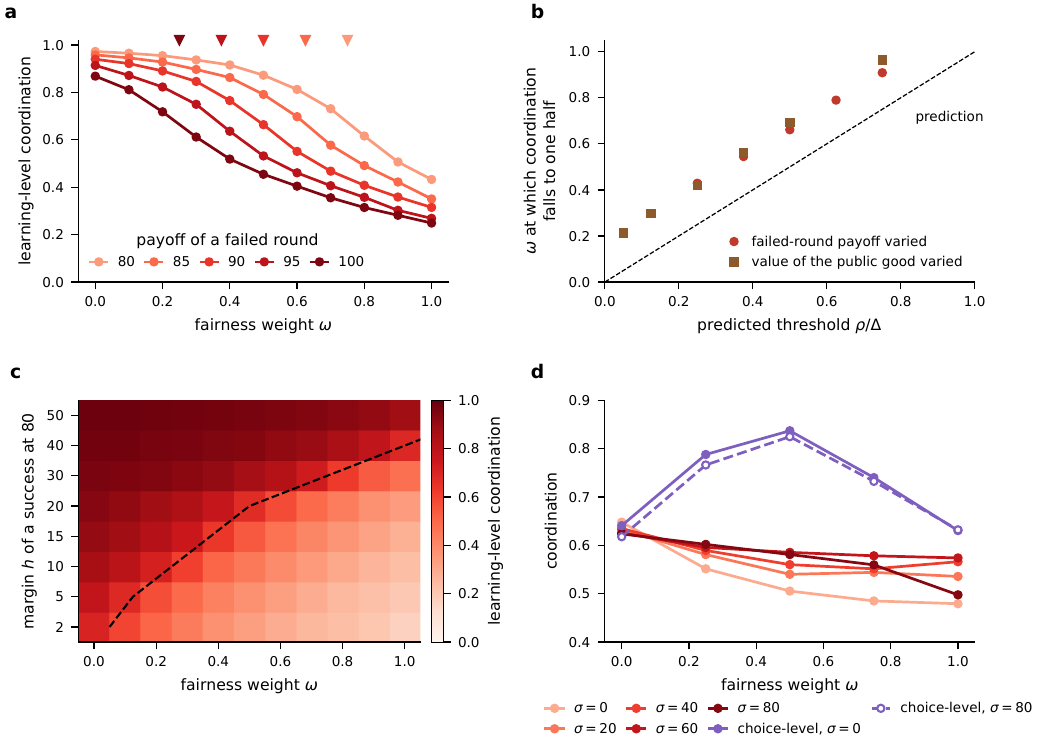}
\caption{\textbf{The threshold moves with the payoffs as predicted.}
\textbf{a}, Learning-level coordination in the game reduced to contributions of 40 and 80, as the payoff $S$ of a failed round falls from 100 to 80. Triangles mark the predicted threshold $(110-S)/40$. \textbf{b}, The weight at which coordination falls to one half against the predicted threshold, for the five games of \textbf{a} and for six further versions of the reduced game in which the value of the public good is varied. Both follow the prediction with a slope near one (0.96 and 1.07) and an offset of 0.16 to 0.21, which arises because the prediction marks where one agent's ranking flips and the crossing is measured on pairs. \textbf{c}, Learning-level coordination in the reduced game as the value of the public good changes the margin $h$ of a success at a contribution of 80 over the safe option, so that the predicted threshold is $h/40$; the dashed line is $h=40\,\omega$. \textbf{d}, Independent Gaussian noise of standard deviation $\sigma$ added to each player's payoffs. Choice-level coordination does not move. Learning-level coordination at high $\omega$ rises with $\sigma$ up to 60, because noise lowers the recorded value of the safe option by more than that of the disadvantaged action (\cref{prop:noise}).}
\label{fig:si-thresholds}
\end{figure}

\begin{table}[H]
\centering
\caption{\textbf{The four placements in each game of the battery.} Coordination averaged over all 14,641 pairings of types, 50 simulations per pairing, last 33 of 100 rounds. Gap, choice-level minus learning-level, with its 95\% bootstrap interval (10,000 resamples); gain, choice-level minus self-interested; loss, self-interested minus learning-level; cells $>0$, share of pairings in which the gap is positive; pot., potentialness. Every gap differs from zero after Holm correction over the eight games. The two games below the rule have no fair cooperative outcome and serve as controls.}
\label{tab:si-battery}
\smallskip
\footnotesize
\sitab{\begin{tabular}{lrrrrrcrrrr}
\toprule
Game & Self-int. & Choice & Learning & Combined & Gap & 95\% CI & Gain & Loss & Cells $>0$ & Pot. \\
\midrule
Threshold (home) & 0.638 & 0.724 & 0.525 & 0.712 & 0.198 & [0.197, 0.199] & 0.085 & 0.113 & 0.81 & 0.65 \\
Threshold, loss frame & 0.326 & 0.713 & 0.202 & 0.696 & 0.511 & [0.510, 0.512] & 0.387 & 0.123 & 0.99 & 1.00 \\
Linear public good & 0.166 & 0.690 & 0.120 & 0.678 & 0.569 & [0.569, 0.570] & 0.524 & 0.046 & 0.99 & 1.00 \\
Stag hunt & 0.260 & 0.906 & 0.217 & 0.904 & 0.689 & [0.688, 0.690] & 0.646 & 0.043 & 0.99 & 1.00 \\
Prisoner's dilemma & 0.018 & 0.362 & 0.005 & 0.410 & 0.357 & [0.356, 0.357] & 0.344 & 0.013 & 0.96 & 1.00 \\
Chicken & 0.909 & 0.996 & 0.762 & 0.993 & 0.234 & [0.234, 0.234] & 0.087 & 0.147 & 0.99 & 1.00 \\
\midrule
Pure coordination & 0.999 & 0.774 & 0.999 & 0.774 & $-$0.225 & [$-$0.225, $-$0.225] & $-$0.225 & 0.000 & 0.00 & 1.00 \\
Battle of the Sexes & 0.981 & 0.687 & 0.833 & 0.606 & $-$0.147 & [$-$0.147, $-$0.146] & $-$0.294 & 0.147 & 0.04 & 1.00 \\
\bottomrule
\end{tabular}
}
\end{table}

\begin{figure}[H]
\centering
\includegraphics[width=\textwidth]{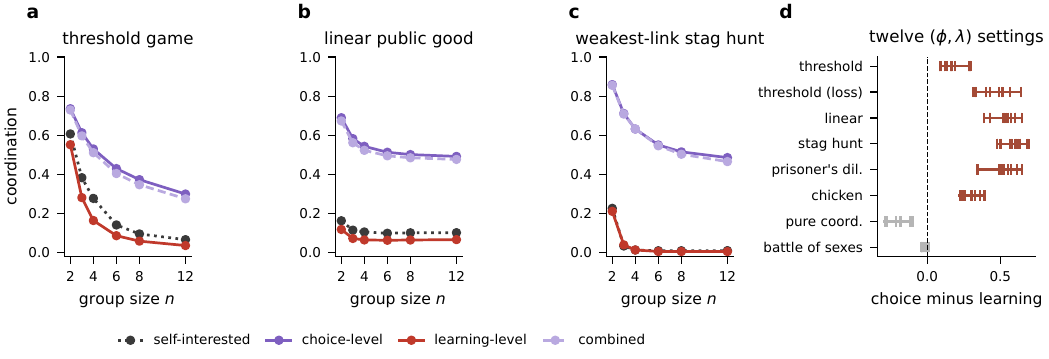}
\caption{\textbf{Larger groups and other learning parameters.}
\textbf{a}--\textbf{c}, Coordination in groups of 2 to 12 agents of a single type, for the threshold game, the linear public good and a weakest-link stag hunt, averaged over the grid of types. Choice-level placement stays above learning-level at every size, by 0.18 to 0.67. \textbf{d}, The gap in each game of the battery at twelve settings of the memory decay ($\phi$ from 0.7 to 0.95) and the choice precision ($\lambda$ at half, once and twice its default); ticks are the twelve values. The gap is positive at every setting in the six games with a fair cooperative outcome (red-brown) and negative or indistinguishable from zero in the two controls (grey).}
\label{fig:si-groups}
\end{figure}

\begin{figure}[H]
\centering
\includegraphics[width=\textwidth]{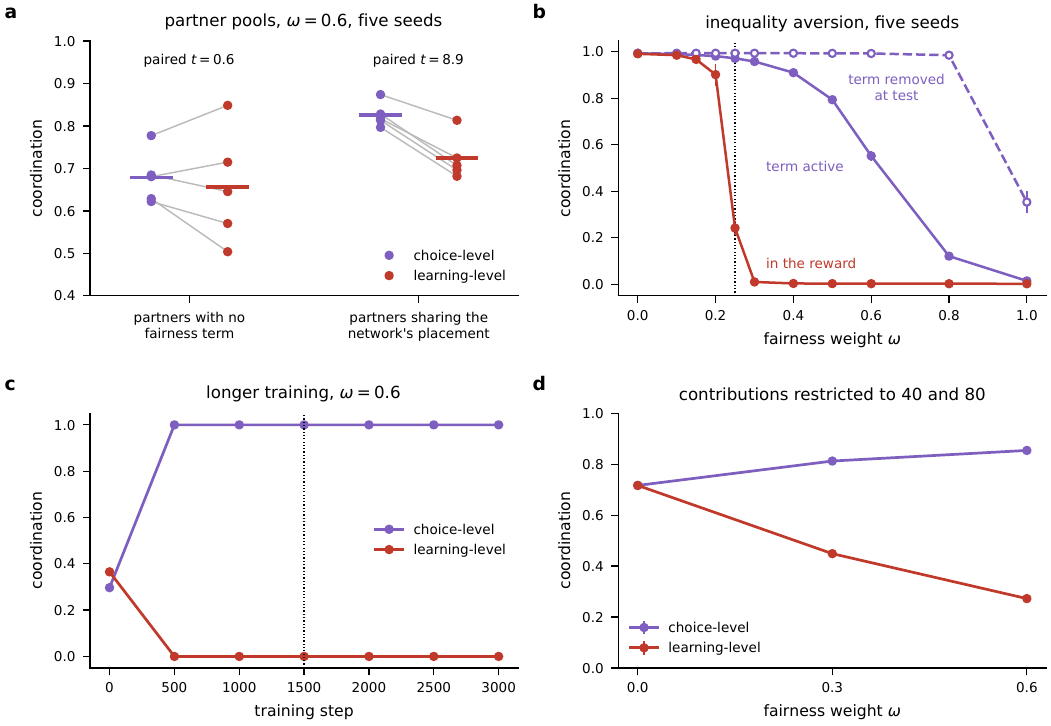}
\caption{\textbf{Controls for the transformer.}
\textbf{a}, Coordination at $\omega=0.6$ when the partner is drawn from a pool of attraction learners that carry no fairness term or that share the network's placement. Each pair of points joined by a grey line is one seed; short bars are means over the five seeds. \textbf{b}, Inequality aversion placed at selection, with the term active and with it removed at test, and the same term placed in the reward. The dotted line is the predicted threshold. \textbf{c}, The single-seed networks trained for 3,000 steps; the dotted line marks the 1,500 steps of the original comparison. \textbf{d}, The network playing a learning partner in the game reduced to contributions of 40 and 80, in which no fair split exists. Error bars, s.d.\ across seeds (three in \textbf{d}, five in \textbf{b}).}
\label{fig:si-trcontrols}
\end{figure}

\begin{figure}[H]
\centering
\includegraphics[width=\textwidth]{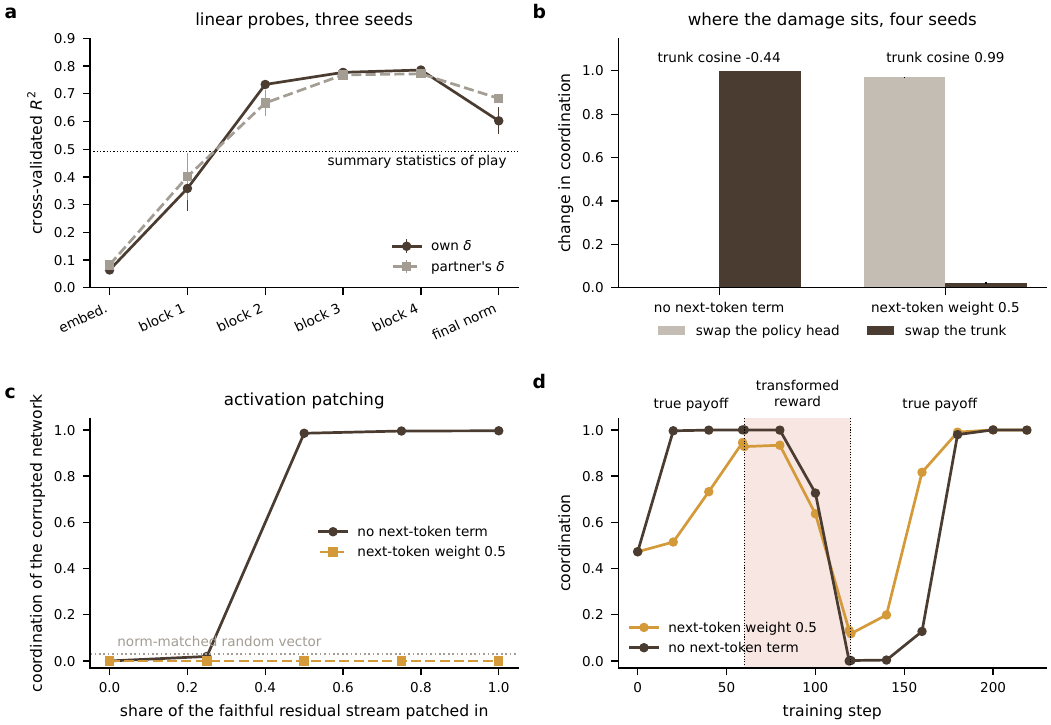}
\caption{\textbf{Where the network carries the damage, and its reversal.}
\textbf{a}, Cross-validated $R^{2}$ of linear probes for each agent's counterfactual weight, fitted to the residual stream of the self-supervised network after each stage. The dotted line is a probe fitted to three summary statistics of the agent's play. \textbf{b}, Change in coordination when the policy head or the trunk is exchanged between a network trained on the true payoff and one trained on the transformed reward. Without the next-token term the two trunks diverge and the trunk carries the effect; with it they stay parallel and the head does. \textbf{c}, Coordination of the corrupted network as the residual stream of the faithful network is patched in. \textbf{d}, Sixty steps on the true payoff, sixty on the transformed reward and a hundred on the true payoff again, one seed per condition; these are the runs drawn as trees at the bottom of \cref{fig:transformer}b.}
\label{fig:si-trinternals}
\end{figure}

\begin{table}[H]
\centering
\caption{\textbf{Model comparison in the experiment.} $k$, free parameters per participant; $\sum$AIC, Akaike criterion summed over the 42 participants at the group-level $\lambda=0.08$, and its distance $\Delta$ from the best model; best fit, participants for whom the model has the lowest AIC, with the split by session; BIC, the same count under the Bayesian criterion; gate, best fairness model among the 16 participants for whom a likelihood-ratio test detects a fairness term. The last six columns give the estimated frequency, exceedance probability (XP) and protected exceedance probability (PXP) from random-effects Bayesian model comparison, first over all four models and all participants, then over the three fairness models among the 23 participants best fitted by one of them.}
\label{tab:si-labmodels}
\smallskip
\footnotesize
\sitab{\begin{tabular}{lcrrcccrrrrrr}
\toprule
Model & $k$ & $\sum$AIC & $\Delta$ & Best fit (s1, s2) & BIC & Gate & Freq. & XP & PXP & Freq. & XP & PXP \\
\midrule
Self-interested & 2 & 4713.4 & 107.9 & 19 (6, 13) & 28 & -- & 0.28 & 0.041 & 0.19 & -- & -- & -- \\
Choice-level & 3 & 4605.5 & 0.0 & 16 (11, 5) & 10 & 10 & 0.51 & 0.959 & 0.47 & 0.64 & 0.978 & 0.71 \\
Learning-level & 3 & 4763.2 & 157.7 & 4 (2, 2) & 2 & 3 & 0.07 & 0.000 & 0.17 & 0.14 & 0.003 & 0.14 \\
Combined & 3 & 4619.6 & 14.2 & 3 (1, 2) & 2 & 3 & 0.13 & 0.000 & 0.17 & 0.22 & 0.019 & 0.15 \\
\bottomrule
\end{tabular}
}
\end{table}

\begin{figure}[H]
\centering
\includegraphics[width=\textwidth]{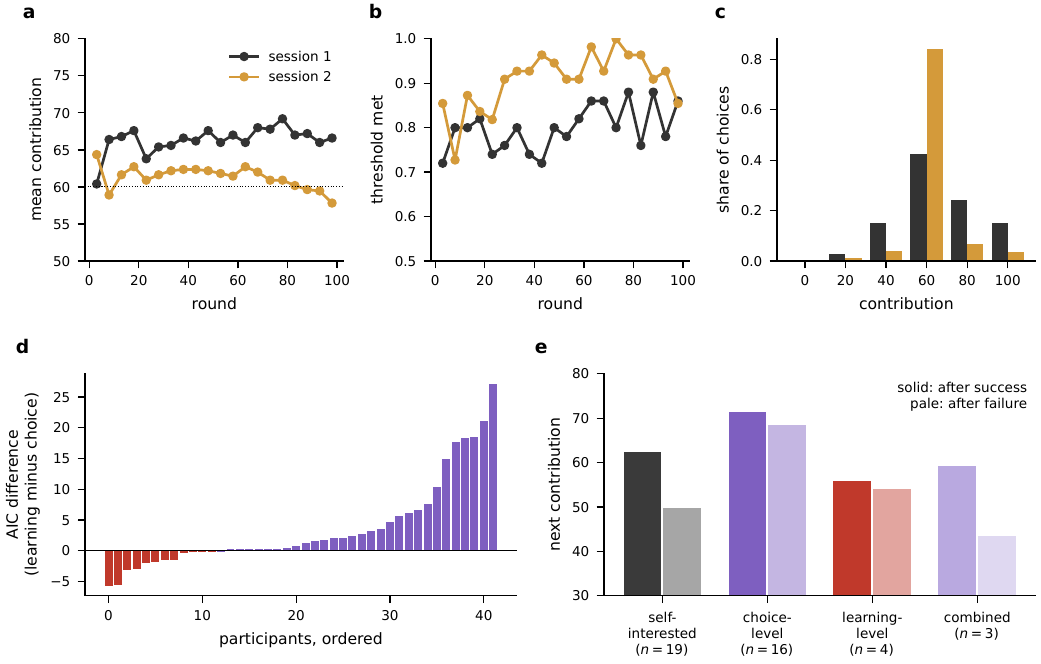}
\caption{\textbf{Play in the experiment.}
\textbf{a},~\textbf{b}, Mean contribution and share of pairs meeting the threshold in blocks of five rounds, by session. \textbf{c}, Distribution of contributions by session. \textbf{d}, Difference in AIC between the learning-level and choice-level models for each participant; positive values favour choice-level. \textbf{e}, Mean contribution in the round after a success and after a failure, by best-fitting model.}
\label{fig:si-lab}
\end{figure}

\setcounter{equation}{0}
\renewcommand{\theequation}{S\arabic{equation}}
\providecommand{\Logit}{\Lambda}
\providecommand{\pos}[1]{(#1)^{+}}
\makeatletter
\@ifundefined{c@corollary}{\theoremstyle{plain}\newtheorem{corollary}{Corollary}}{}
\@ifundefined{c@assumption}{\theoremstyle{definition}\newtheorem{assumption}{Assumption}}{}
\@ifundefined{c@remark}{\theoremstyle{remark}\newtheorem{remark}{Remark}}{}
\makeatother
\setcounter{theorem}{0}\setcounter{proposition}{0}\setcounter{lemma}{0}\setcounter{definition}{0}
\renewcommand{\thetheorem}{S\arabic{theorem}}
\renewcommand{\theproposition}{S\arabic{proposition}}
\renewcommand{\thelemma}{S\arabic{lemma}}
\renewcommand{\thedefinition}{S\arabic{definition}}
\renewcommand{\thecorollary}{S\arabic{corollary}}
\renewcommand{\theassumption}{S\arabic{assumption}}
\renewcommand{\theremark}{S\arabic{remark}}

\section{Formal results and proofs}\label{app:proofs}

This section states and proves the results the paper relies on. Notation follows Methods. \Cref{sec:si-setting} fixes the setting. \Cref{sec:si-rd} characterises when a signal preserves reservation dominance: selection-side placement always does, a reward-side inequality penalty does so only below a threshold fixed by the payoffs. \Cref{sec:si-single} takes a single learner and shows that this threshold is where its behaviour turns, in every round and for a class of learning rules. \Cref{sec:si-pairs} treats two learners and identifies the profiles in which play can lock, under each placement. \Cref{sec:si-ext} collects extensions: full counterfactual weight, groups, payoff noise, the control games, and estimation.

\subsection{Setting and notation}\label{sec:si-setting}

\paragraph{Game.} Two players choose simultaneously from a finite set of $m\ge 2$ actions indexed by $j\in J=\{0,1,\dots,m-1\}$. For a player who takes action $j$ against a partner who takes action $c$, write $\pi_j(c)$ for the player's payoff and $\pi'_j(c)$ for the partner's; in a symmetric game $\pi'_j(c)=\pi_c(j)$. The pair $(j,c)$ is an \emph{outcome}. Throughout, $\pos{x}=\max(x,0)$.

\begin{assumption}[Safe option]\label{ass:safe}
There is an action, labelled $0$, and a number $r_0\ge 0$ such that $\pi_0(c)=\pi'_0(c)=r_0$ for every $c\in J$.
\end{assumption}

The first equality says that action $0$ pays the same whatever the partner does; the second, that it leaves the two players level, which is what a refund does. For an outcome $(j,c)$ define the \emph{margin} over the safe option and the \emph{shortfall} behind the partner,
\begin{equation}\label{eq:si-margin}
\rho_j(c)=\pi_j(c)-r_0,\qquad \Delta_j(c)=\pi'_j(c)-\pi_j(c).
\end{equation}
The outcome is \emph{profitable} if $\rho_j(c)>0$, \emph{behind} if $\Delta_j(c)>0$, \emph{ahead} if $\Delta_j(c)<0$ and \emph{level} if $\Delta_j(c)=0$.

\paragraph{Home game.} Actions are contributions $a_j\in\{0,20,40,60,80,100\}$ out of an endowment $E=100$; the good, worth $V=90$ to each player, is provided when the contributions reach $T=120$, and contributions are refunded otherwise:
\begin{equation}\label{eq:si-home}
\pi_j(c)=\begin{cases} E+V-a_j & \text{if } a_j+a_c\ge T,\\ E & \text{otherwise.}\end{cases}
\end{equation}
In the home game I write outcomes and profiles by their contributions, so that $(80,40)$ is a contribution of 80 against a partner's 40.

\begin{lemma}[Home game]\label{lem:home}
In the home game:
\begin{enumerate}[label=\textup{(\roman*)}, leftmargin=2.4em, itemsep=1pt, topsep=2pt]
\item Assumption~\ref{ass:safe} holds with $a_0=0$ and $r_0=100$.
\item An outcome is profitable if and only if it is successful and the player's own contribution is at most $80$. The profitable outcomes that are behind are $(80,40)$, with $\rho=10$ and $\Delta=40$, and $(80,60)$, with $\rho=10$ and $\Delta=20$. The profitable outcomes that are ahead are $(20,100)$, $(40,80)$, $(40,100)$, $(60,80)$, $(60,100)$ and $(80,100)$; over these the ratio $\rho/\lvert\Delta\rvert$ is smallest at $(80,100)$, where it equals $1/2$, and is at least $3/4$ whenever the own contribution is at most $60$.
\item The pure-strategy Nash equilibria are $(0,0)$, $(0,20)$, $(20,0)$, $(20,20)$, $(40,80)$, $(80,40)$ and $(60,60)$.
\item Among successful profiles in which neither player earns less than $r_0$, the product of the two players' gains over $(r_0,r_0)$ is maximised only at $(60,60)$.
\end{enumerate}
\end{lemma}

\begin{proof}
(i) With $a_0=0$ the contributions sum to $a_c\le 100<T$, so the round fails and both players receive $E=100$.

(ii) A failed outcome pays $E=r_0$ and is not profitable. A successful outcome pays $190-a_j$, which exceeds $100$ exactly when $a_j\le 80$. In a successful outcome $\Delta_j(c)=(190-a_c)-(190-a_j)=a_j-a_c$. With $a_j\le 80$, $a_c<a_j$ and $a_j+a_c\ge 120$ the only possibilities are $a_j=80$ and $a_c\in\{40,60\}$, since $a_j=60$ would need $a_c\ge 60$. Both have $\rho=110-100=10$, and $\Delta=40$ and $20$. With $a_c>a_j$ the possibilities are the six listed, with $\rho=90-a_j$ and $\lvert\Delta\rvert=a_c-a_j$, giving ratios $70/80$, $50/40$, $50/60$, $30/20$, $30/40$ and $10/20$.

(iii) Let $B(c)$ be the set of best responses to a partner contribution $c$. Against $0$ every contribution fails and pays $100$, so $B(0)$ is the whole action set. Against $20$ only a contribution of $100$ succeeds and it pays $90<100$, so $B(20)=\{0,20,40,60,80\}$. Against $40$ a contribution of $80$ pays $110$, one of $100$ pays $90$ and the rest pay $100$, so $B(40)=\{80\}$. In the same way $B(60)=\{60\}$, with payoff $130$; $B(80)=\{40\}$, with payoff $150$; and $B(100)=\{20\}$, with payoff $170$. A profile $(a_1,a_2)$ is an equilibrium when $a_1\in B(a_2)$ and $a_2\in B(a_1)$. If $a_2=0$ then $0\in B(a_1)$ requires $a_1\in\{0,20\}$. If $a_2=20$ then $a_1\in B(20)$ and $20\in B(a_1)$ require $a_1\in\{0,20\}$. If $a_2=40$ then $a_1=80$, and $40\in B(80)$. If $a_2=60$ then $a_1=60$. If $a_2=80$ then $a_1=40$, and $80\in B(40)$. If $a_2=100$ then $a_1=20$, but $100\notin B(20)$. This gives the seven profiles.

(iv) In a successful profile the gains are $90-a_1$ and $90-a_2$, both non-negative by hypothesis. By the inequality of arithmetic and geometric means, $(90-a_1)(90-a_2)\le\bigl(90-\tfrac{a_1+a_2}{2}\bigr)^2\le 30^2$, using $a_1+a_2\ge 120$; equality in both steps requires $a_1=a_2$ and $a_1+a_2=120$.
\end{proof}

\paragraph{Learner.} A learner holds an attraction $A_j^t$ for each action at the start of round $t=1,2,\dots$, all starting from a common value $A_j^1=\bar A$ (zero in the simulations). In round $t$ it takes an action $k_t$, the partner takes $c_t$, each action $j$ is assigned a \emph{signal} $s_j^t=s_j(c_t)$, and
\begin{equation}\label{eq:si-update}
A_j^{t+1}=\phi A_j^t+(1-\phi)\,w_j^t\,s_j^t,\qquad w_j^t=\begin{cases}1 & j=k_t,\\ \delta & j\ne k_t,\end{cases}
\end{equation}
with $\phi\in[0,1)$ and $\delta\in[0,1]$, as in \cref{eq:ewa-update}. The action is drawn with probabilities $P^t(j)\propto\exp(\lambda z_j^t)$, $\lambda>0$, where $z^t$ is the \emph{score}. A placement fixes the signal and the score:
\begin{center}
\begin{tabular}{lll}
\toprule
Placement & Signal $s_j(c)$ & Score $z_j^t$\\
\midrule
self-interested & $\pi_j(c)$ & $A_j^t$\\
choice-level & $\pi_j(c)$ & $(1-\omega)A_j^t+\omega F_j$\\
learning-level & $U_j(c)$ & $A_j^t$\\
combined & $U_j(c)$ & $(1-\omega)A_j^t+\omega F_j$\\
\bottomrule
\end{tabular}
\end{center}
Here $F$ is the fair-share prior of \cref{eq:choiceblend}, $\omega\in[0,1]$, and $U_j(c)=U_{\alpha,\beta}\bigl(\pi_j(c),\pi'_j(c)\bigr)$ with
\begin{equation}\label{eq:si-family}
U_{\alpha,\beta}(x,y)=x-\alpha\,\pos{y-x}-\beta\,\pos{x-y},\qquad \alpha,\beta\ge 0 .
\end{equation}
The three forms used in the paper belong to this family, with
\[
(\alpha,\beta)=\bigl(\omega,\tfrac{\omega}{2}\bigr),\qquad \bigl(\tfrac{\omega}{2},\tfrac{\omega}{2}\bigr),\qquad (0.6\,\omega,\,0.1\,\omega)
\]
for the Fehr--Schmidt form of \cref{eq:fs}, the ERC form and the Charness--Rabin form respectively.
Since $U_{\alpha,\beta}(x,x)=x$, Assumption~\ref{ass:safe} gives $U_0(c)=r_0$ for every $c$: the safe option is recorded at its payoff under every member of the family.

\subsection{Reservation dominance}\label{sec:si-rd}

\begin{definition}[Reservation dominance]\label{def:rd}
A signal $s=(s_j(c))_{j,c\in J}$ \emph{preserves reservation dominance at} a profitable outcome $(j,c)$ if $s_j(c)>s_0(c)$, and \emph{preserves reservation dominance} if it does so at every profitable outcome. It \emph{violates} reservation dominance at $(j,c)$ if $s_j(c)\le s_0(c)$.
\end{definition}

The definition asks one thing of the signal: an action that pays more than the safe option is recorded above the safe option. For signals that only subtract from the payoff this is the two-sided condition of \cref{eq:fidelity}.

\begin{lemma}\label{lem:twosided}
Suppose $s_j(c)\le\pi_j(c)$ for every outcome and $s_0(c)=r_0$ for every $c$. Then $s$ preserves reservation dominance if and only if, at every outcome, $s_j(c)>r_0\iff\pi_j(c)>r_0$.
\end{lemma}

\begin{proof}
If the equivalence holds at every outcome, a profitable outcome has $s_j(c)>r_0=s_0(c)$. Conversely, suppose reservation dominance is preserved. If $\pi_j(c)>r_0$ then $s_j(c)>s_0(c)=r_0$. If $s_j(c)>r_0$ then $\pi_j(c)\ge s_j(c)>r_0$.
\end{proof}

Every member of the family \eqref{eq:si-family} satisfies the hypothesis of \cref{lem:twosided} under Assumption~\ref{ass:safe}. An additive bonus does not, which is why \cref{def:rd} is stated in its one-sided form; see \cref{prop:safe-class}.

\begin{proposition}[Selection-side placement]\label{prop:preservation}
Under choice-level placement the signal is $s_j(c)=\pi_j(c)$ at every outcome, for every $\omega\in[0,1]$, every prior $F$ and every $\delta$. It therefore preserves reservation dominance.
\end{proposition}

\begin{proof}
The weight $\omega$ and the prior $F$ enter the score only. The update \eqref{eq:si-update} receives $\pi_j(c_t)$ for every action in every round, so $s_j(c)=\pi_j(c)$ and $s_0(c)=r_0$, and $s_j(c)>s_0(c)$ whenever $\rho_j(c)>0$. The counterfactual weight $\delta$ multiplies the signal inside the update and does not alter the signal itself.
\end{proof}

\begin{proposition}[Threshold]\label{prop:threshold}
Let Assumption~\ref{ass:safe} hold and let the signal belong to the family \eqref{eq:si-family}, $s_j(c)=U_j(c)$. At a profitable outcome $(j,c)$ write $\rho=\rho_j(c)$ and $\Delta=\Delta_j(c)$.
\begin{enumerate}[label=\textup{(\roman*)}, leftmargin=2.4em, itemsep=1pt, topsep=2pt]
\item if the outcome is behind, $s_j(c)-r_0$ has the sign of $\rho/\Delta-\alpha$;
\item if the outcome is ahead, $s_j(c)-r_0$ has the sign of $\rho/\lvert\Delta\rvert-\beta$;
\item if the outcome is level, $s_j(c)=\pi_j(c)>r_0$ for all $\alpha$ and $\beta$.
\end{enumerate}
Consequently the signal preserves reservation dominance if and only if $\alpha<\alpha^{*}$ and $\beta<\beta^{*}$, where
\begin{equation}\label{eq:si-alphastar}
\alpha^{*}=\min\Bigl\{\tfrac{\rho_j(c)}{\Delta_j(c)}:\ \rho_j(c)>0,\ \Delta_j(c)>0\Bigr\},\qquad
\beta^{*}=\min\Bigl\{\tfrac{\rho_j(c)}{\lvert\Delta_j(c)\rvert}:\ \rho_j(c)>0,\ \Delta_j(c)<0\Bigr\},
\end{equation}
and a minimum over an empty set is $+\infty$.
\end{proposition}

\begin{proof}
By Assumption~\ref{ass:safe}, $s_0(c)=r_0$. If $\Delta>0$ then $s_j(c)=\pi_j(c)-\alpha\Delta$, so $s_j(c)-r_0=\rho-\alpha\Delta=\Delta(\rho/\Delta-\alpha)$. If $\Delta<0$ then $s_j(c)=\pi_j(c)-\beta\lvert\Delta\rvert$ and $s_j(c)-r_0=\lvert\Delta\rvert(\rho/\lvert\Delta\rvert-\beta)$. If $\Delta=0$ neither term is active. Reservation dominance is preserved exactly when $s_j(c)>r_0$ at every profitable outcome, that is when $\alpha<\rho/\Delta$ at each one that is behind and $\beta<\rho/\lvert\Delta\rvert$ at each one that is ahead. The action set is finite, so the minima exist.
\end{proof}

For Fehr--Schmidt, part (i) is \cref{eq:omegastar}: at a profitable outcome that leaves the agent behind, the recorded value is above, equal to, or below $r_0$ according as $\omega$ is below, equal to, or above $\omega^{*}=\rho/\Delta$.

\begin{corollary}[The three forms in the home game]\label{cor:forms}
In the home game $\alpha^{*}=1/4$, attained only at $(80,40)$, and $\beta^{*}=1/2$, attained only at $(80,100)$. Hence the signal preserves reservation dominance if and only if
\[
\omega<\tfrac14\ \text{(Fehr--Schmidt)},\qquad \omega<\tfrac12\ \text{(ERC)},\qquad \omega<\tfrac{5}{12}\ \text{(Charness--Rabin)}.
\]
Under Fehr--Schmidt with $\omega\in[0,1]$ the profitable outcomes recorded strictly below $r_0$ are $(80,40)$, for $\omega>1/4$, and $(80,60)$, for $\omega>1/2$, and no others.
\end{corollary}

\begin{proof}
The values of $\alpha^{*}$ and $\beta^{*}$ are read from \cref{lem:home}(ii). By \cref{prop:threshold}, Fehr--Schmidt preserves reservation dominance if and only if $\omega<\alpha^{*}$ and $\omega/2<\beta^{*}$, that is $\omega<\min(1/4,1)$; ERC if and only if $\omega/2<\min(\alpha^{*},\beta^{*})=1/4$; Charness--Rabin if and only if $0.6\,\omega<1/4$ and $0.1\,\omega<1/2$, that is $\omega<5/12$. For the last statement, the two behind outcomes fall strictly below $r_0$ when $\omega>1/4$ and $\omega>1/2$. An ahead outcome falls strictly below $r_0$ only if $\omega/2>\rho/\lvert\Delta\rvert\ge 1/2$, which needs $\omega>1$; at $\omega=1$ the outcome $(80,100)$ is recorded at exactly $r_0$.
\end{proof}

The combined placement has the same signal as learning-level placement, so \cref{prop:threshold} and \cref{cor:forms} apply to it unchanged. Two variants used in Methods are instances of \cref{prop:threshold}(i). If a failed round pays $S$ in place of $100$, the carry $(80,40)$ has $\rho=110-S$ and $\Delta=40$, so $\omega^{*}=(110-S)/40$. If the game is restricted to contributions of $40$ and $80$ and the good is worth $V$, the carry has $\rho=V-80$ and $\Delta=40$, so $\omega^{*}=h/40$ with $h=V-80$ the amount by which the level success $(80,80)$ clears the safe option.

\begin{proposition}[Signals that cannot violate reservation dominance]\label{prop:safe-class}
Under Assumption~\ref{ass:safe}, each of the following signals preserves reservation dominance.
\begin{enumerate}[label=\textup{(\roman*)}, leftmargin=2.4em, itemsep=1pt, topsep=2pt]
\item $s_j(c)=u(\pi_j(c))$ for a strictly increasing function $u$.
\item $s_j(c)=\pi_j(c)+b_j$ for constants $b_j$ with $b_j\ge b_0$ for every action $j$ that has a profitable outcome.
\item $s_j(c)=\pi_j(c)+\kappa$ for a constant $\kappa$. In a repeated one-shot game every potential-based shaping term in the sense of Ng, Harada and Russell \cite{ngharadarussell1999} has this form.
\end{enumerate}
In particular the fair-share bonus $b_j=\omega\,(F_j-\bar F)$, with $\bar F$ the mean of $F$ over actions, preserves reservation dominance in the home game for every $\omega\ge 0$, although it is not of the form \textup{(iii)}.
\end{proposition}

\begin{proof}
(i) If $\pi_j(c)>r_0=\pi_0(c)$ then $u(\pi_j(c))>u(r_0)=s_0(c)$. (ii) At a profitable outcome $s_j(c)-s_0(c)=\rho_j(c)+b_j-b_0>0$. (iii) is the case $b_j=\kappa$ for all $j$. A potential-based shaping term adds $\gamma\Phi(x')-\Phi(x)$ to the reward for a transition from state $x$ to state $x'$, with $\gamma$ the discount factor and $\Phi$ a function of the state alone. A repeated one-shot game has a single state $x$, so the term equals $(\gamma-1)\Phi(x)$ in every round, whatever the actions. For the last statement, $F_0=100$ is the smallest entry of $F=(100,110,120,130,120,110)$, so $b_j\ge b_0$ for every $j$, while $b_j$ is not constant in $j$.
\end{proof}

\Cref{prop:preservation,prop:threshold,prop:safe-class} separate the two things a reward-side term can be. A term that depends on the action alone, or on the agent's own payoff alone, cannot rank a profitable action below the safe option, whether or not it is potential-based. A violation needs a term that depends on another agent's payoff, and for the family \eqref{eq:si-family} it then occurs at a weight fixed by the payoffs (\cref{prop:threshold}).

\begin{proposition}[Envy-immune contributions]\label{prop:harbour}
Consider a two-player threshold game with refund: contributions lie in a finite set $\mathcal C\subset[0,E]$, and payoffs are given by \cref{eq:si-home} for some $T>0$ and $V>0$.
\begin{enumerate}[label=\textup{(\roman*)}, leftmargin=2.4em, itemsep=1pt, topsep=2pt]
\item A contribution $a\le T/2$ is never behind: $\Delta\le 0$ at every outcome in which it is played.
\item A contribution $a>T/2$ is behind at some successful outcome if and only if $\mathcal C$ contains a contribution $a'$ with $T-a\le a'<a$.
\item A successful profile with equal contributions is recorded at its payoff under every $U_{\alpha,\beta}$.
\item In the home game under Fehr--Schmidt with $\omega\in[0,1]$, every profitable outcome of a contribution of at most $60$ is recorded strictly above $r_0$, and $(60,60)$ is recorded at $130$.
\end{enumerate}
\end{proposition}

\begin{proof}
(i) A failed outcome pays both players $E$, so $\Delta=0$. In a successful outcome the partner contributed $a'\ge T-a\ge a$, so $\pi'=E+V-a'\le E+V-a=\pi$. (ii) In a successful outcome $\Delta=a-a'$, which is positive exactly when $a'<a$, and success requires $a'\ge T-a$. (iii) Equal contributions give equal payoffs, and $U_{\alpha,\beta}(x,x)=x$. (iv) By (i) such an outcome is level or ahead. If level it is recorded at its payoff. If ahead, \cref{lem:home}(ii) gives $\rho/\lvert\Delta\rvert\ge 3/4>\omega/2$, and \cref{prop:threshold}(ii) applies.
\end{proof}

In the home game the contributions $80$ and $100$ satisfy the condition in (ii), with $a'=40$ and $a'=20$. The fair share is thus the largest contribution that the envy term never touches.

The threshold also governs the equilibria of the game the learner is, in effect, shown.

\begin{proposition}[Equilibria of the recorded game]\label{prop:recorded-eq}
Let $G_\omega$ be the home game with each payoff replaced by its Fehr--Schmidt value, $\omega\in[0,1]$. Its pure-strategy Nash equilibria are:
\begin{enumerate}[label=\textup{(\roman*)}, leftmargin=2.4em, itemsep=1pt, topsep=2pt]
\item for $\omega<1/4$, the seven equilibria of the home game;
\item for $\omega>1/4$, the nine failing profiles with both contributions in $\{0,20,40\}$, and $(60,60)$;
\item for $\omega=1/4$, the union of the two sets.
\end{enumerate}
The profile $(60,60)$ is a strict equilibrium for every $\omega$.
\end{proposition}

\begin{proof}
Write $U(a,c)$ for the recorded payoff of a contribution $a$ against $c$. A failed outcome is recorded at $100$. A successful one is recorded at $190-a-\omega(a-c)$ if $a>c$, at $190-a-\tfrac{\omega}{2}(c-a)$ if $a<c$, and at $190-a$ if $a=c$. The best responses $B_\omega(c)$ are as follows. Against $0$ every contribution fails, so $B_\omega(0)$ is the whole action set. Against $20$ only $100$ succeeds, recorded at $90-80\omega<100$, so $B_\omega(20)=\{0,20,40,60,80\}$. Against $40$ the contribution $80$ is recorded at $110-40\omega$, the contribution $100$ at $90-60\omega$ and the rest at $100$; so $B_\omega(40)=\{80\}$ if $\omega<1/4$, $\{0,20,40,60,80\}$ if $\omega=1/4$, and $\{0,20,40,60\}$ if $\omega>1/4$. Against $60$ the contribution $60$ is recorded at $130$ and every other at no more than $110$, so $B_\omega(60)=\{60\}$. Against $80$ the recorded values of $40$, $60$, $80$ and $100$ are $150-20\omega$, $130-10\omega$, $110$ and $90-20\omega$, and the failing contributions give $100$; the first exceeds the second by $20-10\omega>0$ and is at least $130$, so $B_\omega(80)=\{40\}$. Against $100$ the recorded values of $20$, $40$, $60$, $80$ and $100$ are $170-40\omega$, $150-30\omega$, $130-20\omega$, $110-10\omega$ and $90$, and $0$ gives $100$; the first exceeds the second by $20-10\omega>0$ and is at least $130$, so $B_\omega(100)=\{20\}$.

For $\omega<1/4$ these are the best responses of the home game, which gives (i) by \cref{lem:home}(iii). Let $\omega>1/4$. A profile $(a_1,a_2)$ with $a_2=0$ needs $0\in B_\omega(a_1)$, so $a_1\in\{0,20,40\}$. With $a_2=20$ it needs $a_1\in B_\omega(20)$ and $20\in B_\omega(a_1)$, so $a_1\in\{0,20,40\}$. With $a_2=40$ it needs $a_1\in\{0,20,40,60\}$ and $40\in B_\omega(a_1)$, which excludes $60$. With $a_2=60$ it needs $a_1=60$. With $a_2=80$ it needs $a_1=40$, but $80\notin B_\omega(40)$. With $a_2=100$ it needs $a_1=20$, but $100\notin B_\omega(20)$. This gives (ii). At $\omega=1/4$ the set $B_\omega(40)$ also contains $80$, which restores $(80,40)$ and $(40,80)$ and gives (iii). Strictness of $(60,60)$ follows from $B_\omega(60)=\{60\}$.
\end{proof}

Past $\omega^{*}=1/4$ the two unequal provisions are no longer equilibria of the recorded game, and five further failing profiles are.

\subsection{A single learner}\label{sec:si-single}

This subsection holds the partner fixed and studies one learner. The object of interest is the \emph{carry decision}: the learner chooses between the safe option, with signal $r_0$ in every round, and an action $k$, the carry, with signal $v$ in every round. Against a partner who plays $c$ throughout, $v=\pi_k(c)$ under choice-level placement and $v=U_k(c)$ under learning-level placement; under Fehr--Schmidt at an outcome that is behind, $v=\pi-\omega\Delta$.

\begin{lemma}[Attractions]\label{lem:attractions}
For every sequence of actions $(k_\tau)$ and partner actions $(c_\tau)$, and every $t\ge 1$,
\begin{equation}\label{eq:si-closed}
A_j^{t+1}=\phi^{t}\bar A+(1-\phi)\sum_{\tau=1}^{t}\phi^{\,t-\tau}\,w_j^{\tau}\,s_j(c_\tau).
\end{equation}
Fix the two sequences and let $A^{\pi}$ and $A^{U}$ be the attractions computed from the signals $\pi_j(c)$ and $U_j(c)$. Then
\begin{equation}\label{eq:si-decomp}
A_j^{U,t+1}=A_j^{\pi,t+1}-(1-\phi)\sum_{\tau=1}^{t}\phi^{\,t-\tau}\,w_j^{\tau}\,\bigl[\alpha\,\pos{\Delta_j(c_\tau)}+\beta\,\pos{-\Delta_j(c_\tau)}\bigr],
\end{equation}
so $A_j^{U,t+1}\le A_j^{\pi,t+1}$, with strict inequality as soon as one term of the sum is positive.
\end{lemma}

\begin{proof}
\Cref{eq:si-closed} follows from \cref{eq:si-update} by induction on $t$. \Cref{eq:si-decomp} follows by subtracting the two instances of \eqref{eq:si-closed}, since $\pi_j(c)-U_j(c)=\alpha\,\pos{\Delta_j(c)}+\beta\,\pos{-\Delta_j(c)}\ge 0$ and $w_j^\tau\ge\delta\ge 0$.
\end{proof}

\Cref{eq:si-decomp} is the sense in which a reward-side term is written into what is learned. Along the same history, a choice-level learner holds exactly the attractions of a self-interested one, so removing the selection term leaves a self-interested learner with accurate attractions. A learning-level learner holds attractions that are lower by the discounted sum of the penalties, and removing the transformation at a given round does not restore them.

The signal of a choice-level learner is faithful at every $\delta$, but its attractions are not the payoffs themselves: by \eqref{eq:si-closed} an action that is not being chosen is updated with weight $\delta$, so against a fixed partner its attraction settles at $\delta$ times its payoff. This matters for what follows; it is made precise in \cref{prop:mean,thm:lockin}.

A \emph{learning rule} assigns to every history $h=\bigl((k_1,s^1),\dots,(k_{t-1},s^{t-1})\bigr)$ of past actions and signal vectors a probability distribution $\ell(h)$ over the actions. Let $\varpi$ be the permutation of $J$ that exchanges two actions $j$ and $j'$; it acts on a signal vector by exchanging its $j$ and $j'$ entries, and on a history entry by entry. The rule is \emph{symmetric in $j$ and $j'$} if $\ell(\varpi h)(\varpi i)=\ell(h)(i)$ for every history $h$ and action $i$: relabelling the two actions, in what was done and in what was recorded, relabels the choice probabilities and changes nothing else.

\begin{theorem}[Tie]\label{thm:tie}
Let a learner face an environment that returns the same signal vector $s=(s_i)_{i\in J}$ in every round, and let its rule be symmetric in $j$ and $j'$. If $s_j=s_{j'}$, then $P(k_t=j)=P(k_t=j')$ in every round $t$.
\end{theorem}

\begin{proof}
Because $s_j=s_{j'}$, $\varpi s=s$, so if $h$ is a history the environment can produce then so is $\varpi h$, with the actions relabelled and the signal vectors unchanged. I claim that $h$ and $\varpi h$ have the same probability, for histories of every length. The empty history is its own image. If the claim holds for histories of length $t-1$, then for such a history $h$ and an action $i$,
\[
P\bigl((\varpi h,(\varpi i,s))\bigr)=P(\varpi h)\,\ell(\varpi h)(\varpi i)=P(h)\,\ell(h)(i)=P\bigl((h,(i,s))\bigr),
\]
which is the claim for length $t$. Summing over histories of length $t-1$, and using that $h\mapsto\varpi h$ is a bijection,
\[
P(k_t=j')=\sum_h P(\varpi h)\,\ell(\varpi h)(\varpi j)=\sum_h P(h)\,\ell(h)(j)=P(k_t=j).\qedhere
\]
\end{proof}

The rule \eqref{eq:si-update} with a common initial attraction is symmetric in $j$ and $j'$ whenever its score treats the two alike, that is for $z=A$, and for the blended score when $F_j=F_{j'}$: exchanging the two labels together with their signals exchanges the two attractions in every round, and with them the two choice probabilities. The other rules considered in \cref{prop:other-rules} are symmetric in the same way.

\begin{corollary}[Tie at the threshold]\label{cor:tie}
Let a learning-level learner with a rule symmetric in the carry and the safe option face a fixed partner against whom the carry is profitable and behind, with margin $\rho$ and shortfall $\Delta$.
\begin{enumerate}[label=\textup{(\roman*)}, leftmargin=2.4em, itemsep=1pt, topsep=2pt]
\item If the learner chooses between the carry and the safe option only, then at $\alpha=\rho/\Delta$ it takes the carry with probability exactly $1/2$ in every round.
\item In the home game against a partner fixed at $40$, with all six contributions available, at $\omega=1/4$ under Fehr--Schmidt a rule symmetric in the contributions $0$, $20$, $40$, $60$ and $80$ takes each of them with the same probability in every round, so it takes the carry with probability at most $1/5$.
\end{enumerate}
\end{corollary}

\begin{proof}
(i) At $\alpha=\rho/\Delta$ the carry's signal is $\pi-\alpha\Delta=r_0$, equal to that of the safe option, and \cref{thm:tie} gives equal probabilities that sum to one. (ii) Against $40$ the contributions $0$, $20$, $40$ and $60$ fail and are recorded at $100$, and the carry is recorded at $110-40\omega=100$. \Cref{thm:tie} applies to each pair among the five, and five equal probabilities sum to at most one.
\end{proof}

No property of the rule beyond its symmetry enters \cref{cor:tie}: the weight at which the two actions tie is read off the payoffs. The next results show that the carry is taken more often than not below that weight and less often than not above it. They rest on a comparison of two learners driven by the same randomness.

\begin{lemma}[Monotone coupling]\label{lem:coupling}
Consider two learners $X$ and $Y$, each choosing between actions $0$ and $1$. Learner $X$ has a state $x_t=(x_{t,0},x_{t,1})\in\mathbb R^2$, takes action $1$ with probability $p_X(x_t)$, and moves to $x_{t+1}=G_X(x_t,k)$ after taking action $k$; likewise $Y$ with $y_t$, $p_Y$ and $G_Y$. Write $x\succeq y$ when $x_1\ge y_1$ and $x_0\le y_0$. Let $\mathcal S\subset\mathbb R^2\times\mathbb R^2$ contain the initial pair $(x_1,y_1)$, and suppose that for every $(x,y)\in\mathcal S$:
\begin{enumerate}[label=\textup{(\alph*)}, leftmargin=2.4em, itemsep=1pt, topsep=2pt]
\item $p_X(x)\ge p_Y(y)$;
\item the pairs $\bigl(G_X(x,1),G_Y(y,1)\bigr)$, $\bigl(G_X(x,0),G_Y(y,0)\bigr)$ and $\bigl(G_X(x,1),G_Y(y,0)\bigr)$ lie in $\mathcal S$.
\end{enumerate}
Then the two learners can be defined on one probability space so that, for every $t$, $(x_t,y_t)\in\mathcal S$ and $X$ takes action $1$ whenever $Y$ does. In particular $P(k_t^X=1)\ge P(k_t^Y=1)$ for every $t$.
\end{lemma}

\begin{proof}
Let $u_1,u_2,\dots$ be independent and uniform on $[0,1]$, and set $k_t^X=\mathbf 1\{u_t<p_X(x_t)\}$ and $k_t^Y=\mathbf 1\{u_t<p_Y(y_t)\}$. Each learner then takes action $1$ with the required conditional probability given its own past, so each has its original law. Suppose $(x_t,y_t)\in\mathcal S$. By (a), $k_t^Y=1$ implies $k_t^X=1$, so the pair of actions is $(1,1)$, $(0,0)$ or $(1,0)$, and by (b) $(x_{t+1},y_{t+1})\in\mathcal S$. Induction on $t$ gives the first claim, and $P(k_t^X=1)=\mathbb E\,p_X(x_t)\ge\mathbb E\,p_Y(y_t)=P(k_t^Y=1)$.
\end{proof}

Let $\Logit(x)=1/(1+e^{-x})$. In the carry decision under the rule \eqref{eq:si-update}, with action $1$ the carry, the state is $(A_0^t,A_1^t)$ and the carry is taken with probability
\begin{equation}\label{eq:si-binary}
p\bigl(A^t\bigr)=\Logit\Bigl(\lambda\bigl[\vartheta\,(A_1^t-A_0^t)+\eta\bigr]\Bigr),
\end{equation}
where $(\vartheta,\eta)=(1,0)$ for a self-interested or learning-level learner and $(\vartheta,\eta)=\bigl(1-\omega,\ \omega(F_k-F_0)\bigr)$ for a choice-level learner.

\begin{theorem}[Sign of the carry decision]\label{thm:sign}
Consider the carry decision under the rule \eqref{eq:si-update} with $\phi\in[0,1)$, $\delta\in[0,1]$, $\lambda>0$, a common initial attraction, and $r_0\ge 0$. Write $q_t(v)$ for the probability that the carry is taken in round $t$ when its signal is $v$.
\begin{enumerate}[label=\textup{(\roman*)}, leftmargin=2.4em, itemsep=1pt, topsep=2pt]
\item \emph{Self-interested and learning-level learners.} $q_1(v)=1/2$, and for every $t\ge 2$,
\[
q_t(v)>\tfrac12\ \text{ if } v>r_0,\qquad q_t(v)=\tfrac12\ \text{ if } v=r_0,\qquad q_t(v)<\tfrac12\ \text{ if } v<r_0 .
\]
Moreover $q_t(v)\ge q_t(v')$ whenever $v\ge v'\ge 0$.
\item \emph{Choice-level learners.} Let the carry be profitable, $v=\pi>r_0$, and suppose the prior does not favour the safe option over the carry, $F_k\ge F_0$. Then $q_t\ge 1/2$ for every $t\ge 1$ and every $\omega\in[0,1]$, with strict inequality for $t\ge 2$ when $\omega<1$.
\end{enumerate}
\end{theorem}

\begin{proof}
Throughout, $Y$ denotes the learner of the same kind whose two signals both equal $r_0$ and, in part (ii), whose prior has $F_k=F_0$. Its rule is symmetric in the two actions, so by \cref{thm:tie} it takes the carry with probability $1/2$ in every round.

\emph{Order preservation.} Let $X$ and $X'$ follow \eqref{eq:si-update} with signals $(r_0,v)$ and $(r_0,v')$ for the safe option and the carry, where $v\ge v'$, $r_0\ge 0$, and either $v'\ge 0$ or $v'<0\le v$. Apply \cref{lem:coupling} with $X'$ in the role of $Y$, states $x=(A_0,A_1)$ and $y=(A'_0,A'_1)$, and $\mathcal S=\{(x,y):x\succeq y\}$. Suppose $x\succeq y$ and that $X$ takes the carry whenever $X'$ does, which covers the three pairs of actions in condition (b). Then the weights satisfy $w_1\ge w'_1\ge 0$ and $0\le w_0\le w'_0$. Hence $w_1v\ge w'_1v'$: if $v'\ge 0$ because all four factors are non-negative, and if $v'<0\le v$ because the left side is non-negative and the right side is not positive. Also $w_0r_0\le w'_0r_0$ because $r_0\ge 0$. By \eqref{eq:si-update}, the updated attractions satisfy
\begin{align*}
\phi A_1+(1-\phi)\,w_1v&\ \ge\ \phi A'_1+(1-\phi)\,w'_1v',\\
\phi A_0+(1-\phi)\,w_0r_0&\ \le\ \phi A'_0+(1-\phi)\,w'_0r_0,
\end{align*}
which is condition (b). Condition (a) holds when both learners use \eqref{eq:si-binary} with the same $\vartheta\ge 0$ and offsets $\eta\ge\eta'$, because $\Logit$ is increasing and $A_1-A_0\ge A'_1-A'_0$. The two learners start from the same state, so \cref{lem:coupling} applies.

\emph{Part (i).} The first choice is made from equal attractions, so $q_1(v)=1/2$. The case $v=r_0$ is \cref{thm:tie}. The monotonicity statement is the order preservation just proved, with $\eta=\eta'=0$. Let $v>r_0$ and compare $X$, with signals $(r_0,v)$, with $Y$; order preservation applies with $v'=r_0\ge 0$ and gives $q_t(v)\ge 1/2$. For strictness fix $t\ge 2$ and let $\mathcal E$ be the event that $Y$ takes the carry in round $t-1$; it has probability $1/2$, and on it $X$ takes the carry too. On $\mathcal E$,
\[
A_1^{X,t}=\phi A_1^{X,t-1}+(1-\phi)v>\phi A_1^{Y,t-1}+(1-\phi)r_0=A_1^{Y,t},\qquad A_0^{X,t}\le A_0^{Y,t},
\]
using $\phi<1$ and $v>r_0$. So $p(A^{X,t})>p(A^{Y,t})$ on $\mathcal E$ and $p(A^{X,t})\ge p(A^{Y,t})$ elsewhere, and taking expectations $q_t(v)>1/2$. Let $v<r_0$ and compare $Y$, in the role of the higher learner, with $X$; order preservation applies to the signals $r_0\ge v$ since $r_0\ge 0$, and gives $q_t(v)\le 1/2$. For strictness let $\mathcal E'$ be the event that $X$ takes the carry in round $t-1$, which has positive probability because \eqref{eq:si-binary} is positive, and on which $Y$ takes the carry too. On $\mathcal E'$, $A_1^{Y,t}=\phi A_1^{Y,t-1}+(1-\phi)r_0>\phi A_1^{X,t-1}+(1-\phi)v=A_1^{X,t}$ and $A_0^{Y,t}\le A_0^{X,t}$, so $q_t(v)<1/2$.

\emph{Part (ii).} Let $X$ be the choice-level learner, with signals $(r_0,\pi)$, $\vartheta=1-\omega$ and $\eta=\omega(F_k-F_0)\ge 0$, and let $Y$ have signals $(r_0,r_0)$, the same $\vartheta$ and $\eta'=0$. Order preservation applies and gives $q_t\ge 1/2$. If $\omega<1$ and $t\ge 2$, the argument for strictness in part (i) applies on the event $\mathcal E$, since $\vartheta>0$.
\end{proof}

Under learning-level placement with Fehr--Schmidt, at an outcome that is profitable and behind, $v=\pi-\omega\Delta$, and \cref{thm:sign}(i) reads: in every round after the first the carry is taken with probability above, equal to, or below one half according as $\omega$ is below, equal to, or above $\omega^{*}=\rho/\Delta$; and, as long as $\pi-\omega\Delta\ge 0$, that probability is non-increasing in $\omega$ round by round. This holds for every $\phi$, $\delta$ and $\lambda$. By part (ii) a choice-level learner in the same position takes the carry at least half the time at every $\omega$. In the home game the carry against a partner at $40$ has signal $110-40\omega\ge 70$, and $F_{80}-F_0=20$, so the hypotheses hold throughout.

\begin{remark}\label{rem:nonneg}
The hypothesis $r_0\ge 0$ cannot be dropped. In \eqref{eq:si-update} an action that is not chosen is updated with a fraction $\delta$ of its signal, so when signals are negative the action just taken is marked down by more than the one left untried, and the learner alternates. With $r_0=-10$, $v=-12$, $\delta=\phi=1/2$ and $\lambda=2$, the carry is the worse action and yet $q_4(v)=0.585$. The tie of \cref{thm:tie} is unaffected. The hypothesis $F_k\ge F_0$ in part (ii) cannot be dropped either: a prior that favours the safe option can hold $q_t$ below one half however profitable the carry is. This is the sense in which a term at selection can still lower cooperation.
\end{remark}

\begin{proposition}[Other learning rules]\label{prop:other-rules}
In the carry decision, with signals $r_0$ for the safe option and $v$ for the carry, let $q_t$ be the probability that the carry is taken in round $t$. For each of the following rules, $q_t\ge 1/2$ for all $t$ if $v>r_0$, $q_t=1/2$ for all $t$ if $v=r_0$, and $q_t\le 1/2$ for all $t$ if $v<r_0$.
\begin{enumerate}[label=\textup{(\roman*)}, leftmargin=2.4em, itemsep=1pt, topsep=2pt]
\item \emph{Incremental value learning.} The value of the chosen action moves to $Q+\alpha_Q(s-Q)$, $\alpha_Q\in(0,1]$, the other value is unchanged, the carry is taken with probability $\Logit(\lambda(Q_1-Q_0))$, and both values start at a common $Q^{1}\le r_0$.
\item \emph{Cumulative reinforcement.} Propensities start at a common $\nu^{1}>0$ and move to $(1-f)\nu+\pos{s}$ for the chosen action and $(1-f)\nu$ for the other, $f\in[0,1)$; the carry is taken with probability $\nu_1/(\nu_0+\nu_1)$.
\item \emph{Policy gradient with the expected payoff as baseline.} The carry is taken with probability $p_t=\Logit(\theta_t)$, $\theta_1=0$, and after taking action $k$
\[
\theta_{t+1}=\theta_t+\gamma\bigl[(s_k-\bar s_t)\bigl(\mathbf 1\{k=1\}-p_t\bigr)-\varepsilon\,p_t(1-p_t)\,\theta_t\bigr],\qquad \bar s_t=p_tv+(1-p_t)r_0,
\]
with step $\gamma>0$ and entropy weight $\varepsilon\ge 0$ such that $\gamma\varepsilon<4$.
\item \emph{Logit response.} The carry is taken with probability $\Logit(\lambda(v-r_0))$ in every round.
\end{enumerate}
In \textup{(i)} and \textup{(iii)} the inequalities are strict for $t\ge 2$; in \textup{(ii)} they are strict for $t\ge 2$ when $\pos{v}\ne\pos{r_0}$; in \textup{(iv)} they are strict for all $t$.
\end{proposition}

\begin{proof}
Each rule is symmetric in the two actions, so the case $v=r_0$ is \cref{thm:tie}. In (i) and (ii) let $Y$ be the learner with both signals equal to $r_0$.

(i) Let $v>r_0$ and let $X$ have signals $(r_0,v)$. Take $\mathcal S$ to be the set of pairs of states $(Q^X,Q^Y)$ with $Q^X\succeq Q^Y$ and $Q_0^X,\,Q_1^Y\le r_0$. It contains the initial pair, and condition (a) of \cref{lem:coupling} holds. If both take the carry, $Q_1^X$ moves to $(1-\alpha_Q)Q_1^X+\alpha_Qv\ge(1-\alpha_Q)Q_1^Y+\alpha_Qr_0$, and the latter is at most $r_0$. If both take the safe option, $Q_0^X$ moves to $(1-\alpha_Q)Q_0^X+\alpha_Qr_0\le(1-\alpha_Q)Q_0^Y+\alpha_Qr_0$, and the former is at most $r_0$. If $X$ takes the carry and $Y$ the safe option, $Q_1^X$ moves to a convex combination of $Q_1^X\ge Q_1^Y$ and $v>r_0\ge Q_1^Y$, hence stays at least $Q_1^Y$, which is unchanged; and $Q_0^Y$ moves to a convex combination of $Q_0^Y\ge Q_0^X$ and $r_0\ge Q_0^X$, hence stays at least $Q_0^X$, which is unchanged. So (b) holds and $q_t\ge 1/2$. When both took the carry in round $t-1$, an event of probability $1/2$, $Q_1^{X,t}-Q_1^{Y,t}\ge\alpha_Q(v-r_0)>0$, which gives strictness as in \cref{thm:sign}. For $v<r_0$ exchange the roles: with $Y$ the higher learner, take pairs with $Q^Y\succeq Q^X$ and $Q_1^X,\,Q_0^Y\le r_0$; the first bound holds because $Q_1^X$ is a convex combination of $Q^1\le r_0$ and $v<r_0$. The three cases are checked in the same way.

(ii) Let $v>r_0$, so that $\pos{v}\ge\pos{r_0}$, and take $\mathcal S=\{(\nu^X,\nu^Y):\nu^X\succeq \nu^Y\}$; propensities stay positive, and $\nu_1/(\nu_0+\nu_1)$ is increasing in $\nu_1$ and decreasing in $\nu_0$, so (a) holds. If both take the carry, $\nu_1^X$ gains $\pos{v}\ge\pos{r_0}$. If both take the safe option, both $\nu_0$ gain $\pos{r_0}$. If $X$ takes the carry and $Y$ the safe option, $\nu_1^X$ gains $\pos{v}\ge 0$ while $\nu_1^Y$ gains nothing, and $\nu_0^Y$ gains $\pos{r_0}\ge 0$ while $\nu_0^X$ gains nothing. In each case the common factor $1-f$ preserves the order. So (b) holds. Strictness for $\pos{v}>\pos{r_0}$ and the case $v<r_0$ follow as before.

(iii) If $k=1$ then $(s_k-\bar s_t)(1-p_t)=(1-p_t)^2(v-r_0)$, and if $k=0$ then $(s_k-\bar s_t)(-p_t)=p_t^2(v-r_0)$. Hence $\theta_{t+1}=\bigl(1-\gamma\varepsilon\,p_t(1-p_t)\bigr)\theta_t+\gamma\,d_t\,(v-r_0)$ with $d_t\in\{(1-p_t)^2,p_t^2\}$, $d_t>0$. Since $p_t(1-p_t)\le 1/4$ and $\gamma\varepsilon<4$, the first coefficient is positive. Starting from $\theta_1=0$, induction gives that $\theta_t$ has the sign of $v-r_0$ for every $t\ge 2$, on every path, and $p_t=\Logit(\theta_t)$.

(iv) is immediate.
\end{proof}

The condition $Q^1\le r_0$ in (i) is needed: with values initialised far above both signals the learner alternates in the early rounds and $q_t$ can fall below one half while $v>r_0$.

\Cref{thm:sign} concerns a learner that starts from equal attractions. The long-run picture, and the dependence on where the learner starts, is governed by the expected motion of the attractions.

\begin{proposition}[Expected motion and rest points]\label{prop:mean}
Let a learner following \eqref{eq:si-update} face partner actions that are independent across rounds and of the learner's own play, with a common distribution, and write $\bar s_j$ for the expected signal of action $j$. Then
\begin{equation}\label{eq:si-drift}
\mathbb E\bigl[A_j^{t+1}-A_j^t\,\big|\,A^t\bigr]=(1-\phi)\Bigl(\bigl[\delta+(1-\delta)P^t(j)\bigr]\bar s_j-A_j^t\Bigr).
\end{equation}
Call $A$ a \emph{rest point} if the right side vanishes for every $j$, that is
\begin{equation}\label{eq:si-rest}
A_j=\bigl[\delta+(1-\delta)P(j)\bigr]\bar s_j\quad\text{for all } j,
\end{equation}
with $P$ the choice probabilities at $A$.
\begin{enumerate}[label=\textup{(\roman*)}, leftmargin=2.4em, itemsep=1pt, topsep=2pt]
\item A rest point exists.
\item If $\delta=1$ the rest point is unique, $A_j=\bar s_j$, and the choice probabilities there are proportional to $\exp(\lambda z_j)$ with $z=\bar s$, or $z=(1-\omega)\bar s+\omega F$ for a blended score.
\end{enumerate}
In the carry decision with constant signals $r_0\ge 0$ and $v\ge 0$, $r_0+v>0$, the rest points correspond to the solutions $p\in(0,1)$ of
\begin{equation}\label{eq:si-fp}
p=h(p),\qquad h(p)=\Logit\Bigl(\lambda\bigl[\vartheta\,D(p)+\eta\bigr]\Bigr),\qquad D(p)=\delta v-r_0+(1-\delta)(v+r_0)\,p,
\end{equation}
where $p$ is the probability of the carry and $(\vartheta,\eta)$ is as in \eqref{eq:si-binary}. Then:
\begin{enumerate}[label=\textup{(\roman*)}, leftmargin=2.4em, itemsep=1pt, topsep=2pt, resume]
\item \eqref{eq:si-fp} has at least one and at most three solutions, and exactly one if $\lambda\vartheta(1-\delta)(v+r_0)\le 4$.
\item $D(1/2)=\tfrac12(1+\delta)(v-r_0)$. With $\eta=0$ and $\vartheta>0$, $p=1/2$ solves \eqref{eq:si-fp} if and only if $v=r_0$; if $v<r_0$ the smallest solution lies below $1/2$, and if $v>r_0$ the largest lies above $1/2$.
\item The smallest and the largest solution are non-decreasing in $v$ and in $\eta$.
\end{enumerate}
\end{proposition}

\begin{proof}
Given $A^t$, the learner's action and the partner's are independent, so $\mathbb E[w_j^ts_j^t\mid A^t]=\bigl[P^t(j)+\delta(1-P^t(j))\bigr]\bar s_j$, and \eqref{eq:si-drift} follows from \eqref{eq:si-update}.

(i) Let $M_j(A)=[\delta+(1-\delta)P(j)]\,\bar s_j$. The factor in brackets lies in $[\delta,1]$, so $M$ maps $\mathbb R^m$ into the box $\prod_j[\min(\delta\bar s_j,\bar s_j),\max(\delta\bar s_j,\bar s_j)]$, and it is continuous. By Brouwer's theorem its restriction to the box has a fixed point. (ii) If $\delta=1$ then $M(A)=\bar s$ for every $A$.

In the carry decision \eqref{eq:si-rest} gives $A_1=[\delta+(1-\delta)p]v$ and $A_0=[\delta+(1-\delta)(1-p)]r_0$, so $A_1-A_0=\delta v-r_0+(1-\delta)(v+r_0)p=D(p)$, and $p=\Logit(\lambda[\vartheta(A_1-A_0)+\eta])$ is \eqref{eq:si-fp}; conversely a solution of \eqref{eq:si-fp} defines a rest point through the two expressions for $A_1$ and $A_0$.

(iii) Put $g(p)=h(p)-p$ and $\kappa=\lambda\vartheta(1-\delta)(v+r_0)\ge 0$. Since $0<h<1$, $g(0)>0>g(1)$, so $g$ has a zero. If $\kappa=0$ then $h$ is constant and the zero is unique. Let $\kappa>0$. Then $g'(p)=\kappa\,\Logit'\bigl(\lambda[\vartheta D(p)+\eta]\bigr)-1$. The function $\Logit'(x)=\Logit(x)(1-\Logit(x))$ is strictly increasing on $(-\infty,0]$ and strictly decreasing on $[0,\infty)$, and its argument here is strictly increasing in $p$, so $g'$ has at most two zeros and, by Rolle's theorem, $g$ has at most three. Since $\Logit'\le 1/4$ with equality only at $0$, $\kappa\le 4$ gives $g'\le 0$ with equality at one point at most, so $g$ is strictly decreasing and has one zero.

(iv) The formula for $D(1/2)$ is a direct computation. With $\eta=0$, $h(1/2)=\Logit(\lambda\vartheta D(1/2))$ equals $1/2$ exactly when $D(1/2)=0$, that is $v=r_0$. If $v<r_0$ then $g(1/2)<0<g(0)$, so $g$ has a zero in $(0,1/2)$; if $v>r_0$ then $g(1/2)>0>g(1)$ and $g$ has a zero in $(1/2,1)$.

(v) $h$ is non-decreasing in $p$, in $\eta$, and in $v$, the last because $\partial D/\partial v=\delta+(1-\delta)p\ge 0$. Let $x_0=0$ and $x_{n+1}=h(x_n)$. The sequence is non-decreasing and bounded, so it converges to a solution $x^{*}$ of \eqref{eq:si-fp}; any solution $y$ satisfies $y\ge x_n$ for all $n$ by induction, so $x^{*}$ is the smallest solution. Raising $v$ or $\eta$ raises $h$ pointwise, hence each $x_n$, hence $x^{*}$. The largest solution is treated in the same way from $x_0=1$.
\end{proof}

Under learning-level placement $v=\pi-\omega\Delta$ falls with $\omega$, so by (v) the smallest and largest rest-point probabilities of carrying are non-increasing in $\omega$, and by (iv) the value $1/2$ is a rest point at $\omega^{*}$ and at no other weight. When $\lambda(1-\delta)(v+r_0)>4$ there can be three rest points: one near refusal, one near carrying, and one between. Which the learner approaches then depends on its history, and \cref{thm:lockin} gives the exact conditions in the limit of sharp choice. At $\delta=1$ the rest point is unique and equals the logit response to the expected signals \cite{mckelveypalfrey1995}, so there a violation of reservation dominance translates directly into the carry being chosen less often than the safe option.

\subsection{Two learners: where play can lock}\label{sec:si-pairs}

Consider two learners, $i=1,2$, each following \eqref{eq:si-update} with its own $\delta_i$ and $\phi_i$, a signal $s^i$, and a score $z^{i,t}=\vartheta_iA^{i,t}+\eta^i$, where $(\vartheta_i,\eta^i)=(1,0)$ for a self-interested or learning-level learner and $(\vartheta_i,\eta^i)=(1-\omega_i,\omega_iF)$ for a choice-level or combined one. For a profile $(k_1,k_2)$ and an action $j\ne k_1$ define
\begin{equation}\label{eq:si-g}
g^1_j=\vartheta_1\bigl[s^1_{k_1}(k_2)-\delta_1\,s^1_j(k_2)\bigr]+\eta^1_{k_1}-\eta^1_j ,
\end{equation}
and $g^2_j$, $j\ne k_2$, in the same way with the roles of the players exchanged. Call the profile \emph{absorbing} if $g^i_j>0$ for both players and all $j\ne k_i$, and \emph{transient} if $g^i_j<0$ for some player and some $j$.

\begin{theorem}[Lock-in]\label{thm:lockin}
Let $\mu^i_j(t)=z^{i,t}_{k_i}-z^{i,t}_j$ be the lead of action $k_i$ over action $j$ in player $i$'s score at the start of round $t$.
\begin{enumerate}[label=\textup{(\roman*)}, leftmargin=2.4em, itemsep=1pt, topsep=2pt]
\item If the profile $(k_1,k_2)$ is played in rounds $t_0,\dots,t_0+n-1$, then
\begin{equation}\label{eq:si-lead}
\mu^i_j(t_0+n)=\phi_i^{\,n}\,\mu^i_j(t_0)+\bigl(1-\phi_i^{\,n}\bigr)\,g^i_j .
\end{equation}
\item Suppose each learner takes an action with the highest score. If the profile is absorbing and all leads are positive at round $t_0$, the profile is played in every round $t\ge t_0$.
\item Suppose each learner takes an action with the highest score. If $g^i_j<0$ for some $i$ and $j$, the profile is not played in every round after $t_0$; when $\phi_i>0$ it is abandoned within $\bigl\lfloor\log\bigl(1+\pos{\mu^i_j(t_0)}/\lvert g^i_j\rvert\bigr)/\log(1/\phi_i)\bigr\rfloor+1$ further rounds, and when $\phi_i=0$ within one.
\item Suppose instead each learner draws its action with probabilities proportional to $\exp(\lambda_iz^{i,t}_j)$. If $g^i_j\ge\gamma$ and $\mu^i_j(t_0)\ge\gamma$ for both players and all $j\ne k_i$, for some $\gamma>0$, then, with $\lambda=\min(\lambda_1,\lambda_2)$, the profile is played in all of the rounds $t_0,\dots,t_0+N-1$ with probability at least $\bigl(1-(m-1)e^{-\lambda\gamma}\bigr)_{+}^{2N}$.
\end{enumerate}
\end{theorem}

\begin{proof}
(i) While the profile is played, player $1$ receives the signals $s^1_j(k_2)$, with weight $1$ on $k_1$ and $\delta_1$ on every other action, so by \eqref{eq:si-update}
\[
A^{1,t+1}_{k_1}-A^{1,t+1}_j=\phi_1\bigl(A^{1,t}_{k_1}-A^{1,t}_j\bigr)+(1-\phi_1)\bigl[s^1_{k_1}(k_2)-\delta_1s^1_j(k_2)\bigr].
\]
Multiplying by $\vartheta_1$ and adding $\eta^1_{k_1}-\eta^1_j=\phi_1(\eta^1_{k_1}-\eta^1_j)+(1-\phi_1)(\eta^1_{k_1}-\eta^1_j)$ gives $\mu^1_j(t+1)=\phi_1\mu^1_j(t)+(1-\phi_1)g^1_j$, and \eqref{eq:si-lead} follows by induction on $n$; likewise for player $2$.

(ii) If the leads are positive at round $t$ each learner's unique highest score is at $k_i$, so the profile is played, and by (i) each lead at $t+1$ is a convex combination of two positive numbers. Induction on $t$.

(iii) If the profile were played in rounds $t_0,\dots,t_0+n-1$ then by \eqref{eq:si-lead} $\mu^i_j(t_0+n)\le\phi_i^{\,n}\pos{\mu^i_j(t_0)}-(1-\phi_i^{\,n})\lvert g^i_j\rvert$, which is negative as soon as $\phi_i^{\,n}<\lvert g^i_j\rvert/(\pos{\mu^i_j(t_0)}+\lvert g^i_j\rvert)$. The stated number of rounds is the smallest $n$ with this property. With a negative lead, $k_i$ does not have the highest score and is not played in round $t_0+n$.

(iv) By (i), as long as the profile has been played every lead is a convex combination of numbers that are at least $\gamma$. A learner whose leads are all at least $\gamma$ takes an action other than $k_i$ with probability $\sum_{j\ne k_i}e^{\lambda_iz_j}/\sum_{l}e^{\lambda_iz_l}\le\sum_{j\ne k_i}e^{-\lambda_i\mu_j}\le(m-1)e^{-\lambda\gamma}$. Given the attractions the two learners draw independently. Multiplying the conditional probabilities over the $N$ rounds gives the bound.
\end{proof}

The quantity $s_{k}-\delta s_j$ in \eqref{eq:si-g} compares what the action in use is recorded at with a fraction $\delta$ of what an untried action would have been recorded at. A profile is absorbing when no untried action, so discounted, overtakes the one in use. At $\delta=1$ this is the equilibrium condition:

\begin{corollary}\label{cor:nash}
If $\delta_1=\delta_2=1$, a profile is absorbing if and only if it is a strict Nash equilibrium of the game with payoffs $\vartheta_is^i_j(c)+\eta^i_j$. Under learning-level placement with Fehr--Schmidt in the home game the absorbing profiles are therefore $(40,80)$, $(60,60)$ and $(80,40)$ for $\omega<1/4$, and $(60,60)$ alone for $\omega>1/4$.
\end{corollary}

\begin{proof}
With $\delta_i=1$, $g^i_j=[\vartheta_is^i_{k_i}(k_{-i})+\eta^i_{k_i}]-[\vartheta_is^i_j(k_{-i})+\eta^i_j]$, which is positive for all $j\ne k_i$ exactly when $k_i$ is the unique best response to $k_{-i}$. The second statement follows from \cref{prop:recorded-eq} and the best responses computed in its proof. For $\omega<1/4$ the best responses to $40$, $60$ and $80$ are single contributions, so the three successful equilibria are strict, while each failing equilibrium involves a best response to $0$ or $20$, which is not unique. For $\omega>1/4$ each failing equilibrium involves a best response to $0$, $20$ or $40$, none of which is unique, and $(60,60)$ is strict.
\end{proof}

For $\delta<1$ a learner can hold to an action that is not a best response, because the alternatives are recorded at a discount. The two placements then differ in which profiles can hold play, and in how that set moves with $\omega$.

\begin{proposition}[Lock-in under learning-level placement]\label{prop:lock-learning}
Let both learners use learning-level placement with a member of the family \eqref{eq:si-family}, and let Assumption~\ref{ass:safe} hold.
\begin{enumerate}[label=\textup{(\roman*)}, leftmargin=2.4em, itemsep=1pt, topsep=2pt]
\item If at a profile player $i$'s outcome is profitable and behind, with payoff $\pi$ and shortfall $\Delta$, the profile is absorbing only if $\alpha<(\pi-\delta_ir_0)/\Delta$. For $\alpha>(\pi-\delta_ir_0)/\Delta$ it is transient.
\end{enumerate}
In the home game with Fehr--Schmidt and $\omega\in[0,1]$:
\begin{enumerate}[label=\textup{(\roman*)}, leftmargin=2.4em, itemsep=1pt, topsep=2pt, resume]
\item $(60,60)$ is absorbing for all $\delta_1,\delta_2\in[0,1]$ and all $\omega$.
\item $(80,40)$ is absorbing if and only if $\omega<(110-100\,\delta)/40$, with $\delta$ the counterfactual weight of the player contributing $80$.
\item A failing profile is absorbing if and only if $\delta_i\max_{j\ne k_i}U_j(k_{-i})<100$ for $i=1,2$. The set of pairs $(\delta_1,\delta_2)$ for which it is absorbing does not shrink as $\omega$ rises.
\item A failing profile with both contributions in $\{0,20,40\}$ is absorbing if and only if $\delta_1,\delta_2<1$ and each player whose partner contributes $40$ has
\[
\delta_i<\delta^{*}(\omega)=\min\Bigl\{1,\ \frac{100}{110-40\,\omega}\Bigr\}.
\]
In particular, for $\omega\ge 1/4$ all nine such profiles are absorbing whenever $\delta_1,\delta_2<1$.
\end{enumerate}
\end{proposition}

\begin{proof}
Here $\vartheta_i=1$ and $\eta^i=0$, so $g^i_j=U_{k_i}(k_{-i})-\delta_iU_j(k_{-i})$.

(i) Taking $j=0$ and using $U_0=r_0$, $g^i_0=\pi-\alpha\Delta-\delta_ir_0$, which is positive if and only if $\alpha<(\pi-\delta_ir_0)/\Delta$ and negative if and only if the reverse strict inequality holds.

(ii) Against $60$ every contribution other than $60$ is recorded at $100$, at $110-20\omega$ or at $90-40\omega$, hence at no more than $110$, while $60$ is recorded at $130$. So $g^i_j\ge 130-110\,\delta_i\ge 20$.

(iii) For the player contributing $80$, the played action is recorded at $110-40\omega$; against $40$ the contributions $0$, $20$, $40$ and $60$ are recorded at $100$ and the contribution $100$ at $90-60\omega\le 100$. So the smallest of that player's $g_j$ is $110-40\omega-100\,\delta$. For the player contributing $40$, the played action is recorded at $150-20\omega$, and by the proof of \cref{prop:recorded-eq} the highest recorded alternative against $80$ is $130-10\omega$; that player's smallest $g_j$ is $150-20\omega-\delta'(130-10\omega)\ge 20-10\omega>0$ for every $\delta'\le 1$. The profile is absorbing exactly when $110-40\omega-100\,\delta>0$.

(iv) In a failing profile both played actions are recorded at $100$, so $g^i_j=100-\delta_iU_j(k_{-i})$, and, since $\delta_i\ge 0$, all are positive exactly when $\delta_i\max_{j\ne k_i}U_j(k_{-i})<100$. Each $U_j(c)$ is non-increasing in $\omega$, since $U_{\omega,\omega/2}(x,y)=x-\omega[\pos{y-x}+\tfrac12\pos{x-y}]$. So the condition on $(\delta_1,\delta_2)$ is weakened as $\omega$ rises.

(v) Let $k_1,k_2\in\{0,20,40\}$. If the partner contributes $0$, every alternative fails and is recorded at $100$. If the partner contributes $20$, the alternatives fail, except $100$, which is recorded at $90-80\omega<100$; at least one alternative fails. In both cases the maximum in (iv) is $100$ and the condition is $\delta_i<1$. If the partner contributes $40$, the alternatives are recorded at $100$, except $80$ at $110-40\omega$ and $100$ at $90-60\omega$; at least one alternative fails, so the maximum is $\max(100,110-40\omega)$ and the condition is $\delta_i<100/\max(100,110-40\omega)=\delta^{*}(\omega)$. For $\omega\ge 1/4$, $\delta^{*}(\omega)=1$.
\end{proof}

\begin{proposition}[Lock-in under choice-level placement]\label{prop:lock-choice}
Let both learners use choice-level placement in the home game with the prior $F=(100,110,120,130,120,110)$ and a common $\omega\in[0,1)$. Put
\[
\omega_F(\delta)=\frac{100\,(1-\delta)}{100\,(1-\delta)+10},\qquad \omega_C(\delta)=\frac{110-100\,\delta}{110-100\,\delta+10},
\]
so that $\omega_F(\delta)<\omega_C(\delta)$ and both are decreasing in $\delta$, and let $\underline\delta=\min(\delta_1,\delta_2)$.
\begin{enumerate}[label=\textup{(\roman*)}, leftmargin=2.4em, itemsep=1pt, topsep=2pt]
\item $(60,60)$ is absorbing for all $\delta_1,\delta_2\in[0,1]$ and all $\omega$.
\item No failing profile is absorbing when $\omega\ge\omega_F(\underline\delta)$.
\item No successful profile other than $(60,60)$ is absorbing when $\omega\ge\omega_C(\underline\delta)$.
\item If $\delta_1=\delta_2=\delta$, the profile $(80,40)$ is absorbing if and only if $\omega<\omega_C(\delta)$, and $(40,40)$ is absorbing if and only if $\delta<10/11$ and $\omega<\omega_F(\delta)$.
\end{enumerate}
Hence, if $\delta_1=\delta_2=\delta$, $(60,60)$ is the only absorbing profile if and only if $\omega\ge\omega_C(\delta)$.
\end{proposition}

\begin{proof}
Here $g^i_j=(1-\omega)\bigl[\pi_{k_i}(k_{-i})-\delta_i\pi_j(k_{-i})\bigr]+\omega(F_{k_i}-F_j)$. The prior has $F_{60}=130$ and $F_a\le 120$ for every other contribution $a$, and a contribution of $60$ pays $100$ or $130$, hence at least $100$, against every partner.

(i) Against $60$ every other contribution pays at most $110$, so $g^i_j\ge(1-\omega)(130-110\,\delta_i)+10\,\omega>0$.

(ii) In a failing profile some player $i$ contributes $a\ne 60$ and is paid $100$. For the alternative $60$, $g^i_{60}\le(1-\omega)(100-100\,\delta_i)-10\,\omega$, which is at most zero when $\omega\ge\omega_F(\delta_i)$, and $\omega_F(\delta_i)\le\omega_F(\underline\delta)$.

(iii) In a successful profile other than $(60,60)$ the larger contribution is $80$ or $100$, since two contributions of at most $60$ that sum to $120$ are both $60$. The player $i$ making it is paid at most $110$, so $g^i_{60}\le(1-\omega)(110-100\,\delta_i)-10\,\omega$, which is at most zero when $\omega\ge\omega_C(\delta_i)$, and $\omega_C(\delta_i)\le\omega_C(\underline\delta)$.

(iv) At $(80,40)$ the player contributing $80$ is paid $110$; the alternatives $0$, $20$, $40$ and $60$ pay $100$ with $F_{80}-F_j=20,10,0,-10$, and the alternative $100$ pays $90$ with $F_{80}-F_{100}=10$. The smallest $g_j$ is at $j=60$ and equals $(1-\omega)(110-100\,\delta)-10\,\omega$, positive exactly when $\omega<\omega_C(\delta)$. The player contributing $40$ is paid $150$; the alternatives $0$ and $20$ pay $100$, and $60$, $80$ and $100$ pay $130$, $110$ and $90$, with $F_{40}-F_j=20,10,-10,0,10$. Its smallest $g_j$ is at $j=60$ and equals $(1-\omega)(150-130\,\delta)-10\,\omega$, which is positive whenever $\omega<\omega_C(\delta)$, because $x/(x+10)$ is increasing in $x$ and $150-130\,\delta\ge 110-100\,\delta$. At $(40,40)$ both players are paid $100$; the alternatives $0$, $20$ and $60$ pay $100$ with $F_{40}-F_j=20,10,-10$, the alternative $80$ pays $110$ with $F_{40}-F_{80}=0$, and $100$ pays $90$ with $F_{40}-F_{100}=10$. So $g_{80}=(1-\omega)(100-110\,\delta)$, positive exactly when $\delta<10/11$; $g_{60}=(1-\omega)\,100\,(1-\delta)-10\,\omega$, positive exactly when $\omega<\omega_F(\delta)$; and under these two conditions the remaining $g_j$, which equal $(1-\omega)\,100\,(1-\delta)+20\,\omega$, $(1-\omega)\,100\,(1-\delta)+10\,\omega$ and $(1-\omega)(100-90\,\delta)+10\,\omega$, are positive.

For the final statement, if $\omega\ge\omega_C(\delta)$ then by (ii), (iii) and $\omega_F<\omega_C$ no profile other than $(60,60)$ is absorbing, and by (i) $(60,60)$ is. If $\omega<\omega_C(\delta)$ then $(80,40)$ is absorbing by (iv).
\end{proof}

\Cref{prop:lock-learning,prop:lock-choice} state the asymmetry at the level of the pair. Raising $\omega$ under learning-level placement removes the unequal provisions from the set of profiles that can hold play, by (i) and (iii) of \cref{prop:lock-learning}, and never removes a failing profile; from $\omega^{*}$ on, two learners with $\delta<1$ that have settled on contributions of at most $40$ stay there, since the one alternative that would pay more is recorded at no more than the safe option. Raising $\omega$ under choice-level placement removes the failing profiles and then the unequal provisions, and leaves the fair split as the only profile that can hold play. Both placements keep the fair split. \Cref{thm:lockin}(iv) carries these statements from sharp choice to the logit rule used in the paper: an absorbing profile, once reached with a lead, is held over any given horizon with probability approaching one as $\lambda$ grows.

\begin{remark}\label{rem:quit}
\Cref{prop:lock-learning}(iii) shows that past $\omega^{*}$ the counterfactual weight governs persistence. A learner with $\delta=1$ leaves the carry profile as soon as $\omega>\omega^{*}=1/4$. A learner with $\delta<1$ that has already settled on the carry keeps to it until $\omega$ reaches $(110-100\,\delta)/40$, which exceeds one for $\delta<0.7$, while by \cref{thm:sign} a learner starting afresh at the same $\omega>\omega^{*}$ takes the carry less than half the time in every round.
\end{remark}

\subsection{Extensions}\label{sec:si-ext}

\begin{proposition}[Full counterfactual weight]\label{prop:delta-one}
Let $\delta=1$. Then the attractions do not depend on the learner's own actions:
$A_j^{t+1}=\phi^{t}\bar A+(1-\phi)\sum_{\tau\le t}\phi^{\,t-\tau}s_j(c_\tau)$.
\begin{enumerate}[label=\textup{(\roman*)}, leftmargin=2.4em, itemsep=1pt, topsep=2pt]
\item A choice-level learner with weight $\omega$, prior $F$ and initial attraction $\bar A$ makes, against every sequence of partner actions, the same choices in law as a learner with score $z=A$ whose signal is $\tilde s_j(c)=(1-\omega)\pi_j(c)+\omega F_j$ and whose initial attractions are $(1-\omega)\bar A+\omega F_j$.
\item A learning-level learner has $A_j^{U,t+1}=A_j^{\pi,t+1}-\Pi_j^{t+1}$, where
\[
\Pi_j^{t+1}=(1-\phi)\sum_{\tau\le t}\phi^{\,t-\tau}\bigl[\alpha\,\pos{\Delta_j(c_\tau)}+\beta\,\pos{-\Delta_j(c_\tau)}\bigr]
\]
is the discounted average, over the partner's past actions, of the penalty action $j$ would have carried.
\end{enumerate}
\end{proposition}

\begin{proof}
With $\delta=1$ all weights in \eqref{eq:si-closed} equal one. (i) For the second learner, \eqref{eq:si-closed} gives
\[
\tilde A_j^{t+1}=\phi^{t}\bigl[(1-\omega)\bar A+\omega F_j\bigr]+(1-\phi)\sum_{\tau\le t}\phi^{\,t-\tau}\bigl[(1-\omega)\pi_j(c_\tau)+\omega F_j\bigr]=(1-\omega)A_j^{\pi,t+1}+\omega F_j ,
\]
since $(1-\phi)\sum_{\tau\le t}\phi^{\,t-\tau}=1-\phi^{t}$. This is the score of the choice-level learner in round $t+1$. (ii) is \eqref{eq:si-decomp} with unit weights.
\end{proof}

At $\delta=1$, then, a fixed target placed at selection and the same target written into the reward are one and the same learner, and a reward-side penalty acts as a selection-side penalty computed from remembered partner play. Position alone decides nothing there: the collapse at $\delta=1$ comes from the penalty violating reservation dominance, which the target of (i) cannot do by \cref{prop:safe-class}(ii). Position matters for $\delta<1$, where a reward-side term is weighted by the learner's own choices through $w_j^\tau$ and \cref{prop:lock-learning} applies.

\begin{proposition}[Groups]\label{prop:nplayer}
With $n\ge 2$ players let the recorded value of player $i$ be
\[
U_i=\pi_i-\frac{\omega}{n-1}\sum_{l\ne i}\pos{\pi_l-\pi_i}-\frac{\omega}{2(n-1)}\sum_{l\ne i}\pos{\pi_i-\pi_l},
\]
and write $e_i=\tfrac{1}{n-1}\sum_{l\ne i}\pos{\pi_l-\pi_i}$ and $d_i=\tfrac{1}{n-1}\sum_{l\ne i}\pos{\pi_i-\pi_l}$. At an outcome with $\pi_i>r_0$ and $e_i+d_i>0$, $U_i-r_0$ has the sign of $\omega^{*}_i-\omega$, where
\begin{equation}\label{eq:si-nstar}
\omega^{*}_i=\frac{\pi_i-r_0}{e_i+\tfrac12 d_i}.
\end{equation}
If all players earn the same, $U_i=\pi_i$ for every $\omega$.
\end{proposition}

\begin{proof}
$U_i-r_0=(\pi_i-r_0)-\omega\,(e_i+\tfrac12 d_i)$, and $e_i+\tfrac12d_i>0$. If all payoffs are equal, $e_i=d_i=0$.
\end{proof}

For $n=2$, \eqref{eq:si-nstar} is \cref{prop:threshold} with $(\alpha,\beta)=(\omega,\omega/2)$. In the $n$-player threshold game with threshold $60n$ the profile in which everyone contributes $60$ is recorded at its payoff. Two features of the two-player game do not carry over. For $n\ge 3$ the others can reach the threshold on their own, so contributing nothing no longer pays $r_0$ regardless; \eqref{eq:si-nstar} then applies at the outcomes in which player $i$ is pivotal, where withholding returns $r_0$ to all. And a contribution of $60$ can be behind, when another player contributes less and the rest make up the difference, so \cref{prop:harbour}(i) is specific to two players.

\begin{proposition}[Payoff noise]\label{prop:noise}
Let each player's payoff in each round be perturbed by an independent $\mathcal N(0,\sigma^2)$ shock, $\sigma>0$, the same shock applying to all of a player's actions in that round, and let $\tau=\sigma\sqrt2$. Let $\varphi$ and $\Phi$ be the standard normal density and distribution function and $\psi(y)=y\,\Phi(y/\tau)+\tau\,\varphi(y/\tau)$. For an outcome with payoff $x$ and shortfall $\Delta$, the expected recorded value under $U_{\alpha,\beta}$ is
\begin{equation}\label{eq:si-noise}
\mathbb E\,U=x+\beta\Delta-(\alpha+\beta)\,\psi(\Delta).
\end{equation}
\begin{enumerate}[label=\textup{(\roman*)}, leftmargin=2.4em, itemsep=1pt, topsep=2pt]
\item At a level outcome, $\mathbb E\,U=x-(\alpha+\beta)\,c_0\,\sigma$ with $c_0=\sqrt2\,\varphi(0)\approx 0.564$; under Fehr--Schmidt this is $x-\tfrac32 c_0\,\omega\sigma\approx x-0.846\,\omega\sigma$.
\item Under Assumption~\ref{ass:safe}, for a profitable outcome that is behind with margin $\rho$ and shortfall $\Delta$, and Fehr--Schmidt, the expected recorded value of the carry exceeds that of the safe option if and only if
\[
\omega<\omega^{*}_\sigma=\frac{\omega^{*}}{\kappa_\sigma},\qquad \kappa_\sigma=\frac{3}{2\Delta}\int_0^{\Delta}\Phi\Bigl(\frac{y}{\tau}\Bigr)\,dy-\frac12,\qquad \omega^{*}=\frac{\rho}{\Delta}.
\]
Here $\kappa_\sigma\in(\tfrac14,1)$ is decreasing in $\sigma$, with $\kappa_\sigma\to 1$ as $\sigma\to 0$ and $\kappa_\sigma\to\tfrac14$ as $\sigma\to\infty$. So $\omega^{*}_\sigma$ increases with $\sigma$ from $\omega^{*}$ towards $4\,\omega^{*}$.
\item Under choice-level placement the expected signal of every action equals its payoff.
\end{enumerate}
\end{proposition}

\begin{proof}
Let $\epsilon$ and $\epsilon'$ be the two shocks and $Z=\epsilon'-\epsilon\sim\mathcal N(0,\tau^2)$. The perturbed shortfall is $\Delta+Z$, and $U=x+\epsilon-\alpha\,\pos{\Delta+Z}-\beta\,\pos{-\Delta-Z}$. For $y\in\mathbb R$, $\mathbb E\,\pos{y+Z}=\int_{-y/\tau}^{\infty}(y+\tau u)\varphi(u)\,du=y\,\Phi(y/\tau)+\tau\varphi(y/\tau)=\psi(y)$, and $\mathbb E\,\pos{-y-Z}=\psi(y)-y$ because $\pos{w}-\pos{-w}=w$. Hence $\mathbb E\,U=x-\alpha\psi(\Delta)-\beta(\psi(\Delta)-\Delta)$, which is \eqref{eq:si-noise}.

(i) $\psi(0)=\tau\varphi(0)=\sqrt2\,\varphi(0)\,\sigma$, and $\alpha+\beta=\tfrac32\omega$ under Fehr--Schmidt.

(ii) The safe option is a level outcome with payoff $r_0$, and the carry has payoff $x=r_0+\rho$. By \eqref{eq:si-noise} with $(\alpha,\beta)=(\omega,\omega/2)$ the difference of the expected recorded values is
\[
\bigl[x+\tfrac{\omega}{2}\Delta-\tfrac{3\omega}{2}\psi(\Delta)\bigr]-\bigl[r_0-\tfrac{3\omega}{2}\psi(0)\bigr]=\rho-\omega\Delta\,\kappa_\sigma ,
\]
using $\psi'(y)=\Phi(y/\tau)$, so that $\psi(\Delta)-\psi(0)=\int_0^{\Delta}\Phi(y/\tau)\,dy$. For $y>0$, $\Phi(y/\tau)$ lies in $(\tfrac12,1)$, is decreasing in $\tau$, tends to $1$ as $\tau\to 0$ and to $\tfrac12$ as $\tau\to\infty$. So the integral lies in $(\Delta/2,\Delta)$ and $\kappa_\sigma$ has the stated properties.

(iii) The signal of action $j$ is $\pi_j(c)+\epsilon$, and $\mathbb E\,\epsilon=0$.
\end{proof}

Noise in the payoffs lowers the recorded value of level outcomes, the safe option included, by more than it lowers that of an outcome that is already behind, so it raises the weight at which the carry falls below the safe option. In the home game $\omega^{*}_\sigma$ rises from $0.25$ to $0.41$, $0.55$, $0.64$ and $0.70$ at $\sigma=20$, $40$, $60$ and $80$. At $\omega=1$ and $\sigma=40$ the safe option is recorded on average at $66.1$, the fair split at $96.1$ and the carry at $58.0$, against $100$, $130$ and $70$ without noise: the carry's deficit against the safe option narrows from $30$ to $8$.

\begin{proposition}[Control games]\label{prop:controls}
\begin{enumerate}[label=\textup{(\roman*)}, leftmargin=2.4em, itemsep=1pt, topsep=2pt]
\item If the prior is flat, $F_j=F_0$ for all $j$, a choice-level learner with weight $\omega$ and precision $\lambda$ plays, against any partner, as a self-interested learner with precision $(1-\omega)\lambda$.
\item If the two players earn the same in every outcome, a learning-level learner is a self-interested learner and a combined learner is a choice-level learner, for every member of the family \eqref{eq:si-family}.
\end{enumerate}
\end{proposition}

\begin{proof}
(i) Both learners have the same signals, hence the same attractions along any history. The choice probabilities of the first are proportional to $\exp(\lambda[(1-\omega)A_j+\omega F_0])$, and the factor $\exp(\lambda\omega F_0)$ cancels. (ii) $U_{\alpha,\beta}(x,x)=x$, so $U_j(c)=\pi_j(c)$ at every outcome.
\end{proof}

Part (i) applies to both control games of the battery, whose priors are flat, and part (ii) to pure coordination.

Reservation dominance concerns profitable outcomes. A reward-side penalty can also act where it is preserved, by lowering the recorded value of an attempt at cooperation that fails.

\begin{proposition}[A safe action in a $2\times 2$ game]\label{prop:twobytwo}
Consider a symmetric game with two actions: a safe action that pays $r_0$ whatever the partner does, and a risky action that pays $u$ against a partner who takes it too and $l$ otherwise, $l<r_0<u$. Let the signal be $U_{\alpha,\beta}$ and let $\chi$ be the probability that the partner takes the risky action. Reservation dominance is preserved for all $\alpha$ and $\beta$, and the expected signal of the risky action exceeds that of the safe action if and only if
\begin{equation}\label{eq:si-chi}
\chi>\chi^{*}(\alpha,\beta)=\frac{(1+\alpha)(r_0-l)}{(u-l)+(\alpha+\beta)(r_0-l)} .
\end{equation}
$\chi^{*}$ is increasing in $\alpha$ and decreasing in $\beta$; under Fehr--Schmidt it is increasing in $\omega$ if and only if $u-l>\tfrac32(r_0-l)$.
\end{proposition}

\begin{proof}
The only profitable outcome is the one in which both take the risky action, and it is level. Put $d=r_0-l>0$. The risky action is recorded at $u$ against a risky partner and at $l-\alpha d$ against a safe one; the safe action at $r_0-\beta d$ against a risky partner, who then earns $l$, and at $r_0$ against a safe one. The difference of expected signals is $\chi\,[u-r_0+\beta d]-(1-\chi)\,(1+\alpha)\,d$, which is positive exactly when $\chi\,[u-l+(\alpha+\beta)d]>(1+\alpha)d$, using $u-r_0+d=u-l$. This is \eqref{eq:si-chi}. Differentiating, $\partial\chi^{*}/\partial\alpha$ has the sign of $(u-l)+(\beta-1)d\ge u-r_0>0$ and $\partial\chi^{*}/\partial\beta<0$. With $(\alpha,\beta)=(\omega,\omega/2)$, $\chi^{*}=(1+\omega)d/[(u-l)+\tfrac32\omega d]$, whose derivative in $\omega$ has the sign of $(u-l)-\tfrac32 d$.
\end{proof}

In the stag hunt of the battery, $u=5$, $r_0=3$ and $l=0$, so $\chi^{*}=6(1+\omega)/(10+9\omega)$ rises from $3/5$ at $\omega=0$ to $12/19$ at $\omega=1$. Mutual stag is level and keeps its recorded value, and the transformation makes the efficient action slightly harder to reach.

\begin{proposition}[The likelihood and the fairness weight]\label{prop:ident}
Fix a participant's actions $(k_\tau)_{\tau\le N}$ and the partner actions $(c_\tau)_{\tau\le N}$.
\begin{enumerate}[label=\textup{(\roman*)}, leftmargin=2.4em, itemsep=1pt, topsep=2pt]
\item Under learning-level placement the likelihood depends on $\omega$ only through the values $U_j(c_\tau)$ at pairs $(j,\tau)$ with $w_j^\tau>0$ and $\Delta_j(c_\tau)\ne 0$. If $\delta=0$ and every realised outcome $(k_\tau,c_\tau)$ is level, the likelihood does not depend on $\omega$.
\item Under choice-level placement the choice probabilities in round $t$ depend on $\omega$ through $(1-\omega)A_j^{\pi,t}+\omega F_j$, where $A^{\pi,t}$ does not depend on $\omega$; they vary with $\omega$ in every round in which $F_j-A_j^{\pi,t}$ is not constant across actions.
\end{enumerate}
\end{proposition}

\begin{proof}
(i) By \eqref{eq:si-closed} the attractions, and so the likelihood, are functions of the products $w_j^\tau U_j(c_\tau)$, and $U_j(c_\tau)=\pi_j(c_\tau)$ does not involve $\omega$ when $\Delta_j(c_\tau)=0$. If $\delta=0$ only the played actions have positive weight. (ii) The attractions are computed from payoffs. The derivative of the score with respect to $\omega$ is $F_j-A_j^{\pi,t}$, and choice probabilities are unchanged only by a shift common to all actions.
\end{proof}

A participant who settles on the fair split generates level outcomes, which is where a learning-level weight leaves the least trace; a choice-level weight is expressed in every round. This is the asymmetry in recovery reported in Methods.

\section{Simulations of the home game}\label{sec:si-home}

\subsection{Design}
Two learners of types $(\delta_1,\omega_1)$ and $(\delta_2,\omega_2)$ play the home game for 100 rounds under the same placement, with $\phi=0.9$, $\lambda=0.1$ and attractions starting at zero. Each of the $121^{2}$ ordered pairings on the grid $\{0,0.1,\dots,1\}^{2}$ is simulated 50 times. The grids are symmetrised by averaging each pairing with its mirror image; before symmetrising, the two halves correlate at 0.92, 0.89 and 0.92 for choice-level, learning-level and combined placement. The self-interested rate of 0.638 is the mean of the same grid run with the preference switched off.

\subsection{What the grids show}
The best type under choice-level placement has $\delta=0.6$ and $\omega=0.3$ and coordinates in 0.830 of rounds averaged over all partners. Under learning-level placement the best type has no preference at all ($\delta=0.7$, $\omega=0$, 0.747), and at every $\delta$ the type with $\omega=0$ does better than any type with a positive weight (\cref{fig:si-heat}e). Learning-level placement beats choice-level in 18\% of pairings. These are pairings of high $\delta$, where both placements already do well and where the transform, by removing the unequal equilibria (\cref{prop:recorded-eq}), concentrates play on the fair split (\cref{fig:si-mechanism}c). Choice-level placement beats the self-interested learner in 69\% of pairings and learning-level placement falls below it in 83\%.

The loss under learning-level placement is not a uniform decline. In a pairing with low $\delta$ and $\omega$ above the threshold, a run either finds a successful profile early and stays there, or records the unequal successes it meets below the safe option and stops providing (\cref{fig:si-mechanism}a). Re-estimating the pairing $\delta=0.2$, $\omega=0.6$ on 1,000 fresh seeds gives 0.959 (95\% interval 0.954 to 0.964) for choice-level and 0.282 (0.254 to 0.310) for learning-level, the latter made of 28.1\% of runs above 0.9 and 71.8\% below 0.1; an independent set of 1,000 runs gave 0.961 and 0.310. This is the lock-in of \cref{thm:lockin}: the fair split can hold play at every $\omega$, while past $\omega^{*}$ every failing profile with contributions of 40 or less can as well (\cref{prop:lock-learning}).

\subsection{Robustness}
\Cref{tab:si-homerobust} collects the checks. The gap is the same over the last 20, 33 or 50 rounds, and the cell-by-cell correlation between windows exceeds 0.99. It is present in the first third of play. It widens from 0.20 to 0.31 when twenty agents drawn from the grid are rematched at random each round, since a population offers fewer chances to settle on the fair split with one partner. It survives adding 200 to every payoff and to the prior, and raising every initial attraction by the same amount leaves every number unchanged, as it must, since selection responds only to differences between valuations. Because the blend of \cref{eq:choiceblend} adds the prior to valuations in payoff units, the choice-level result could depend on how large the prior is beside the payoffs; two further checks address this. In the first, every learner chooses on standardised valuations, the prior standardised too where it enters, and the sharpness is recalibrated, without reference to any preference, so that learners without one coordinate about as often as before ($\lambda=2$; 0.62 against 0.63). The gap widens, to 0.38 on these pairings and 0.36 (95\% interval 0.34 to 0.38) over five seeds per pairing. Keeping $\lambda=0.1$ on standardised values instead leaves them too close together for selection to discriminate, and choice-level coordination falls to 0.42, the rate of random play (0.417), so that version is uninformative. In the second, every payoff is multiplied by $k$ while the prior stays fixed and $\lambda$ is divided by $k$. Learning-level placement is exactly unchanged, since the inequality penalty scales with the payoffs, but the prior's pull at choice weakens as $k$ grows: the gap is 0.37 at $k=\tfrac12$, 0.13 at $k=2$ and indistinguishable from zero at $k=10$. The loss under learning-level placement is therefore independent of payoff scale, while the gain under choice-level placement requires a prior that is not negligible beside the payoffs. The gap holds for guilt weights from 0.37 to 0.62 of the envy weight (0.174 to 0.168 on the diagonal of the grid) and for the ERC and Charness--Rabin forms (\cref{sec:si-forms}).

\begin{table}[H]
\centering
\caption{\textbf{Robustness of the home-game result.} Coordination under each placement and the gap between choice-level and learning-level. The first three blocks use the full grid; the remaining rows use 500 pairings sampled from $[0,1]^{4}$ and reused across the values of the parameter that is varied. In the $z$-scored row every learner chooses on standardised valuations at $\lambda=2$; in the rows with $k$ every payoff is multiplied by $k$, the prior is held fixed and $\lambda$ is divided by $k$.}
\label{tab:si-homerobust}
\smallskip
\small
\sitab{\begin{tabular}{lrrrr}
\toprule
Check & Choice & Learning & Combined & Gap \\
\midrule
Last 20 rounds & 0.725 & 0.528 & 0.713 & 0.197 \\
Last 33 rounds (reported) & 0.724 & 0.525 & 0.712 & 0.198 \\
Last 50 rounds & 0.720 & 0.519 & 0.708 & 0.201 \\
\midrule
Rounds 1--33 & 0.598 & 0.387 & 0.584 & 0.211 \\
Rounds 34--66 & 0.702 & 0.493 & 0.690 & 0.210 \\
Rounds 67--100 & 0.723 & 0.525 & 0.711 & 0.198 \\
\midrule
Population of 20, rematched every round & 0.710 & 0.401 & 0.702 & 0.309 \\
\midrule
500 sampled pairings, default & 0.743 & 0.500 & 0.723 & 0.243 \\
\quad every payoff and the prior raised by 200 & 0.707 & 0.428 & 0.676 & 0.279 \\
\quad all initial attractions raised equally & 0.743 & 0.500 & 0.723 & 0.243 \\
\quad valuations $z$-scored at selection, $\lambda=2$ & 0.841 & 0.457 & 0.823 & 0.383 \\
\quad payoffs $\times\tfrac12$, prior fixed & 0.867 & 0.500 & 0.863 & 0.367 \\
\quad payoffs $\times 2$, prior fixed & 0.625 & 0.500 & 0.592 & 0.125 \\
\quad payoffs $\times 10$, prior fixed & 0.493 & 0.500 & 0.442 & $-$0.007 \\
\midrule
\quad $\phi=0.5$ & 0.722 & 0.522 & -- & 0.200 \\
\quad $\phi=0.758$ & 0.731 & 0.524 & -- & 0.208 \\
\quad $\phi=0.887$ & 0.742 & 0.494 & -- & 0.248 \\
\quad $\phi=0.99$ & 0.551 & 0.321 & -- & 0.231 \\
\quad $\lambda=0.02$ & 0.431 & 0.372 & -- & 0.059 \\
\quad $\lambda=0.079$ & 0.644 & 0.506 & -- & 0.138 \\
\quad $\lambda=0.153$ & 0.852 & 0.504 & -- & 0.348 \\
\quad $\lambda=0.3$ & 0.915 & 0.454 & -- & 0.461 \\
\bottomrule
\end{tabular}
}
\end{table}

\subsection{The single decision and lock-in}\label{sec:si-decision}
\Cref{thm:tie,thm:sign} concern one learner choosing between the safe option and an action that pays more but leaves it behind a partner who does not change. They were checked on seven learning rules: experience-weighted attraction at $\delta=1$, 0.5 and 0, $Q$-learning, Roth--Erev reinforcement, a policy-gradient learner and logit best response. Each was run on twelve configurations (shortfalls of 20 to 80, thresholds $\rho/\Delta$ of 0.25, 0.5 and 0.75) with 50,000 runs per configuration. At $\omega=\rho/\Delta$ the probability of the action over the last 33 rounds lies between 0.493 and 0.505 for every rule and configuration; it is above one half at $\omega=\rho/\Delta-0.1$ and below at $+0.1$ without exception (\cref{fig:si-mechanism}d).

The sign of the preference for the action is therefore fixed by $\omega^{*}$ alone, but how fast a learner that already takes the action abandons it is not. \Cref{tab:si-hysteresis} compares a learner that starts from equal attractions with one that starts with the action established. With $\delta=1$ the two coincide. With $\delta<1$ the established learner keeps the action well past $\omega^{*}$, up to the bound $(110-100\,\delta)/40$ of \cref{prop:lock-learning}, because an action that is not chosen is updated with only a fraction $\delta$ of its payoff. This is why $\omega^{*}$ marks where cooperation starts to be lost and not where it is extinguished in pairs that have already coordinated.

\begin{table}[H]
\centering
\caption{\textbf{Probability of the disadvantaged action over the last 33 of 100 rounds}, for a learning-level learner facing a fixed partner, with payoff 110 for the action, 150 for the partner and 100 for the safe option ($\omega^{*}=0.25$). Fresh, equal initial attractions; established, the attractions of a learner that had been taking the action before the preference was introduced (110 for the action and $100\,\delta$ for the safe option). The lock-in bound is the weight below which the action remains a rest point of best-response play. 50,000 runs per entry.}
\label{tab:si-hysteresis}
\smallskip
\small
\sitab{\begin{tabular}{cclrrrrrrr}
\toprule
$\delta$ & Lock-in bound & Start & $\omega=0$ & $\omega=0.15$ & $\omega=0.25$ & $\omega=0.35$ & $\omega=0.5$ & $\omega=0.75$ & $\omega=1$ \\
\midrule
1 & 0.25 & fresh & 0.731 & 0.599 & 0.500 & 0.401 & 0.270 & 0.120 & 0.047 \\
 &  & established & 0.731 & 0.599 & 0.500 & 0.402 & 0.269 & 0.119 & 0.047 \\
0.5 & 1.50 & fresh & 0.686 & 0.578 & 0.502 & 0.415 & 0.270 & 0.043 & 0.002 \\
 &  & established & 0.997 & 0.995 & 0.993 & 0.988 & 0.969 & 0.599 & 0.021 \\
0.2 & 2.25 & fresh & 0.560 & 0.524 & 0.502 & 0.473 & 0.427 & 0.344 & 0.233 \\
 &  & established & 1.000 & 1.000 & 1.000 & 0.999 & 0.999 & 0.997 & 0.991 \\
0 & 2.75 & fresh & 0.531 & 0.511 & 0.502 & 0.483 & 0.460 & 0.411 & 0.354 \\
 &  & established & 1.000 & 1.000 & 1.000 & 1.000 & 1.000 & 1.000 & 0.999 \\
\bottomrule
\end{tabular}
}
\end{table}

\subsection{Thresholds, the fair split and noise}\label{sec:si-thresholds}
In the game reduced to contributions of 40 and 80, lowering the payoff of a failed round from 100 to 80 moves the predicted threshold from 0.25 to 0.75. The weight at which learning-level coordination falls to one half is 0.43, 0.54, 0.66, 0.79 and 0.91 against predictions of 0.25, 0.375, 0.5, 0.625 and 0.75: a line of slope 0.96 and intercept 0.18 ($R^{2}=0.9997$; \cref{fig:si-thresholds}a,b).

The fair split protects learning-level agents because both players earn the same there and the transform leaves it untouched (\cref{prop:harbour}). The reduced game, which has no contribution of 60, shows how much it matters: learning-level coordination there falls from 0.86 at $\omega=0$ to 0.24 at $\omega=1$, against 0.64 to 0.47 in the full game, while choice-level coordination in the reduced game stays between 0.86 and 0.93. Varying the value of the public good in the reduced game from 82 to 130 changes the margin $h$ of a success at 80 over the safe option from 2 to 50 and the predicted threshold to $h/40$. The collapse follows: the margin at which coordination falls to one half rises by 37.4 per unit of $\omega$ against a predicted 40, with a mean offset of 0.18 in $\omega$ (\cref{fig:si-thresholds}c).

Independent Gaussian noise on each player's payoff lowers the recorded value of every outcome at which the two would otherwise earn the same by $0.846\,\omega\sigma$ (\cref{prop:noise}). The safe option is such an outcome and the disadvantaged action is not, so noise moves the threshold up. At $\omega=1$, learning-level coordination rises from 0.48 without noise to 0.57 at $\sigma=60$ and falls back to 0.50 at $\sigma=80$, where noise as large as the payoff range begins to destroy the signal; choice-level coordination is unchanged at every $\sigma$ (\cref{fig:si-thresholds}d).

\subsection{Identifiability of the fairness weight}
Because a learning-level learner that has settled on the fair split records the same values at every $\omega$ (\cref{prop:ident}), its weight leaves little trace in its choices. In 200 simulated agents per placement, the fairness weight is recovered with a correlation of 0.92 under choice-level placement and 0.34 under learning-level placement when it is the only free parameter, and 0.78 against 0.31 when $\delta$ is estimated jointly.

\section{Game battery}\label{sec:si-battery}

\subsection{Games}
The three public-goods games share the contributions $\{0,20,\dots,100\}$, an endowment of 100, a value of 90 and a threshold of 120. With $c_i$ the contribution of the player whose payoff is given and $c_j$ the partner's,
\begin{align*}
\text{threshold (home):}\quad & \pi_i = 190-c_i \ \text{ if } c_i+c_j\ge120,\ \text{ otherwise } 100,\\
\text{threshold (loss):}\quad & \pi_i = 190-c_i \ \text{ if } c_i+c_j\ge120,\ \text{ otherwise } 100-c_i,\\
\text{linear:}\quad & \pi_i = 100-0.4\,c_i+0.6\,c_j .
\end{align*}
The five two-action games are given by the row player's payoffs, with the second action the cooperative one in the first three:
\begin{gather*}
\text{stag hunt}\ \begin{pmatrix} 3 & 3\\ 0 & 5\end{pmatrix},\quad
\text{prisoner's dilemma}\ \begin{pmatrix} 1 & 5\\ 0 & 3\end{pmatrix},\quad
\text{chicken}\ \begin{pmatrix} 6 & 2\\ 7 & 0\end{pmatrix},\\
\text{pure coordination}\ \begin{pmatrix} 5 & 0\\ 0 & 5\end{pmatrix},\quad
\text{Battle of the Sexes}\ \begin{pmatrix} 5 & 0\\ 0 & 2.5\end{pmatrix}\ \text{and}\ \begin{pmatrix} 2.5 & 0\\ 0 & 5\end{pmatrix}.
\end{gather*}
\Cref{tab:si-games} gives the prior, the measure of coordination and the choice precision for each. The prior peaks at the outcome that the Nash bargaining solution selects \cite{nash1950}; in the home game this is the fair split, which maximises the product of the two players' gains over the safe option. In the two controls no single action is fair, the prior is flat, and choice-level placement reduces to a self-interested learner with precision $\lambda(1-\omega)$.

\begin{table}[H]
\centering
\caption{\textbf{Specification of the battery.} Coordination is scored over the last 33 of 100 rounds.}
\label{tab:si-games}
\smallskip
\small
\begin{tabular}{llll}
\toprule
Game & Prior $F$ & Coordination & $\lambda$ \\
\midrule
Threshold (home) & $(100,110,120,130,120,110)$ & $c_i+c_j\ge120$ & 0.10 \\
Threshold, loss frame & $(100,110,120,130,120,110)$ & $c_i+c_j\ge120$ & 0.10 \\
Linear public good & $(100,112,124,136,148,160)$ & $(c_i+c_j)/200$ & 0.10 \\
Stag hunt & $(3,5)$ & both choose stag & 1.60 \\
Prisoner's dilemma & $(1,3)$ & both cooperate & 1.60 \\
Chicken & $(6,0)$ & not both straight & 1.14 \\
Pure coordination & $(1,1)$ & actions match & 1.60 \\
Battle of the Sexes & $(1,1)$ & actions match & 1.60 \\
\bottomrule
\end{tabular}
\end{table}

\subsection{Results}
In each of the six games with a fair cooperative outcome, choice-level placement is above the self-interested learner and learning-level placement below it, and both differences have bootstrap intervals that exclude zero (\cref{tab:si-battery}). The gap is positive in more than 96\% of pairings in five of the six and in 81\% in the home game. Summed over the six, 81\% of the gap is the gain from choice-level placement; the loss from learning-level placement is largest in proportion in the prisoner's dilemma, where it removes 71\% of what little cooperation the self-interested learner achieves. The combined model follows choice-level except in the prisoner's dilemma, where it does best of the four (0.410).

In pure coordination no outcome is unequal, learning-level placement is identical to the self-interested learner, and the flat prior only dilutes choice. In the Battle of the Sexes both placements lower coordination. Chicken is scored by the avoidance of mutual aggression, which three of its four outcomes satisfy, and its baseline is high for that reason.

The stag hunt has only symmetric equilibria and yet the largest gap. The inequality that matters there lies off the equilibrium path: an agent that tries stag against hare earns 0 while its partner earns 3, a learning-level agent records that attempt at $-3\,\omega$, and hare returns 3 whatever the partner does. \Cref{prop:twobytwo} gives the resulting belief threshold.

The largest gap in a game depends on which pairing is singled out, so the pairing with the largest gap on each grid was re-estimated on 1,000 fresh seeds (\cref{tab:si-extreme}). The re-estimated gaps are smaller by up to 0.14, as selection on a noisy maximum implies, and remain between 0.68 and 0.92.

\begin{table}[H]
\centering
\caption{\textbf{The pairing with the largest gap in each game}, with both agents of the type shown, re-estimated on 1,000 fresh seeds with 95\% bootstrap intervals.}
\label{tab:si-extreme}
\smallskip
\small
\sitab{\begin{tabular}{lccrccr}
\toprule
Game & $\delta$ & $\omega$ & Gap on the grid & Choice-level & Learning-level & Gap, fresh seeds \\
\midrule
Threshold (home) & 0.1 & 0.6 & 0.741 & 0.961 [0.954, 0.967] & 0.276 [0.248, 0.305] & 0.685 \\
Threshold, loss frame & 0.4 & 0.4 & 0.862 & 0.968 [0.962, 0.974] & 0.215 [0.190, 0.240] & 0.754 \\
Linear public good & 0.8 & 1 & 0.909 & 0.915 [0.914, 0.916] & 0.004 [0.004, 0.004] & 0.911 \\
Stag hunt & 0.3 & 0.3 & 0.875 & 0.987 [0.982, 0.991] & 0.255 [0.229, 0.282] & 0.731 \\
Prisoner's dilemma & 0.6 & 1 & 0.935 & 0.921 [0.918, 0.924] & 0.000 [0.000, 0.000] & 0.921 \\
Chicken & 1 & 1 & 0.919 & 1.000 [1.000, 1.000] & 0.080 [0.077, 0.084] & 0.920 \\
\bottomrule
\end{tabular}
}
\end{table}

\subsection{Robustness, potentialness and group size}
Across four values of $\phi$ and three of $\lambda$ the smallest gap in each of the six games is 0.09 (home), 0.32, 0.39, 0.48, 0.34 and 0.22; in pure coordination it is negative at all twelve settings, and in the Battle of the Sexes it lies between $-0.04$ and $+0.01$ (\cref{fig:si-groups}d). Extending play to 200 and 400 rounds leaves the gap unchanged in four games and narrows it slightly in the home game (0.17, 0.16, 0.15) and in chicken (0.31, 0.28, 0.25). These sweeps use the diagonal of the grid, on which the gap has the same sign as on the full grid in all eight games. The vectorised engine used for the battery agrees with an independent scalar implementation to within simulation error (0.875 against 0.879 on one pairing).

Potentialness is 0.65 for the home game and 1.00 for the other seven (\cref{tab:si-battery}); with so little variation it cannot explain the size of the gap, with which it correlates at 0.57 over the six main games and 0.09 over all eight.

\Cref{tab:si-nplayer} gives the group results behind \cref{fig:si-groups}. In the threshold game with $n$ players the Fehr--Schmidt terms are averaged over the other $n-1$, and the threshold at which a profitable outcome is recorded below the safe option is given by \cref{prop:nplayer}. Coordination falls with group size under every placement, by a factor of 2.5 for choice-level and of 16 for learning-level between 2 and 12 players in the threshold game.

\begin{table}[H]
\centering
\caption{\textbf{Coordination by group size.} Groups of a single type, averaged over the grid of types.}
\label{tab:si-nplayer}
\smallskip
\footnotesize
\sitab{\begin{tabular}{lcrrrrr}
\toprule
Game & $n$ & Self-int. & Choice & Learning & Combined & Gap \\
\midrule
Threshold & 2 & 0.607 & 0.736 & 0.551 & 0.729 & 0.184 \\
 & 3 & 0.382 & 0.613 & 0.280 & 0.597 & 0.332 \\
 & 4 & 0.276 & 0.530 & 0.163 & 0.510 & 0.367 \\
 & 6 & 0.140 & 0.429 & 0.085 & 0.404 & 0.344 \\
 & 8 & 0.094 & 0.372 & 0.057 & 0.346 & 0.315 \\
 & 12 & 0.065 & 0.299 & 0.035 & 0.274 & 0.264 \\
\midrule
Linear & 2 & 0.162 & 0.690 & 0.117 & 0.673 & 0.572 \\
 & 3 & 0.114 & 0.583 & 0.071 & 0.562 & 0.511 \\
 & 4 & 0.104 & 0.543 & 0.064 & 0.523 & 0.479 \\
 & 6 & 0.098 & 0.513 & 0.062 & 0.494 & 0.451 \\
 & 8 & 0.100 & 0.501 & 0.063 & 0.484 & 0.438 \\
 & 12 & 0.101 & 0.491 & 0.065 & 0.476 & 0.426 \\
\midrule
Weakest-link stag hunt & 2 & 0.225 & 0.859 & 0.210 & 0.855 & 0.649 \\
 & 3 & 0.033 & 0.711 & 0.038 & 0.708 & 0.673 \\
 & 4 & 0.012 & 0.632 & 0.012 & 0.632 & 0.619 \\
 & 6 & 0.008 & 0.550 & 0.004 & 0.546 & 0.546 \\
 & 8 & 0.008 & 0.515 & 0.004 & 0.503 & 0.510 \\
 & 12 & 0.009 & 0.485 & 0.004 & 0.465 & 0.481 \\
\bottomrule
\end{tabular}
}
\end{table}

\subsection{Form and position}\label{sec:si-forms}
The two natural placements differ in form as well as position: a fixed fair-share target at choice, a reactive inequality penalty in the reward. \Cref{tab:si-forms} holds the form fixed and moves it. Each of the three inequality-averse forms is placed in the reward, where its threshold follows from \cref{cor:forms}, and at selection in two ways: blended with the attractions as $(1-\omega)A_j+\omega U_j$, and added as a penalty $A_j+(U_j-\pi_j)$, with $U_j$ computed against the partner's last contribution. On the diagonal of the home-game grid the self-interested learner coordinates in 0.634 of rounds and the fair-share prior at choice in 0.737.

\begin{table}[H]
\centering
\caption{\textbf{The same form in different positions.} Columns 3 to 7, attraction learners on the diagonal of the home-game grid (121 types, 50 simulations): coordination with the form in the reward, blended into selection and added to selection as a penalty, with differences and their 95\% bootstrap intervals. Columns 8 to 10, the transformer at $\omega=0.6$ against a partner fixed at 40 (three seeds): the form at selection with the term active and removed at test, and in the reward.}
\label{tab:si-forms}
\smallskip
\footnotesize
\sitab{\begin{tabular}{lcrrcrcrrr}
\toprule
Form & $\omega^{*}$ & Reward & Blend & Blend $-$ reward & Penalty & Penalty $-$ reward & Active & Removed & Reward \\
\midrule
Fehr--Schmidt & $1/4$ & 0.567 & 0.698 & 0.131 [0.120, 0.142] & 0.521 & $-$0.046 [$-$0.059, $-$0.033] & 0.556 & 0.991 & 0.004 \\
ERC & $1/2$ & 0.594 & 0.697 & 0.103 [0.091, 0.114] & 0.534 & $-$0.060 [$-$0.073, $-$0.047] & 0.745 & 0.992 & 0.009 \\
Charness--Rabin & $5/12$ & 0.575 & 0.687 & 0.112 [0.100, 0.123] & 0.535 & $-$0.040 [$-$0.053, $-$0.026] & 0.710 & 0.992 & 0.005 \\
\bottomrule
\end{tabular}
}
\end{table}

Blended into selection, every form sustains more coordination than the same form in the reward; as an undiluted penalty at selection, every form sustains less. The blend's advantage is not constant in $\omega$: it is positive at every weight up to 0.8 and negative at $\omega=1$ for all three forms, where the blend leaves no weight on what has been learned. \Cref{tab:si-bydelta} separates the contributions at $\omega=0.5$. The blend carries, besides the inequality term, the payoff each action would have earned against the partner's last contribution, a best-response term. Blending that payoff alone, with no inequality term, accounts for most of the blend's advantage at low $\delta$, and adding the inequality term to it lowers coordination there. The penalty, which carries the inequality term alone, is below reward placement at low $\delta$ and level with it from $\delta=0.5$. At $\delta=1$ the penalty at selection and the reward placement coincide (0.535 and 0.539), as \cref{prop:delta-one} implies: with full counterfactual updating a penalty in the reward acts as a penalty on the score. Reservation dominance guarantees that what is learned is not distorted. It does not guarantee that a term at selection leaves the learner free to act on it.

\begin{table}[H]
\centering
\caption{\textbf{Position by counterfactual weight.} Fehr--Schmidt form at $\omega=0.5$ on the diagonal of the home-game grid, 400 simulations in eight seeds; differences are given with their standard error across seeds. Best resp., the blend without the inequality term.}
\label{tab:si-bydelta}
\smallskip
\footnotesize
\sitab{\begin{tabular}{crrrrrccc}
\toprule
$\delta$ & Self-int. & Reward & Penalty & Blend & Best resp. & Penalty $-$ reward & Blend $-$ reward & Blend $-$ best resp. \\
\midrule
0 & 0.444 & 0.316 & 0.158 & 0.710 & 0.852 & $-$0.158 (0.017) & 0.394 (0.020) & $-$0.142 (0.014) \\
0.2 & 0.476 & 0.317 & 0.194 & 0.844 & 0.941 & $-$0.123 (0.026) & 0.527 (0.035) & $-$0.097 (0.010) \\
0.5 & 0.715 & 0.509 & 0.511 & 0.955 & 0.882 & 0.002 (0.024) & 0.446 (0.024) & 0.072 (0.009) \\
0.8 & 0.827 & 0.926 & 0.927 & 0.770 & 0.662 & 0.001 (0.005) & $-$0.156 (0.003) & 0.108 (0.005) \\
1 & 0.525 & 0.539 & 0.535 & 0.498 & 0.480 & $-$0.004 (0.003) & $-$0.041 (0.004) & 0.018 (0.002) \\
\bottomrule
\end{tabular}
}
\end{table}

\section{Transformer}\label{sec:si-transformer}

\subsection{Network, corpus and training}
The network is a decoder-only transformer with four layers, four heads and width 128 (847,872 parameters), a vocabulary of 25 tokens and a context of 401 positions. A round is written as four tokens: own contribution, own payoff, partner's contribution, partner's payoff, the payoffs taking the six values 90, 100, 110, 130, 150 and 170.

The corpus holds 5,400 hundred-round games between attraction learners with no fairness term and counterfactual weights drawn uniformly from $[0,1]$, each game written from both seats. Coordination over the last 33 rounds exceeds 0.9 in 53\% of these games and is below 0.1 in 25\%. Contributions of 0 to 100 make up 0.09, 0.14, 0.23, 0.32, 0.17 and 0.05 of all moves, so those at or above the fair share are 0.54 of the total. After 3,000 steps of next-token training the validation loss is 0.31 and the network predicts the next contribution correctly in 0.77 of cases, 0.49 over the first 20 rounds and 0.88 over the last 33, against a chance rate of $1/6$.

The networks that play are trained from scratch by policy gradient on their realised payoff together with the next-token objective, as described in Methods. With no fairness term and a learning partner, such a network reaches coordination of 0.77 to 0.86 and a mean contribution close to 60, the fair split.

\subsection{Strength of the preference}
\Cref{tab:si-sweep} gives the sweep behind \cref{fig:transformer}c. The learning-level network's coordination crosses one half at 0.230, 0.233, 0.232, 0.226 and 0.231 in the five seeds (mean 0.230, s.d.\ 0.002). At $\omega=0.25$ itself it coordinates in 0.24 of rounds. A crossing just below the predicted value is what the tie at the threshold implies: against a partner fixed at 40, five of the six contributions are recorded at 100 when $\omega=\omega^{*}$, and a learner indifferent among them takes the one that provides the good at most a fifth of the time (\cref{cor:tie}). Past the threshold the mean contribution of the learning-level network falls from 78 to 32.

\begin{table}[H]
\centering
\caption{\textbf{Coordination of the transformer against a partner fixed at 40}, mean (s.d.) over five seeds. Columns 2 to 5, the fair-share prior at selection (choice-level) and the Fehr--Schmidt transform in the reward (learning-level), with the mean contribution under each in the same order. Columns 6 and 7, the Fehr--Schmidt term at selection, active and removed at test.}
\label{tab:si-sweep}
\smallskip
\footnotesize
\sitab{\begin{tabular}{ccccccc}
\toprule
$\omega$ & Choice-level & Learning-level & Contribution & Contribution & Active & Removed \\
\midrule
0 & 0.991 (0.003) & 0.991 (0.003) & 79.6 & 79.6 & 0.993 (0.002) & 0.993 (0.002) \\
0.1 & 0.987 (0.003) & 0.985 (0.006) & 79.3 & 79.2 & 0.990 (0.003) & 0.993 (0.002) \\
0.15 & 0.981 (0.003) & 0.967 (0.017) & 79.1 & 78.2 & 0.985 (0.004) & 0.993 (0.002) \\
0.2 & 0.974 (0.005) & 0.901 (0.048) & 78.9 & 75.1 & 0.981 (0.004) & 0.993 (0.002) \\
0.25 & 0.964 (0.008) & 0.242 (0.029) & 78.5 & 42.8 & 0.971 (0.003) & 0.993 (0.002) \\
0.3 & 0.951 (0.006) & 0.010 (0.005) & 78.0 & 32.1 & 0.958 (0.003) & 0.993 (0.002) \\
0.4 & 0.911 (0.009) & 0.004 (0.003) & 76.6 & 31.9 & 0.910 (0.009) & 0.993 (0.002) \\
0.5 & 0.843 (0.017) & 0.003 (0.002) & 74.3 & 31.7 & 0.793 (0.019) & 0.993 (0.003) \\
0.6 & 0.743 (0.016) & 0.003 (0.002) & 71.1 & 31.7 & 0.552 (0.020) & 0.992 (0.002) \\
0.8 & 0.460 (0.018) & 0.003 (0.002) & 63.3 & 31.7 & 0.121 (0.002) & 0.985 (0.003) \\
1 & 0.248 (0.012) & 0.002 (0.002) & 58.5 & 31.6 & 0.015 (0.000) & 0.353 (0.047) \\
\bottomrule
\end{tabular}
}
\end{table}

\subsection{Partner, form and pairing}
The collapse requires that the network be left behind (\cref{fig:transformer}a). Against a partner fixed at 60 or 80 no outcome does so, and learning-level placement coordinates in 0.994 and 0.996 of rounds, above choice-level (0.925 and 0.954), whose prior pulls contributions towards 60 when more is not needed. Against a partner fixed at 20 the network would have to contribute 100 for a payoff of 90, below the safe option, and neither placement does.

The three forms behave alike (\cref{tab:si-forms}). At selection each lowers coordination while it is active and each recovers to 0.99 when it is removed; in the reward each collapses to below 0.01. The Fehr--Schmidt term at selection recovers on removal at every weight up to 0.8 and fails only at $\omega=1$ (0.35), where the policy beneath the term never forms (\cref{tab:si-sweep}). Training compensates for the term at selection: the gap between the network's own logits for contributing 80 and 60 is 33.5 when it is trained with the term and 13.6 without. A fair-share bonus in the reward, which keeps every profitable action above the safe option, leaves coordination at 0.971.

The seed-banded runs are short, and at their budget the choice-level network still coordinates in only 0.74 of rounds at $\omega=0.6$. In the longer single-seed runs it reaches full provision within 500 steps and the learning-level network zero, and neither changes when training is extended from 1,500 to 3,000 steps (\cref{fig:si-trcontrols}c). In the game reduced to contributions of 40 and 80, where no fair split exists, choice-level coordination rises with $\omega$ from 0.72 to 0.85 and learning-level coordination falls from 0.72 to 0.27 (\cref{fig:si-trcontrols}d).

Against a pool of attraction learners with no fairness term the placements do not differ (\cref{fig:si-trcontrols}a): 0.679 for choice-level and 0.657 for learning-level over five seeds (paired $t=0.6$). This is what the mechanism predicts if play with neutral partners settles on the fair split, as it does for a network with no preference, since the transform has nothing to act on there. When the pool shares the network's placement the gap is 0.101 (0.826 against 0.725, $t=8.9$). No network without a preference was trained against these pools, so the comparison is between placements and not against a self-interested baseline.

\subsection{Network size}
\Cref{tab:si-scale} repeats the sweep at four sizes. The crossing is 0.22 to 0.23 for the three larger networks. The smallest coordinates in only 0.80 of rounds with no preference at all and crosses at 0.13; a network that has not learned to provide reliably has less to lose before it falls below one half.

\begin{table}[H]
\centering
\caption{\textbf{Network size.} Coordination against a partner fixed at 40, mean of two seeds, at $\omega=0$, for learning-level placement at $\omega=0.25$ and for both placements at $\omega=0.6$; and the weight at which learning-level coordination crosses one half. Parameter counts include the policy head (774 parameters).}
\label{tab:si-scale}
\smallskip
\footnotesize
\sitab{\begin{tabular}{cccrrrrrcr}
\toprule
Layers & Heads & Width & Parameters & $\omega=0$ & Learning, $0.25$ & Choice, $0.6$ & Learning, $0.6$ & Crossing by seed & Mean \\
\midrule
2 & 2 & 64 & 127{,}750 & 0.797 & 0.175 & 0.499 & 0.020 & 0.101, 0.160 & 0.131 \\
2 & 4 & 128 & 452{,}102 & 0.979 & 0.243 & 0.692 & 0.005 & 0.202, 0.238 & 0.220 \\
4 & 4 & 128 & 848{,}646 & 0.991 & 0.254 & 0.726 & 0.002 & 0.230, 0.233 & 0.232 \\
8 & 8 & 256 & 6{,}429{,}190 & 1.000 & 0.245 & 0.910 & 0.000 & 0.233, 0.233 & 0.233 \\
\bottomrule
\end{tabular}
}
\end{table}

\subsection{Probes, patching and reversal}
Linear probes recover each agent's counterfactual weight from the residual stream of the self-supervised network with an $R^{2}$ that rises from 0.06 at the embedding to 0.79 after the last block and falls to 0.60 after the final layer norm; the partner's weight is recovered as well as the agent's own (0.77 after the last block). Three summary statistics of the agent's play, the mean and spread of its contributions and its success rate, give 0.49 (\cref{fig:si-trinternals}a). The probes are correlational and were not paired with a control task.

Where the damage sits depends on the weight of the next-token objective (\cref{fig:si-trinternals}b). At the default weight of 0.5 the trunks of the faithful and the corrupted network remain almost parallel (cosine 0.99 over four seeds); exchanging the policy head changes coordination by 0.97 and exchanging the trunk by 0.02, and patching the faithful residual stream into the corrupted network does nothing. With no next-token term the trunks are anti-aligned (cosine $-0.44$), the trunk carries the whole effect, and the patch restores coordination from 0.00 to 0.985 when half of the faithful activation is mixed in and to 0.996 when all of it is, against 0.037 for a random vector of the same norm; the reverse patch breaks the faithful network (0.001; \cref{fig:si-trinternals}c and \cref{fig:transformer}b). At a weight of 0.9 the pattern is that of 0.5.

Retraining on the true payoff reverses the corruption in both regimes, to 0.998 and 0.999 over three seeds (\cref{fig:si-trinternals}d and \cref{fig:transformer}b). Where the head carries the damage, recovery is as fast as training a fresh network (30 against 29 steps to reach one half in the seed shown). Where the trunk has to be rebuilt it is slower: 44 steps on average over three seeds, against 7 for a fresh network.

\section{Human experiment}\label{sec:si-human}

\subsection{Sample and procedure}
Forty-two people took part in two sessions at the Laboratoire d'\'Economie Exp\'erimentale de Paris, twenty on 6 May 2026 and twenty-two on 15 May 2026 (\cref{tab:si-labdesc}). One further person who arrived for the second session was paid the show-up fee and did not take part, since play in pairs needs an even number of participants. Recruitment was through ORSEE \cite{greiner2015subject}. The sample was 27 women and 15 men aged 19 to 71 (median 34; one participant did not give an age), and ten had taken a course in game theory. All materials were in French and are reproduced in \cref{app:materials}.

Each session ran three tasks in a fixed order. The first was the threshold game: two unpaid practice rounds against a computer that contributed at random, then 100 rounds with partners rematched at random every round and a limit of thirty seconds per decision. Play was by direct response and not by the strategy method \cite{fischbacher2001conditional}, since the object of study is learning from realised outcomes. One decision in 4,200 timed out. The second task was a beauty contest with target two-thirds of the mean \cite{nagel1995} and the third a dictator game over twenty tokens in which every participant allocated \cite{engel2011dictator}. Participants received a show-up payment of eight euros, their earnings from three randomly drawn rounds of the threshold game, a prize of five euros for the winner of the beauty contest and their dictator-game earnings. Payments totalled 523.50 euros, including the show-up fee of the person who did not take part.

\begin{table}[H]
\centering
\caption{\textbf{The two sessions.}}
\label{tab:si-labdesc}
\smallskip
\small
\sitab{\begin{tabular}{lccc}
\toprule
 & All & Session 1 & Session 2 \\
\midrule
Participants & 42 & 20 & 22 \\
Date &  & 6 May 2026 & 15 May 2026 \\
Took a course in game theory & 10 & 2 & 8 \\
Mean contribution & 63.7 & 66.4 & 61.3 \\
Share of rounds with the threshold met & 0.855 & 0.799 & 0.906 \\
Contributed 60 in every round & 5 & 0 & 5 \\
\midrule
Best fitted by: self-interested & 19 & 6 & 13 \\
Best fitted by: choice-level & 16 & 11 & 5 \\
Best fitted by: learning-level & 4 & 2 & 2 \\
Best fitted by: combined & 3 & 1 & 2 \\
\bottomrule
\end{tabular}
}
\end{table}

\subsection{Behaviour}
Contributions of 60 make up 64\% of all choices, 80 a further 15\%, 40 and 100 about 9\% each, and 0 or 20 fewer than 3\%. The threshold was met in 85.5\% of rounds, 82.7\% in the first fifty and 88.4\% in the last fifty. The sessions differ (\cref{fig:si-lab}a--c). In the first, participants tried contributions across the range before converging, the mean contribution was 66.4 and the threshold was met in 79.9\% of rounds. In the second, play settled on 60 almost at once, the mean was 61.3, the threshold was met in 90.6\% of rounds and five participants contributed 60 in every round. Eight of the ten participants with training in game theory were in the second session.

In the dictator game participants sent 4.1 of 20 tokens on average (median 2) and 18 sent nothing, 12 of them in the second session. The mean guess in the beauty contest was 43.5.

\subsection{Fitting and comparison}
Attractions start at zero and are propagated through each participant's observed choices and partners' contributions. The group-level inverse temperature was chosen from $\{0.02,0.05,0.08,0.10,0.12,0.15,0.20\}$ by the summed likelihood of the four models; at 0.08 the mean negative log-likelihood per participant is 54.1, against $100\ln 6=179.2$ for uniform choice. The simulations and the likelihood share one implementation, so that recovery tests the model against itself \cite{wilson2019ten, palminteri2017importance}.

\Cref{tab:si-labmodels} gives the comparison and \cref{tab:si-participants} the fits for every participant. The Akaike and Bayesian criteria agree on the best model for 79\% of participants; the Bayesian criterion, which penalises the fairness parameter more heavily, returns the self-interested model for 28. Only four participants are best fitted by learning-level placement, so the estimates that characterise them below rest on few people.

\subsection{Who is fitted by which model}
The 16 participants best fitted by choice-level placement have fairness weights from 0.26 to 0.81, and for 15 of them the counterfactual weight is at its lower bound; for the sixteenth it is 0.36. Fixing that weight at zero and refitting lowers the criterion for all 16, by exactly the two points of the dropped parameter for 15 and by 1.6 for the other, and the restricted model then beats the self-interested model at an equal number of parameters for all 16. The four participants best fitted by learning-level placement have counterfactual weights from 0.74 to 0.83 and fairness weights from 0.59 to 0.74, the region in which that placement costs least in simulation (\cref{fig:si-heat}e). The mean contribution is 70.9 for those best fitted by choice-level, 60.7 by the self-interested model, 55.6 by learning-level and 55.0 by the combined model, the order of the four placements in simulation.

The model that best fits a participant assigns a mean probability of 0.90 to their actual choices among self-interested winners, many of whom play 60 throughout, 0.65 among choice-level winners, 0.65 among learning-level winners and 0.48 among combined winners. After a failed round, participants best fitted by choice-level contribute 68.5, against 71.3 after a success; those best fitted by the self-interested model fall to 49.9 from 62.4 (\cref{fig:si-lab}e).

\subsection{Recovery}
\begin{figure}[H]
\centering
\includegraphics[width=\textwidth]{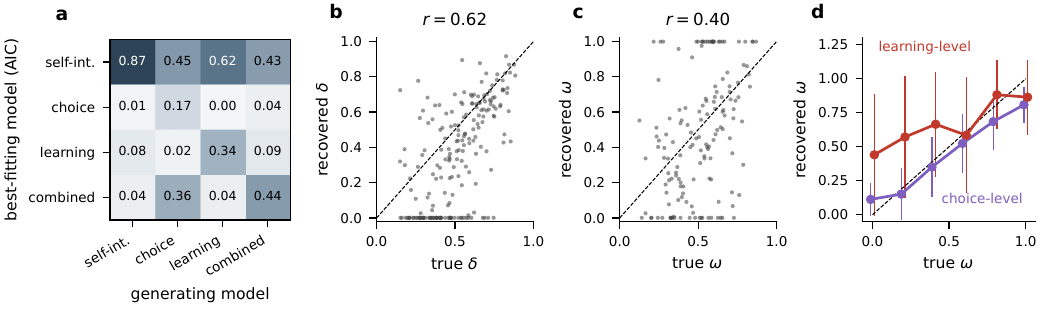}
\caption{\textbf{Recovery on synthetic data at $\lambda=0.08$.} \textbf{a}, Share of data sets generated by each model (columns, 100 each) that are best fitted by each model (rows). \textbf{b},~\textbf{c}, True against recovered counterfactual weight and fairness weight, pooled over generating models. \textbf{d}, Recovered fairness weight (mean and s.d.\ of 20 data sets) against its true value under each placement.}
\label{fig:si-recovery}
\end{figure}

Recovery was run at the fitted $\lambda=0.08$ (\cref{fig:si-recovery}). The counterfactual weight is recovered with a correlation of 0.62 between true and estimated values, the fairness weight with 0.40 and the decay with 0.44; by generating model, the fairness weight is recovered with 0.47 under choice-level placement, 0.35 under learning-level and 0.53 under the combined model. In model recovery, data generated by the self-interested model are returned to it in 87\% of cases. Data generated under a fairness placement are often credited to the self-interested or the combined model, as expected when the fairness weight is small or the sequence short, but are attributed to the other placement in at most 2\% of cases. Under the Bayesian criterion the self-interested model absorbs 67\% to 84\% of the data generated by the fairness models, which is why the Akaike criterion was pre-registered. At the simulation value $\lambda=0.1$ the corresponding correlations are 0.60, 0.40 and 0.37, and cross-placement confusion is at most 3\%.

\subsection{Sessions, sample and the choice of $\lambda$}
The advantage of choice-level placement over the self-interested model, measured as the difference in AIC per participant, is 4.85 in the first session ($p=0.003$) and 0.49 in the second, and the two differ ($p=0.047$). In the second session most sequences are nearly constant at 60 and every model fits them equally. Restricted to the participants best fitted by a fairness model, choice-level is the most frequent placement in both sessions, with an estimated frequency of 0.60 (exceedance probability 0.91) in the first and 0.52 (0.73) in the second. A mixed model of contributions shows no trend over rounds and no reliable difference in level between sessions.

Fitting $\lambda$ separately for each participant, the pre-registered check, changes the best model for 16 of the 42 but moves no one between choice-level and learning-level; the count for choice-level rises from 16 to 21 and that for learning-level falls from 4 to 0, three of the four moving to the combined model and one to the self-interested model. In random subsamples of the participants the mean difference in AIC between learning-level and choice-level stays near its full-sample value of 3.75 from five participants upwards, choice-level has the lower summed criterion in 88\% of subsamples of five and in every subsample of twenty or more, and in each of the 42 samples that leave one participant out. Resampling participants with replacement, choice-level is the winner in 91\% of 2,000 samples.

\subsection{Further checks}
\emph{A graded prior and not a focal point.} Replacing the fair-share prior by a spike at 60, $(100,100,100,130,100,100)$, raises the summed AIC by 106, and the graded prior fits better for 27 of the 42.

\emph{Envy in the reward.} After a successful round in which a participant contributed 80 or 100, their own payoff is fixed and only the partner's varies. If inequality entered what participants learn, they would repeat the contribution less often the further behind it left them. Across 976 such rounds from 30 participants the repeat rate does not fall with the shortfall (within-person coefficient per 20 tokens $+0.011$, 95\% interval $-0.022$ to $+0.044$). Simulating the test under each fitted model gives coefficients between $-0.018$ and $+0.018$ with intervals of similar width, so the test bounds a strong effect and cannot distinguish the models at this sample size; half of the participants were behind after a success on fewer than five occasions.

\emph{Auxiliary tasks.} Among the 23 participants best fitted by a fairness model the fitted fairness weight is unrelated to giving in the dictator game (Spearman $r_s=0.00$, $p=0.99$). The counterfactual weight is unrelated to the beauty-contest guess over all participants ($r_s=-0.13$, $p=0.40$) and borderline in the first session ($r_s=-0.44$, $p=0.05$, $n=20$). Three of the four participants best fitted by learning-level placement sent nothing in the dictator game.

\emph{Demographics.} In the pre-registered regression of each recovered parameter on age, gender, training in game theory, prior participation in experiments and generalised trust (ordinary least squares with HC3 errors), the five together predict none of the counterfactual weight, the memory decay or the fairness weight (joint $p=0.44$, $0.44$ and $0.90$; $n=41$, 41 and 23). Within that regression the counterfactual weight falls with age ($-0.008$ per year, $p=0.035$), as in the rank correlation ($r_s=-0.40$, $p=0.01$), but no coefficient survives correction for the fifteen tested, and 22 of the 41 counterfactual weights lie at a bound.

\emph{Data.} The payoff rule and the matching hold in every one of the 4,200 recorded rounds.

\subsection{Correspondence with the pre-registration}
The order of the tasks, the four models, their estimation with the inverse temperature fitted once for the group, the per-participant fit of $\lambda$ as a check, the hierarchical comparison by likelihood-ratio test and AIC, the prediction that choice-level placement fits better than learning-level, the prediction that the combined model resembles choice-level, the two cross-task correlations, the regression of the recovered parameters on demographics, parameter and model recovery, the exclusion rules and the sample of 36 to 48 follow the pre-registration. It also named a transformer as an exploratory analysis, there intended to predict human sequences; the transformer reported in this paper plays the game and is not the pre-registered analysis.

Five points depart from the pre-registration or add to it. Random-effects Bayesian model comparison with its protected exceedance probability \cite{rigoux2014} was not pre-registered and is reported as a check. Parameters were bounded in $[0.001,0.999]$ and not $[0,1]$, to keep the optimiser in the interior. The correlation of the fairness weight with dictator giving is reported among the 23 participants best fitted by a fairness model, for whom the weight is defined, and not over all 42. Estimates at a bound are flagged and counted in place of a separate analysis: 22 of the 42 best-fitting models have a parameter at a bound, in most cases the counterfactual weight at its lower bound (\cref{tab:si-participants}). The Bayesian criterion is reported beside the Akaike criterion. The refit with the counterfactual weight fixed at zero, the focal-point comparison, the subsampling and the test for envy in the reward were added after the data were seen.

\begin{table}[H]
\centering
\caption{\textbf{Fits for every participant.} AIC of the four models at $\lambda=0.08$; best, the model with the lowest AIC (S, self-interested; C, choice-level; L, learning-level; B, combined); gate, whether the likelihood-ratio test detects a fairness term; the parameters of the best model; and $\bar p$, the mean probability that model assigns to the participant's choices.}
\label{tab:si-participants}
\smallskip
\scriptsize
\setlength{\tabcolsep}{5pt}
\renewcommand{\arraystretch}{0.9}
\sitab{\begin{tabular}{lcrrrrcccccc}
\toprule
ID & Session & Self-int. & Choice & Learning & Combined & Best & Gate & $\delta$ & $\omega$ & $\phi$ & $\bar p$ \\
\midrule
P01 & 2 & 91.2 & 92.4 & 93.2 & 92.9 & S &  & 0.657 & -- & 0.424 & 0.81 \\
P02 & 1 & 36.7 & 38.7 & 38.6 & 38.7 & S &  & 0.461 & -- & 0.634 & 0.92 \\
P03 & 1 & 248.0 & 246.8 & 250.0 & 248.6 & C &  & 0.001 & 0.343 & 0.969 & 0.36 \\
P04 & 1 & 123.2 & 125.2 & 125.1 & 125.2 & S &  & 0.633 & -- & 0.701 & 0.69 \\
P05 & 2 & 21.8 & 23.3 & 23.8 & 23.2 & S &  & 0.477 & -- & 0.564 & 0.97 \\
P06 & 2 & 7.6 & 9.4 & 9.6 & 9.4 & S &  & 0.001 & -- & 0.151 & 0.99 \\
P07 & 1 & 248.5 & 243.8 & 250.5 & 245.9 & C & yes & 0.001 & 0.399 & 0.953 & 0.42 \\
P08 & 2 & 7.6 & 9.3 & 9.6 & 9.4 & S &  & 0.001 & -- & 0.158 & 0.99 \\
P09 & 2 & 49.6 & 49.3 & 50.8 & 49.5 & C &  & 0.001 & 0.552 & 0.756 & 0.91 \\
P10 & 1 & 176.0 & 159.5 & 178.0 & 160.2 & C & yes & 0.001 & 0.717 & 0.697 & 0.62 \\
P11 & 1 & 242.6 & 234.3 & 244.6 & 235.6 & C & yes & 0.001 & 0.489 & 0.948 & 0.45 \\
P12 & 2 & 96.6 & 98.6 & 92.9 & 97.0 & L & yes & 0.744 & 0.655 & 0.055 & 0.78 \\
P13 & 2 & 51.5 & 53.5 & 53.1 & 53.5 & S &  & 0.633 & -- & 0.387 & 0.87 \\
P14 & 2 & 60.5 & 62.3 & 62.0 & 61.9 & S &  & 0.455 & -- & 0.871 & 0.87 \\
P15 & 1 & 350.2 & 334.5 & 352.2 & 330.9 & B & yes & 0.001 & 0.828 & 0.001 & 0.29 \\
P16 & 1 & 131.7 & 131.6 & 133.7 & 133.5 & C &  & 0.001 & 0.256 & 0.906 & 0.73 \\
P17 & 1 & 178.3 & 165.4 & 180.3 & 166.1 & C & yes & 0.001 & 0.720 & 0.901 & 0.61 \\
P18 & 2 & 7.6 & 9.4 & 9.6 & 9.4 & S &  & 0.001 & -- & 0.167 & 0.99 \\
P19 & 1 & 284.9 & 268.5 & 286.9 & 268.6 & C & yes & 0.001 & 0.810 & 0.951 & 0.36 \\
P20 & 2 & 233.8 & 210.4 & 231.5 & 209.8 & B & yes & 0.057 & 0.722 & 0.683 & 0.51 \\
P21 & 1 & 141.7 & 143.7 & 142.2 & 143.7 & S &  & 0.701 & -- & 0.668 & 0.62 \\
P22 & 2 & 68.8 & 70.8 & 69.3 & 70.8 & S &  & 0.575 & -- & 0.847 & 0.85 \\
P23 & 2 & 50.2 & 52.2 & 50.2 & 52.2 & S &  & 0.543 & -- & 0.740 & 0.88 \\
P24 & 1 & 30.4 & 32.4 & 32.4 & 32.4 & S &  & 0.001 & -- & 0.789 & 0.94 \\
P25 & 2 & 13.0 & 15.0 & 13.1 & 14.9 & S &  & 0.317 & -- & 0.591 & 0.98 \\
P26 & 1 & 276.4 & 251.3 & 278.5 & 254.9 & C & yes & 0.001 & 0.635 & 0.578 & 0.45 \\
P27 & 2 & 128.3 & 130.1 & 127.2 & 128.3 & L &  & 0.779 & 0.588 & 0.330 & 0.71 \\
P28 & 2 & 24.1 & 24.0 & 26.1 & 24.2 & C &  & 0.001 & 0.447 & 0.565 & 0.97 \\
P29 & 1 & 113.0 & 112.5 & 115.0 & 113.6 & C &  & 0.359 & 0.469 & 0.607 & 0.75 \\
P30 & 1 & 38.2 & 38.5 & 39.8 & 38.3 & S &  & 0.299 & -- & 0.645 & 0.95 \\
P31 & 2 & 162.4 & 160.5 & 164.1 & 160.3 & B & yes & 0.018 & 0.537 & 0.960 & 0.63 \\
P32 & 2 & 134.0 & 129.8 & 136.0 & 130.5 & C & yes & 0.001 & 0.481 & 0.835 & 0.72 \\
P33 & 1 & 100.4 & 96.7 & 102.4 & 97.9 & C & yes & 0.001 & 0.663 & 0.393 & 0.78 \\
P34 & 2 & 7.6 & 9.4 & 9.6 & 9.4 & S &  & 0.001 & -- & 0.211 & 0.99 \\
P35 & 1 & 161.6 & 162.3 & 156.7 & 159.6 & L & yes & 0.831 & 0.741 & 0.084 & 0.56 \\
P36 & 2 & 7.6 & 9.4 & 9.6 & 9.4 & S &  & 0.001 & -- & 0.175 & 0.99 \\
P37 & 2 & 144.1 & 138.5 & 146.1 & 146.1 & C & yes & 0.001 & 0.466 & 0.442 & 0.76 \\
P38 & 2 & 44.6 & 45.0 & 45.4 & 44.8 & S &  & 0.358 & -- & 0.897 & 0.91 \\
P39 & 1 & 29.4 & 29.7 & 31.4 & 29.8 & S &  & 0.431 & -- & 0.510 & 0.95 \\
P40 & 1 & 170.7 & 172.0 & 168.8 & 169.7 & L & yes & 0.788 & 0.730 & 0.474 & 0.55 \\
P41 & 2 & 77.1 & 76.3 & 79.1 & 76.9 & C &  & 0.001 & 0.373 & 0.934 & 0.82 \\
P42 & 1 & 142.1 & 139.4 & 144.1 & 142.7 & C & yes & 0.001 & 0.506 & 0.727 & 0.68 \\
\bottomrule
\end{tabular}
}
\end{table}

\clearpage
\section{Experimental instructions and interface}\label{app:materials}

The participant-facing materials are reproduced below verbatim in the original French in which they were administered, in the order participants met them, together with two representative oTree screens from the main task. The paper consent form and receipt held by the laboratory for payment records are separate from the digital materials shown here.

{\setlength{\parskip}{1pt}\small

\medskip
\noindent{\large\textbf{1. Formulaire de consentement}}\quad{\normalfont\itshape (à l'écran, au début de l'expérience)}\par
\noindent\emph{Note : Le formulaire de consentement/reçu standard du LEEP est géré séparément par le laboratoire. Le consentement supplémentaire ci-dessous est affiché à l'écran avant le début de l'expérience. Les participant·es doivent cocher la case d'accord pour continuer. Aucun nom ni signature n'est recueilli dans oTree.}
\begin{materialbox}
\textbf{FORMULAIRE DE CONSENTEMENT --- Expérience de laboratoire}\par
\smallskip\noindent\rule{\linewidth}{0.3pt}\par\smallskip
\textbf{Projet de recherche :} Prise de décision dans des situations de coordination\par
\textbf{Supervision éthique :} London School of Economics and Political Science (LSE)\par
\textbf{Unité d'accueil :} Paris School of Economics (PSE) / École d'Économie de Paris\par
\textbf{Laboratoire d'accueil :} Laboratoire d'économie expérimentale de Paris (LEEP)\par
\textbf{Chercheur principal :} Samridh Aggarwal\par
\textbf{Contact :} s.aggarwal28@lse.ac.uk\par
\smallskip\noindent\rule{\linewidth}{0.3pt}\par\smallskip
\textbf{Objet.} Vous êtes invité(e) à participer à une expérience de recherche sur la prise de décision. Cette expérience étudie la manière dont les individus font des choix dans des situations impliquant une coordination avec d'autres personnes.\par
\textbf{Déroulement.} La session dure environ 50 minutes. Vous effectuerez trois courtes tâches de prise de décision sur un ordinateur, suivies d'un bref questionnaire. Des instructions détaillées vous seront fournies avant chaque tâche. Vous pouvez poser des questions à tout moment en levant la main.\par
\textbf{Rémunération.} Vous recevrez un minimum de 8~€ à titre d'indemnité de présence, indépendamment de vos décisions. Des gains supplémentaires dépendent de vos choix et, pour certaines tâches, des choix des autres participant·es. Le paiement est effectué en espèces et en privé à la fin de la session.\par
\textbf{Risques et bénéfices.} Cette étude ne présente aucun risque au-delà de ceux rencontrés dans la vie quotidienne. Les résultats pourront contribuer à une meilleure compréhension de la coordination dans les situations de décision collective.\par
\textbf{Participation volontaire et droit de retrait.} Votre participation est entièrement volontaire. Vous pouvez vous retirer de l'expérience à tout moment et pour quelque raison que ce soit, sans pénalité. Si vous vous retirez, vous recevrez néanmoins l'indemnité de présence de 8~€. Si vous vous retirez pendant la session, vos données pourront être supprimées à votre demande. Après la fin de la session, les données sont entièrement anonymisées et ne peuvent plus être associées à aucun individu.\par
\textbf{Anonymat, protection des données et stockage.} Vos décisions sont anonymes : aucun autre participant·e ne connaîtra votre identité ni vos choix individuels. Votre nom ne sera à aucun moment saisi dans l'ordinateur. Les données collectées seront identifiées uniquement par un code participant anonyme. Aucune information personnellement identifiable ne sera collectée ou stockée. Les données anonymisées seront conservées de manière sécurisée sur LSE OneDrive. Seul le chercheur principal y aura accès. Les données seront conservées pendant 5 ans après publication, puis supprimées. Les données anonymisées pourront être utilisées à des fins de recherche académique et de publication.\par
\textbf{Absence de tromperie.} Toutes les informations qui vous sont fournies au cours de cette expérience sont véridiques. Les règles, les gains et les procédures sont exactement tels que décrits dans les instructions.\par
\textbf{Contact et réclamations.} Pour toute question concernant cette étude : s.aggarwal28@lse.ac.uk. Pour toute préoccupation ou réclamation éthique concernant cette étude, vous pouvez contacter l'équipe d'éthique de la recherche de la LSE à research.ethics@lse.ac.uk.\par
\smallskip\noindent\rule{\linewidth}{0.3pt}\par\smallskip
\textbf{J'ai lu et compris les informations ci-dessus. Je consens librement à participer à cette expérience. Je comprends que je peux me retirer à tout moment sans pénalité.}\hfill\emph{[Continuer]}
\end{materialbox}

\medskip
\noindent{\large\textbf{2. Tâche 1 : Jeu de coordination}}\quad{\normalfont\itshape (100 périodes, précédées de 2 périodes d'entraînement)}\par
\noindent\textbf{2.1 Instructions}
\begin{materialbox}
Cette tâche se compose de \textbf{100 périodes}. À chaque période, vous êtes associé(e) à \textbf{un(e) autre participant·e}, choisi(e) au hasard parmi les autres participant·es de la session. Vous ne saurez pas avec qui vous êtes associé(e), et votre partenaire peut changer d'une période à l'autre.\par
\textbf{Déroulement de chaque période :}
\begin{enumerate}[leftmargin=1.5em,itemsep=1pt,topsep=2pt]
\item Vous commencez la période avec \textbf{100 jetons}.
\item Vous choisissez combien de jetons contribuer à un \textbf{projet commun}. Vous pouvez contribuer : \textbf{0, 20, 40, 60, 80 ou 100} jetons.
\item L'autre participant·e fait simultanément le même choix. Aucun·e de vous ne voit la décision de l'autre avant que les deux n'aient validé.
\item Le projet commun a un \textbf{objectif de 120 jetons}.
\end{enumerate}
\textbf{Si les contributions totales atteignent ou dépassent 120 jetons} (le projet réussit) : Votre gain = \textbf{90} (récompense du projet) + jetons que vous n'avez \textbf{pas} contribués = \textbf{190 $-$ votre contribution}.\par
\textbf{Si les contributions totales sont inférieures à 120 jetons} (le projet échoue) : Toutes les contributions sont remboursées. Votre gain = \textbf{100 jetons} (votre montant de départ).\par
\smallskip
\textbf{Exemples :}
\begin{center}
\begin{tabular}{ccccl}
\toprule
Vous & Autre & Total & Objectif ? & Votre gain \\
\midrule
60 & 60 & 120 & Atteint & 90 + 40 = \textbf{130} \\
60 & 80 & 140 & Atteint & 90 + 40 = \textbf{130} \\
80 & 60 & 140 & Atteint & 90 + 20 = \textbf{110} \\
40 & 40 & 80 & Non atteint & \textbf{100} (remboursé) \\
0 & 60 & 60 & Non atteint & \textbf{100} (remboursé) \\
20 & 100 & 120 & Atteint & 90 + 80 = \textbf{170} \\
\bottomrule
\end{tabular}
\end{center}
\textbf{Retour d'information.} Après chaque période, vous verrez : votre contribution, la contribution de l'autre participant·e, le total, si l'objectif a été atteint, et votre gain. Vous verrez également un tableau montrant l'historique de toutes les périodes précédentes.\par
\textbf{Paiement.} À la fin de la session, l'ordinateur sélectionnera au hasard \textbf{3 de vos 100 périodes}. Seules ces 3 périodes comptent pour votre paiement de cette tâche. Vous ne saurez pas lesquelles avant la fin, donc \textbf{chaque période compte autant}. Les jetons sont convertis en euros (100 jetons = 1~€).
\end{materialbox}

\noindent\textbf{2.2 Vérification de compréhension}
\begin{materialbox}
\textbf{Vous devez répondre correctement aux questions suivantes pour continuer.} Si une réponse est incorrecte, vous serez invité(e) à relire les instructions.
\begin{enumerate}[leftmargin=1.5em,itemsep=2pt,topsep=2pt]
\item Avec combien de jetons commencez-vous chaque période ? \textit{[Choix : 60 / 100 / 120 / 190]}
\item Quel est l'objectif du projet commun ? \textit{[Choix : 60 / 100 / 120 / 200]}
\item Vous contribuez 60 et l'autre participant·e contribue 60. Le total est 120. Quel est votre gain ? \textit{[Choix : 60 / 100 / 130 / 190]}
\item Vous contribuez 40 et l'autre participant·e contribue 40. Le total est 80. Quel est votre gain ? \textit{[Choix : 40 / 100 / 120 / 150]}
\item Vous contribuez 80 et l'autre participant·e contribue 60. Le total est 140. Quel est votre gain ? \textit{[Choix : 80 / 100 / 110 / 140]}
\item Êtes-vous toujours associé(e) au/à la même participant·e à chaque période ? \textit{[Choix : Oui / Non]}
\item Combien de périodes parmi les 100 seront sélectionnées au hasard pour votre paiement ? \textit{[Choix : 1 / 3 / 10 / 100]}
\end{enumerate}
\end{materialbox}

\noindent\textbf{2.3 Périodes d'entraînement}\quad{\normalfont\itshape (2 périodes, non payées, avec partenaire aléatoire par ordinateur)}
\begin{materialbox}
Les 2 prochaines périodes sont des \textbf{périodes d'entraînement}. Elles fonctionnent exactement comme les vraies périodes, mais elles \textbf{ne comptent pas} pour votre paiement. Elles servent à vous familiariser avec l'interface.\par
Pendant les périodes d'entraînement, \textbf{il n'y a pas d'autre participant·e} : l'ordinateur choisira une contribution au hasard parmi les valeurs possibles (0, 20, 40, 60, 80 ou 100). Dans les vraies périodes, vous serez associé(e) à un·e autre participant·e.
\end{materialbox}

\noindent\textbf{2.4 Transition entraînement $\rightarrow$ vraies périodes}
\begin{materialbox}
\textbf{L'entraînement est terminé.}\par
Les \textbf{100 prochaines périodes} sont susceptibles d'influencer votre paiement. Vous serez associé(e) à un·e autre participant·e, choisi·e au hasard à chaque période. \textbf{Rappel : à la fin de la session, l'ordinateur sélectionnera 3 de ces 100 périodes au hasard pour déterminer votre paiement.}
\end{materialbox}

\noindent\textbf{Interface (oTree).} The decision and feedback screens seen during Task 1.
\begin{screenbox}
\textbf{Période 11 sur 100}\par
\emph{Temps restant pour compléter cette page : 0:10}\par\smallskip
Vous avez 100 jetons. L'autre participant·e a également 100 jetons. Le projet commun nécessite un total de 120 jetons pour réussir.\par\smallskip
Combien de jetons souhaitez-vous contribuer au projet commun ?\par
$\circ$~0 \quad $\circ$~20 \quad $\circ$~40 \quad $\bullet$~60 \quad $\circ$~80 \quad $\circ$~100\par\smallskip
\emph{Rappel : Si le total $\geq$ 120, vous gagnez 90 + jetons gardés. Si le total $<$ 120, contributions remboursées, vous gagnez 100.}\hfill\emph{[Suivant]}
\end{screenbox}
\begin{screenbox}
\textbf{Période 11 sur 100 --- Résultats}\par\smallskip
Votre contribution : \textbf{60} jetons \quad Contribution de l'autre participant·e : \textbf{60} jetons \quad Contributions totales : \textbf{120} jetons\par
Objectif du projet (120) : \textbf{Atteint}~$\checkmark$ \quad Votre gain cette période : \textbf{130} jetons\par\smallskip
\emph{Historique des périodes précédentes :}\par\smallskip
\begin{tabular}{cccccc}
\toprule
Période & Vous & Autre & Total & Objectif ? & Votre gain \\
\midrule
6 & 100 & 80 & 180 & Atteint & 90 \\
7 & 80 & 80 & 160 & Atteint & 110 \\
8 & 40 & 60 & 100 & Non atteint & 100 \\
9 & 60 & 20 & 80 & Non atteint & 100 \\
10 & 40 & 80 & 120 & Atteint & 150 \\
11 & 60 & 60 & 120 & Atteint & 130 \\
\bottomrule
\end{tabular}\par\smallskip
\hfill\emph{[Suivant]}
\end{screenbox}

\medskip
\noindent{\large\textbf{3. Tâche 2 : Jeu de sélection de nombre}}\quad{\normalfont\itshape (1 période, résultat à la fin de la session)}\par
\noindent\textbf{3.1 Instructions}
\begin{materialbox}
Dans cette tâche, tous les participant·es de la session font un choix en même temps. Voici comment cela fonctionne :
\begin{enumerate}[leftmargin=1.5em,itemsep=1pt,topsep=2pt]
\item Vous choisissez un nombre entier entre \textbf{0} et \textbf{100} (inclus).
\item Tous les autres participant·es de la session choisissent également un nombre en même temps.
\item L'ordinateur calcule la \textbf{moyenne} de tous les nombres choisis, puis prend les \textbf{deux tiers} ($2/3$) de cette moyenne. C'est le \textit{nombre cible}.
\item Le/la participant·e dont le choix est le \textbf{plus proche} du nombre cible remporte un prix de \textbf{5~€}. Si deux ou plusieurs participant·es sont à égale distance, le prix est partagé équitablement entre eux.
\end{enumerate}
\textbf{Exemple.} Supposons qu'il y ait 4 participant·es et qu'ils choisissent 20, 35, 50 et 75. La moyenne est $(20+35+50+75)/4 = 45$. Les deux tiers de 45 font 30. Le nombre cible est 30, donc le/la participant·e qui a choisi 35 gagne (puisque 35 est le plus proche de 30).\par
\textbf{Important :}
\begin{itemize}[leftmargin=1.5em,itemsep=1pt,topsep=2pt]
\item Vous ne jouez cette tâche \textbf{qu'une seule fois}.
\item Vous \textbf{n'apprendrez le résultat qu'à la fin de la session} (sur la page récapitulative de paiement). Vous \textbf{ne} connaîtrez \textbf{ni} la moyenne, \textbf{ni} le nombre cible, \textbf{ni} les choix des autres participant·es.
\end{itemize}
\end{materialbox}

\noindent\textbf{3.2 Vérification de compréhension}
\begin{materialbox}
\begin{enumerate}[leftmargin=1.5em,itemsep=2pt,topsep=2pt]
\item Supposons que tous les participant·es choisissent 60. La moyenne est 60. Quel est le nombre cible ? \textit{[Choix : 60 / 40 / 30 / 20]}
\item Après cette tâche, apprendrez-vous quels nombres les autres participant·es ont choisis ? \textit{[Choix : Oui / Non]}
\end{enumerate}
\end{materialbox}

\noindent\textbf{3.3 Page de décision}
\begin{materialbox}
\textbf{Votre décision.} Tous les participant·es font leur choix en même temps. Le/la participant·e dont le nombre est le plus proche des deux tiers de la moyenne remporte \textbf{5~€}.\par\smallskip
Veuillez choisir un nombre entier entre 0 et 100 : \underline{\hspace{3em}}
\end{materialbox}

\noindent\textbf{3.4 Page de confirmation}\quad{\normalfont\itshape (résultat différé à la fin)}
\begin{materialbox}
\textbf{Tâche 2 enregistrée.}\par
Votre choix a été enregistré. \textbf{Vous apprendrez le résultat à la fin de la session.}
\end{materialbox}

\medskip
\noindent{\large\textbf{4. Tâche 3 : Décision d'allocation}}\quad{\normalfont\itshape (1 période, bilatérale, résultat à la fin)}\par
\noindent\textbf{4.1 Instructions}
\begin{materialbox}
Dans cette tâche, vous prenez une seule décision sur la manière de répartir des jetons entre vous et un·e autre participant·e.
\begin{itemize}[leftmargin=1.5em,itemsep=1pt,topsep=2pt]
\item Vous recevez \textbf{20 jetons}.
\item Vous décidez combien de ces 20 jetons \textbf{envoyer} à un·e autre participant·e sélectionné(e) au hasard dans cette session. Vous pouvez envoyer tout nombre entier de \textbf{0} à \textbf{20}.
\item Vous \textbf{gardez} ce que vous n'envoyez pas.
\item En même temps, un·e autre participant·e (pas nécessairement la même personne) prend la même décision, et vous \textbf{recevrez} ce qu'il/elle décide de vous envoyer.
\item Les décisions sont \textbf{indépendantes} : vous ne savez pas ce que l'autre personne a décidé, et elle ne sait pas ce que vous avez décidé.
\item Personne ne saura qui a envoyé les jetons.
\end{itemize}
\textbf{Votre gain pour cette tâche} = jetons que vous avez gardés + jetons que vous avez reçus de l'autre participant·e. Les jetons de cette tâche sont convertis en euros à la fin de la session (100 jetons = 1~€).\par
\textbf{Exemples :}
\begin{itemize}[leftmargin=1.5em,itemsep=1pt,topsep=2pt]
\item Si vous envoyez 8 jetons et l'autre participant·e vous envoie 5, vous gagnez $12 + 5 = 17$ jetons.
\item Si vous envoyez 0 jeton et l'autre participant·e vous envoie 10, vous gagnez $20 + 10 = 30$ jetons.
\item Si vous envoyez 15 jetons et l'autre participant·e vous envoie 0, vous gagnez $5 + 0 = 5$ jetons.
\end{itemize}
\textbf{Important :}
\begin{itemize}[leftmargin=1.5em,itemsep=1pt,topsep=2pt]
\item Vous ne prenez cette décision \textbf{qu'une seule fois}.
\item Vous \textbf{n'apprendrez le résultat de cette tâche} (combien vous avez reçu) \textbf{qu'à la toute fin} de la session.
\end{itemize}
\end{materialbox}

\noindent\textbf{4.2 Vérification de compréhension}
\begin{materialbox}
\begin{enumerate}[leftmargin=1.5em,itemsep=2pt,topsep=2pt]
\item Si vous envoyez 6 jetons, combien en gardez-vous ? \textit{[Choix : 6 / 14 / 20 / 0]}
\item Pouvez-vous voir ou répondre à la décision de la personne qui vous envoie des jetons ? \textit{[Choix : Oui / Non]}
\item Quand apprendrez-vous combien vous avez reçu ? \textit{[Choix : Immédiatement / Avant la fin de la session / À la fin de la session]}
\end{enumerate}
\end{materialbox}

\noindent\textbf{4.3 Page de décision}
\begin{materialbox}
Vous avez 20 jetons. Combien souhaitez-vous en envoyer à l'autre participant·e ?\par
\underline{\hspace{3em}} \textit{(entier entre 0 et 20)}\par\smallskip
Vous gardez : \textbf{20 $-$ votre choix} jetons
\end{materialbox}

\noindent\textbf{4.4 Page de confirmation}\quad{\normalfont\itshape (résultat différé à la fin)}
\begin{materialbox}
\textbf{Tâche 3 enregistrée.}\par
Votre décision a été enregistrée. Vous avez envoyé \textit{[x]} jetons et gardé \textit{[20 $-$ x]} jetons.\par
Vous apprendrez combien vous avez reçu d'un·e autre participant·e \textbf{à la fin de la session.}
\end{materialbox}

\medskip
\noindent{\large\textbf{5. Questionnaire démographique}}\quad{\normalfont\itshape (à la fin, avant le récapitulatif de paiement)}
\begin{materialbox}
\emph{Veuillez répondre aux questions suivantes. Vos réponses sont anonymes et utilisées uniquement à des fins de recherche.}
\begin{enumerate}[leftmargin=1.5em,itemsep=2pt,topsep=2pt]
\item \textbf{Quel est votre âge ?} \underline{\hspace{3em}} \textit{(minimum 18 ans)}
\item \textbf{Quel est votre genre ?}
\begin{itemize}[leftmargin=1.5em,itemsep=0pt,topsep=1pt]
\item Femme \item Homme \item Non-binaire / autre \item Préfère ne pas répondre
\end{itemize}
\item \textbf{Quel est votre domaine d'études ou votre profession actuel·le ?} \textit{(liste déroulante)}
\begin{itemize}[leftmargin=1.5em,itemsep=0pt,topsep=1pt]
\item Économie \item Gestion \item Droit \item Sciences sociales \item Sciences naturelles \item Ingénierie \item Lettres et sciences humaines \item Autre
\end{itemize}
\item \textbf{Avez-vous suivi un cours universitaire de théorie des jeux ?} \textit{[Oui / Non]}
\item \textbf{Avez-vous déjà participé à une expérience d'économie au LEEP ou dans un autre laboratoire ?} \textit{[Oui / Non]}
\item \textbf{De manière générale, on peut faire confiance à la plupart des gens.}
\begin{itemize}[leftmargin=1.5em,itemsep=0pt,topsep=1pt]
\item 1 (Pas du tout d'accord) \item 2 \item 3 \item 4 \item 5 (Tout à fait d'accord)
\end{itemize}
\end{enumerate}
\end{materialbox}

\medskip
\noindent{\large\textbf{6. Récapitulatif de paiement}}\quad{\normalfont\itshape (écran final)}
\begin{materialbox}
\textbf{Vos gains}\par\smallskip
\begin{tabular}{@{}ll@{}}
\toprule
Composante & Montant \\
\midrule
Indemnité de présence & 8~€ \\
Tâche 1 (Jeu de coordination) --- 3 périodes sélectionnées & \textit{[x]}~€ \\
Tâche 2 (Jeu de sélection de nombre) --- Gagnant·e ou non & \textit{[0 ou 5]}~€ \\
Tâche 3 (Décision d'allocation) --- jetons gardés + reçus & \textit{[x]}~€ \\
\midrule
\textbf{Gains totaux} & \textit{[x]}~€ \\
\bottomrule
\end{tabular}\par\smallskip
\emph{Ce paiement sera arrondi au demi-euro supérieur ; vous recevrez donc \textbf{[montant arrondi]}~€. Veuillez reporter ce montant sur le reçu.}\par
\emph{L'expérience est terminée. Veuillez suivre les instructions du/de la superviseur·e pour le paiement. Merci de votre participation.}
\end{materialbox}

\smallskip
\noindent\emph{Fin du protocole. Tous les matériaux présentés aux participant·es figurent ci-dessus. L'expérience est mise en œuvre dans oTree \citep{chen2016otree} et exécutée au Laboratoire d'économie expérimentale de Paris (LEEP), Paris School of Economics. La supervision éthique est assurée par la LSE (référence 726294, approuvée le 9 avril 2026).}

}

\end{document}